\PassOptionsToPackage{hyphens}{url}
\documentclass{article}
\usepackage{PRIMEarxiv}
\usepackage[utf8]{inputenc}
\usepackage[T1]{fontenc}
\usepackage{natbib}
\usepackage[table]{xcolor}
\providecolor{primeblue}{RGB}{0,51,102}
\usepackage{hyperref}
\usepackage{url}
\usepackage{booktabs}
\usepackage{longtable}
\usepackage{multirow}
\usepackage{tabularx}
\newcolumntype{Y}{>{\raggedright\arraybackslash}X}
\usepackage{array}
\usepackage{float}
\usepackage{flafter}
\usepackage[section]{placeins}
\usepackage{amsmath}
\usepackage{amssymb}
\usepackage{amsfonts}
\usepackage[expansion=false]{microtype}
\usepackage{fancyhdr}
\usepackage{graphicx}
\usepackage{enumitem}
\usepackage{needspace}
\usepackage{xspace}
\usepackage{caption}
\usepackage{subcaption}
\usepackage{tikz}
\usetikzlibrary{arrows.meta,positioning,fit,calc}
\usepackage{pgfplots}
\pgfplotsset{compat=1.17}
\definecolor{omniblue}{HTML}{2563EB}
\definecolor{omnired}{HTML}{DC2626}
\definecolor{omniamber}{HTML}{D97706}
\definecolor{omnigreen}{HTML}{059669}
\definecolor{omniorange}{HTML}{EA580C}
\definecolor{omnigray}{HTML}{6B7280}
\definecolor{omnigrid}{HTML}{E5E7EB}
\definecolor{omniink}{HTML}{1F2937}
\definecolor{diag}{HTML}{EFF6FF}
\graphicspath{{figures/}}
\hypersetup{colorlinks=true,linkcolor=primeblue,citecolor=primeblue,urlcolor=primeblue}

\newcommand{\omni}{OmniDeBERTa\xspace}
\newcommand{\base}{OmniDeBERTa-300M-A115M-Base\xspace}
\newcommand{\emb}{OmniDeBERTa-300M-A115M-Embedder\xspace}
\newcommand{\smallmodel}{OmniDeBERTa-170M-A60M-Embedder\xspace}
\newcommand{\tinymodel}{OmniDeBERTa-100M-A30M-Embedder\xspace}
\newcommand{\disc}{OmniDeBERTa-300M-A115M-Discriminator\xspace}
\newcommand{\teacher}{EmbeddingGemma-2\xspace}
\newcommand{\sbase}{Base\xspace}
\newcommand{\semb}{Embedder-300M\xspace}
\newcommand{\ssmall}{Embedder-170M\xspace}
\newcommand{\stiny}{Embedder-100M\xspace}
\newcommand{\sdisc}{Discriminator\xspace}

\title{OmniDeBERTa:\\Replacing Modality Towers with One Efficient Encoder that Embeds, Decides and Writes across Text, Images and Speech}

\author{
\textbf{Mykhailo Shtopko$^{1}$, Ihor Stepanov$^{1}$, Dmytro Vodianytskyi$^{1}$, Oleksandr Lukashov$^{1}$}\\
$^{1}$Knowledgator Engineering, Kyiv, Ukraine \\
\textbf{Correspondence:} \texttt{mykhailoshtopko@knowledgator.com}
}

\begin{document}
\maketitle

\begin{abstract}
Multimodal embedding models are usually built from separate towers, with a language model,
a vision encoder and an audio encoder that together run hundreds of millions of parameters
per input. We present \omni, a family of compact encoders in which text, images and speech
pass through one DeBERTa trunk with a feed-forward expert per modality. The encoder is
trained from scratch, and the only pre-trained network used in training is a multi-tower teacher, \teacher, which
supervises two depths of the student. A middle layer predicts discrete codes of the
teacher's patch and frame features, and the top layer matches the teacher's embeddings and
their neighbourhoods. Masked language modelling and cross-modal reconstruction in the same
trunk let the encoder also make token-level decisions and write captions and transcripts
without a decoder. With 115M active parameters, \emb scores 66.3 on MTEB(eng, v2), 1.2
points below the teacher's public results, reaches 91.5\% of the teacher on the English non-OCR tasks of MIEB
with 2.7$\times$ fewer active parameters per image, and comes within 1.2 points of it on the
English speech tasks of MAEB. The 4-layer \tinymodel, with 30M active parameters, keeps
96.7\% of the teacher's MTEB score. \base transcribes LibriSpeech with 3.6\% and 7.3\% WER on
test-clean and test-other, close to Whisper small.en, and reaches 79.0 CIDEr zero-shot on NoCaps with selection among six candidates. All Embedders share the teacher's
vector space and, on GPU with our fused kernels, encode images and speech 4--18$\times$ faster
than the teacher.
\end{abstract}

{\sloppy}

\section{Introduction}
\label{sec:intro}

Embedding models underlie search and retrieval in most current AI systems. They index
documents and media for search and retrieval-augmented
generation~\citep{lewis2020rag}, deduplicate and cluster collections, and route
inputs to downstream models. As these systems handle photographs and recorded
speech next to text, embedding models increasingly map several modalities into
one vector space~\citep{radford2021clip,girdhar2023imagebind,zhu2024languagebind}.

\begin{figure}[!t]
\centering
\includegraphics[width=\linewidth]{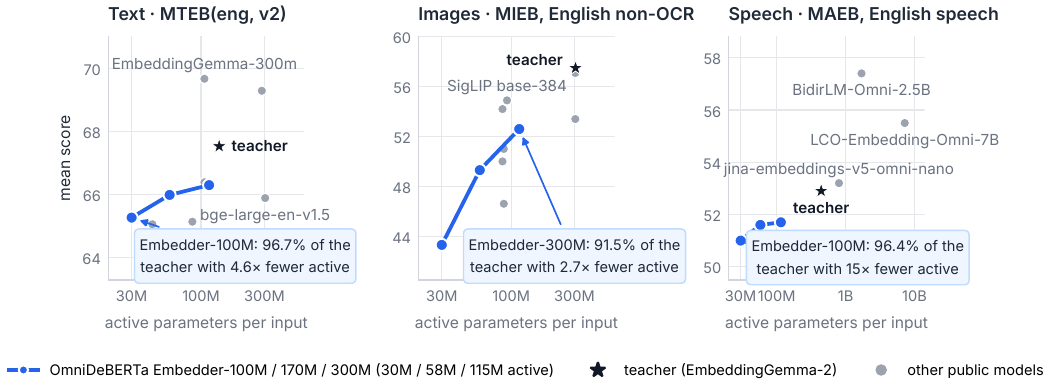}
\caption{Quality against the active parameters that a model spends on one input, on text
(MTEB), images (English non-OCR MIEB) and English speech (MAEB). Our three Embedders keep
96--98\% of the teacher's score on text and speech, \stiny with 4.6$\times$ (text) and
15$\times$ (speech) fewer active parameters, and \semb keeps 91.5\% on images with
2.7$\times$ fewer. The teacher's active parameters exclude its embedding table. Grey points are public text-only
embedders, CLIP and SigLIP encoders, and omni embedders built on language models; CLAP
models score 24--26 on speech and lie below the chart.}
\label{fig:tradeoff}
\end{figure}

The strongest open models of this kind are assembled from towers, in which a
language model, a vision encoder and an audio encoder are aligned in a shared space.
\teacher~\citep{embeddinggemma2}, the teacher of this work, combines a
271M-parameter text model with a 168M vision encoder and a 306M audio encoder, so
that an image passes through the vision encoder and the 137M non-embedding layers of the
text model, about 305M parameters, and a speech clip through about 442M. Other open omni
embedders run 0.75--7.2B parameters per input (Table~\ref{tab:maeb}). Towers are a natural
design when strong unimodal encoders already exist. They become costly on devices and in
high-throughput serving, where embedding workloads increasingly run, because every modality
brings its own encoder and a smaller model requires each tower to be compressed and
re-aligned separately.

An embedding model, however, only measures how similar two inputs are.
Production systems additionally need decisions about their inputs, such as
classification, token labelling or localisation, and often need text produced from
them, such as transcripts and captions. In text-only stacks these roles are filled by
encoders fine-tuned into classifiers and extraction models such as
GLiNER~\citep{zaratiana2024gliner,stepanov2024gliner} and GLiClass~\citep{stepanov2025gliclass}, and for
images and speech by further separate models.

\paragraph{One encoder instead of towers.}
We present \omni, a family of compact encoders in which text tokens, image patches
and audio frames pass through one DeBERTa trunk~\citep{he2021deberta} from the first
layer on. Thin input stems with 1.4M parameters for images and audio together take
the place of the towers. Each layer has one feed-forward expert per modality with a
fixed routing rule, so that each token passes through 115M parameters. The model is
initialised from scratch and uses no pre-trained vision or audio weights. As summarised in Table~\ref{tab:tasks}, a single encoder serves three roles.
\begin{itemize}[leftmargin=*,itemsep=1pt]
  \item It \textbf{embeds} text, images and speech into one vector space shared with
  the teacher.
  \item It \textbf{decides}, since its token states support classification, token
  labelling, replaced-token detection and phrase segmentation with an image or a clip
  in the same context as the text.
  \item It \textbf{writes}, transcribing speech and captioning images by iterative mask
  filling without a decoder.
\end{itemize}

\begin{table}[!htbp]
\centering
\small
\caption{What one \omni encoder does. All tasks run through the same trunk; only the task
token and the head differ. In the Model column, B denotes Base, E the Embedders and D the Discriminator. The last
column marks the capabilities that \teacher also provides. Mixed queries are encoded as one
joint sequence or as the sum of two embeddings, and RTD stands for replaced-token detection.}
\label{tab:tasks}
\begin{tabularx}{\linewidth}{@{}l Y l l c c@{}}
\toprule
& Task & Input $\to$ output & Mechanism & Model & Teacher \\
\midrule
\multirow{5}{*}{Embed}
 & Embedding & text, image, clip $\to$ vector & \texttt{[EMBED]} pooler & B, E & \checkmark \\
 & Cross-modal retrieval & any $\leftrightarrow$ any & one shared space & B, E & \checkmark \\
 & Zero-shot classification & image or clip $\to$ label & label embeddings & B, E & \checkmark \\
 & Mixed queries & image or clip + text $\to$ vector & joint or late fusion & B, E & \checkmark \\
\midrule
\multirow{4}{*}{Decide}
 & Phrase segmentation &  image + phrase $\to$ mask, boxes & \texttt{[SEGMENT]} heads & B & \\
 & Replaced tokens & text (+ image or clip) $\to$ token labels & RTD head & D & \\
 & Classification & text (+ image or clip) $\to$ labels & fine-tuning & B, D & \\
 & Masked words & text (+ image or clip) $\to$ words & word head & B & \\
\midrule
\multirow{2}{*}{Write}
 & Speech recognition & clip $\to$ transcript & \texttt{[TRANSCRIBE]}, mask-predict & B & \\
 & Image captioning & image $\to$ caption & \texttt{[DESCRIBE]}, mask-predict & B & \\
\bottomrule
\end{tabularx}
\end{table}

\paragraph{Learning from a multi-tower teacher.}
A pooled embedding provides one target per example, which is far too little to learn
what a $16\times16$-pixel patch or a 40\,ms audio frame contains. We therefore take two kinds of
targets from the teacher and attach them at two depths of the student
(\S\ref{sec:objectives}). At layer 12 of 16, the student predicts the k-means codes of
the teacher's vision and audio features for masked patches and frames, in the manner
of HuBERT~\citep{hsu2021hubert} and BEiT-v2~\citep{peng2022beitv2}. At the last layer,
its pooled vector is matched to the teacher's embedding with a cosine loss, a loss on
the pairwise similarities within the batch, and a KL loss against the teacher's
similarity distribution over a bank of stored teacher vectors drawn from nearby k-means
clusters of the teacher space. The teacher's
outputs are computed once and stored as targets, and the student inherits none of its
weights. The remaining knowledge comes from the student's own objectives, which are
masked language modelling, cross-modal masked reconstruction of captions and
transcripts, and phrase segmentation.

\paragraph{Beyond the teacher.}
The student extends its teacher in capabilities and, on several tasks, in quality.
Speech recognition, captioning, segmentation and token-level fine-tuning are not
offered by the teacher at all. On the teacher's own tasks, the 16-layer Embedder matches
it on STS (83.1 vs.\ 82.8) and scores above it on the compositionality (45.4 vs.\ 38.6) and
vision-centric QA (61.1 vs.\ 52.1) task types of MIEB. The teacher's targets are a pooled
vector per input and a code per patch or frame, and neither encodes word order. We
tentatively attribute these gains to the token-level objectives that the student trains in
its shared trunk (\S\ref{sec:discussion}).

\needspace{8\baselineskip}
\paragraph{Contributions.}
\begin{itemize}[leftmargin=*,itemsep=1pt]
  \item We describe a single-trunk encoder for text, images and speech with modality
  experts and 2-D relative positions inside DeBERTa's disentangled attention, trained
  from scratch under a multi-tower teacher with targets split by depth
  (\S\ref{sec:model} and \S\ref{sec:objectives}).
  \item We release five models, which we call \sbase, \semb, \ssmall, \stiny and the
  \sdisc in the rest of the paper (full names in Table~\ref{tab:models}). The four embedding models share one vector space with the teacher,
  so vectors of any two of them, or of a model and the teacher, can be compared directly.
  Section~\ref{sec:results} reports their quality, speed and deployment footprint, including
  85.4 on GLUE for the \sdisc and int8 encoders of 75--269\,MB.
  \item We analyse the training recipe (\S\ref{sec:analysis}) and show that the trunk
  divides its work by depth, that the modality experts specialise strongly enough that
  they cannot be merged by weight averaging, that checkpoint averaging made a further
  learning-rate decay unnecessary, that per-vector distillation compresses a student's embedding space unless
  relational losses are added, and that in short runs contrastive fine-tuning lowered the
  quality of a well-distilled student.
\end{itemize}

\begin{table}[!htbp]
\centering
\small
\setlength{\tabcolsep}{4pt}
\caption{The released models. Active parameters are those a single token passes through (shared attention,
relative positions, one feed-forward expert and the pooler), without the 32.8M
word-embedding table, following the MTEB definition; model names give rounded counts. \sbase also
ships the heads for generation and segmentation (1M). }
\label{tab:models}
\begin{tabular}{l r r r l}
\toprule
Model & Layers & Total & Active & Role \\
\midrule
\base          & 16 & 300M & 115M & embeddings, captioning, ASR, segmentation \\
\emb           & 16 & 300M & 115M & embedding-only fine-tune of Base \\
\smallmodel    &  8 & 168M &  58M & 8 of 16 layers, distilled from \semb \\
\tinymodel     &  4 & 102M &  30M & 4 of 16 layers, distilled from \semb \\
\disc          & 16 & 300M & 115M & replaced-token detection, for fine-tuning \\
\bottomrule
\end{tabular}
\end{table}

\section{Related Work}
\label{sec:related}

\paragraph{Multimodal embedding models.}
CLIP~\citep{radford2021clip}, ALIGN~\citep{jia2021align} and
SigLIP~\citep{zhai2023siglip} align an image tower with a text tower by contrastive
training on hundreds of millions to billions of pairs, and CLAP
models~\citep{elizalde2023clap,wu2023laionclap} do the same for audio.
ImageBind~\citep{girdhar2023imagebind} and LanguageBind~\citep{zhu2024languagebind}
bind several modality encoders to one anchor modality. A more recent line of work turns
multimodal language models into embedders by contrastive fine-tuning
(E5-V~\citep{jiang2024e5v}, VLM2Vec~\citep{jiang2025vlm2vec}, GME~\citep{zhang2025gme}),
and these models inherit the size of the underlying language model.
Gemini Embedding~\citep{lee2025geminiembedding} and the natively multimodal Gemini
Embedding~2~\citep{shanbhogue2026geminiembedding2} are large embedders built on Gemini, and
EmbeddingGemma~\citep{vera2025embeddinggemma} and \teacher~\citep{embeddinggemma2} bring
strong quality to a smaller scale. \teacher, our teacher, is built on Gemma~4, distilled from
Gemini Embedding~2, and keeps separate text, vision and audio towers. Compact variants such as MobileCLIP~\citep{vasu2024mobileclip} distil each tower into a
smaller tower of the same modality. We instead distil all three towers
into one shared trunk that shares neither weights nor tokenizer with the teacher.

\paragraph{One model for several roles.}
Text stacks usually derive embedding models, fine-tunable decision models
(classifiers, taggers and extraction models such as GLiNER~\citep{zaratiana2024gliner,stepanov2024gliner}
and GLiClass~\citep{stepanov2025gliclass}) and generators from different pre-trained
backbones, and an encoder that is strong in one role is often weak in another. For
example, replaced-token-detection encoders are strong for classification but weak as
embedding backbones~\citep{warner2024modernbert,shtopko2026modernelectra}. Our prior work, GLiFormer~\citep{stepanov2026gliformer}, combines a shared encoder
with task-specific heads for classification and structured extraction,
including document understanding through joint encoding of text and
projected image patches. The present work studies a shared backbone
pre-trained for embeddings, decisions and generation across text,
images and speech. In vision and
language, FLAVA~\citep{singh2022flava} and BEiT-3~\citep{wang2023beit3} serve retrieval
and understanding with one model. OFA~\citep{wang2022ofa} and
Florence-2~\citep{xiao2024florence2} cast many vision tasks as generation with an
encoder--decoder, while Unified VLP~\citep{zhou2020unifiedvlp} and BEiT-3 caption with one
shared Transformer through self-attention masks, after sequence-to-sequence pre-training or
caption fine-tuning. None of these models covers speech. We are not aware of a compact model that acts at once as an embedding model,
a fine-tunable decision model and a generator for text, images and speech.

\paragraph{Shared trunks and modality experts.}
VATT~\citep{akbari2021vatt} trains one modality-agnostic transformer on video, audio
and text with contrastive losses, and Omni-C~\citep{omnic2026} trains one dense encoder
on images, audio and text with contrastive learning within each modality.
SLAM~\citep{bapna2021slam} and mSLAM~\citep{bapna2022mslam} train one encoder on speech and
text with masked prediction for both, as a backbone for fine-tuning rather than as an
embedding model. VLMo~\citep{bao2022vlmo} introduced shared self-attention with
modality-specific feed-forward experts, which BEiT-3~\citep{wang2023beit3} scaled to
1.9B parameters and ONE-PEACE~\citep{wang2023onepeace} extended to audio in a 4B model trained with contrastive
and denoising objectives, whereas
LIMoE~\citep{mustafa2022limoe} uses learned routing. In early-fusion generative models,
MoMa~\citep{lin2024moma} assigns tokens to modality-specific expert groups by a fixed rule,
with learned routing inside each group, and Mixture-of-Transformers~\citep{liang2025mot}
separates all non-embedding parameters by modality while attending over the whole sequence. We use fixed modality experts at
115M active parameters, obtain them by sparse upcycling~\citep{komatsuzaki2023upcycling}
of a dense multimodal model, and study how they specialise.

\paragraph{Masked prediction of teacher-derived targets.}
BEiT~\citep{bao2022beit} predicts discrete tokens of masked image patches and
MAE~\citep{he2022mae} their pixels, while BEiT-v2~\citep{peng2022beitv2} predicts targets
derived from a CLIP teacher, which carry much
richer semantics. For speech, wav2vec~2.0~\citep{baevski2020wav2vec2} masks spans after
the convolutional front end, HuBERT~\citep{hsu2021hubert} predicts k-means codes of
masked frames, and WavLM~\citep{chen2022wavlm} adds denoising. Joint masking of images and captions in M3AE~\citep{geng2022m3ae} and
MaskVLM~\citep{kwon2023maskvlm} shows that the text has to be masked heavily before the
model uses the image. Our objective predicts k-means codes of a teacher's vision and
audio features for both modalities in one trunk, together with masked words.

\paragraph{Embedding distillation.}
Embedding models are usually distilled by matching pooled vectors, as in EmbeddingGemma and
LEAF~\citep{leaf2025}. Relational distillation~\citep{park2019rkd,tung2019spkd} matches pairwise
similarities. CRD~\citep{tian2020crd} contrasts student and teacher representations against
a memory bank of negatives, and SEED~\citep{fang2021seed} and
CompRess~\citep{abbasi2020compress} match the student to the teacher's similarity
distribution over a queue of teacher vectors.
Our bank loss follows SEED and draws the bank for each example from teacher vectors in
nearby clusters of a pool of about 110M vectors. AM-RADIO~\citep{ranzinger2024radio} distils several
vision teachers into one backbone, and SONAR~\citep{duquenne2023sonar} distils speech into
the space of a text teacher. We
distil a text, a vision and an audio tower into one trunk. Distilling a student into the
teacher's space also makes their vectors interchangeable, which multilingual
sentence-embedding distillation~\citep{reimers2020multilingual} exploits and
backward-compatible training~\citep{shen2020bct} targets explicitly, and
\S\ref{sec:results:space} tests this property across \sbase and the three Embedders.

\paragraph{Weight averaging.}
Averaging weights along a trajectory, as in SWA~\citep{izmailov2018swa} and
LAWA~\citep{kaddour2022lawa}, or across fine-tuned
models~\citep{wortsman2022soups} finds better solutions, and with warmup--stable--decay
schedules~\citep{hu2024minicpm,hagele2024scaling} averages of stable-phase checkpoints
approach the effect of a decay. We confirm this for a multimodal model and test whether
a decay adds anything on top of the average.

\paragraph{Non-autoregressive generation.}
Mask-Predict~\citep{ghazvininejad2019maskpredict} decodes by iterative, confidence-ordered
mask filling, and masked diffusion language
models~\citep{sahoo2024mdlm,nie2025llada} formalise this view. LLaDA decodes in blocks
to avoid predicting the end of the sequence too early, a failure that we also observe.
CTC recognisers~\citep{graves2006ctc} also transcribe with an encoder alone but are
trained for recognition only, and other non-autoregressive recognisers and diffusion
vision--language models rely on dedicated generators. In our model the embedding encoder
itself fills the masks.

\paragraph{Segmentation from embeddings.}
CLIPSeg~\citep{luddecke2022clipseg} localises text queries by comparing text and patch
embeddings, and MaskFormer~\citep{cheng2021maskformer} and SAM~\citep{kirillov2023sam}
predict masks from a query embedding and per-pixel embeddings. Our segmentation task
applies the same mask-query principle inside the encoder.

\paragraph{Encoder pre-training.}
BERT~\citep{devlin2019bert}, RoBERTa~\citep{liu2019roberta} and
ELECTRA~\citep{clark2020electra} established masked and replaced-token pre-training.
DeBERTa~\citep{he2021deberta,he2023debertav3} added disentangled relative attention, and
ModernBERT~\citep{warner2024modernbert}, Ettin~\citep{weller2025ettin} and
mmBERT~\citep{marone2025mmbert} scaled the recipe further. Our earlier work,
ModernELECTRA~\citep{shtopko2026modernelectra}, trains compact DeBERTa encoders with
replaced-token detection against a frozen generator and introduces FlashDeBERTa, a set
of fused kernels for disentangled attention. The present work builds on its training
framework and kernels, extends the kernels with 2-D positions, and reuses its
frozen-generator recipe for the \sdisc.

\section{Model}
\label{sec:model}

\begin{figure}[!htbp]
\centering
\includegraphics[width=\linewidth]{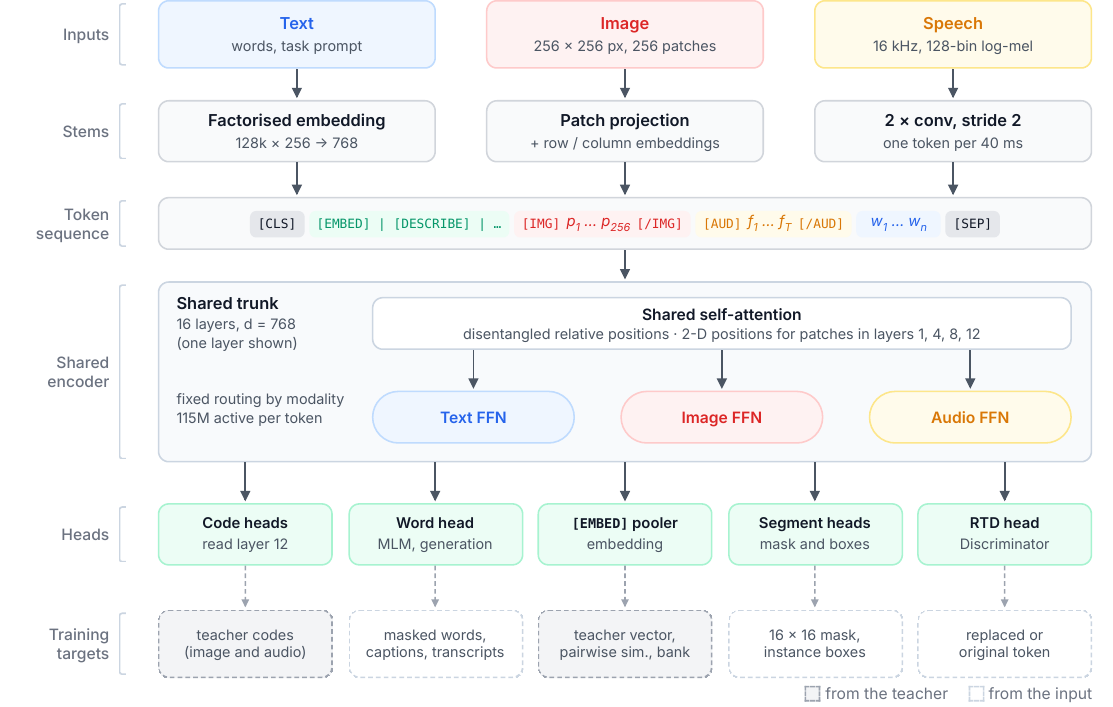}
\caption{Overview of \omni. Text tokens, image patches and audio frames enter one
trunk through thin stems (1.4M parameters for the two media stems) and share
every attention layer. Each layer has one feed-forward expert per modality, chosen
by a fixed rule. Codes of masked patches and frames are predicted from layer 12;
words, the pooled embedding and the segmentation masks are read from the last
layer. Dashed boxes are training targets; only the codes and the embedding targets
come from the teacher.}
\label{fig:overview}
\end{figure}

\omni is one bidirectional transformer that reads text, images and audio in one
sequence (Figure~\ref{fig:overview}). This section describes the trunk, the input
stems, the 2-D positions of image patches, the modality experts, and the task tokens
and heads, and Table~\ref{tab:params} lists the parameters.

\subsection{Trunk}
\label{sec:model:trunk}

The trunk is a post-LayerNorm DeBERTa-v2 encoder~\citep{he2021deberta} with 16 layers,
hidden size $d=768$, 12 heads and a feed-forward width of 3072. We chose DeBERTa for its
sample efficiency at small scale~\citep{he2023debertav3,shtopko2026modernelectra} and
for its purely relative positions, which extend naturally to two dimensions and to long
inputs. For a query token $i$ and a key token $j$, the attention score is
\begin{equation}
  s_{ij} = \frac{\mathbf{q}_i^{\top}\mathbf{k}_j
          + \mathbf{q}_i^{\top}\mathbf{r}^{k}_{\delta(i,j)}}{\sqrt{2d_h}},
  \label{eq:attn}
\end{equation}
where $d_h$ is the head dimension, $\mathbf{r}^{k}_{\delta}$ is the key projection of a
learned relative-position embedding, and $\delta(i,j)$ is the bucket of the distance
$p_i-p_j$ between the positions of the two tokens. Each direction has 512 buckets.
Distances up to 255 receive their own bucket, and longer distances up to the maximum length
of 8192 share the remaining logarithmically spaced buckets.
DeBERTa adds two position terms to the content score, content-to-position and
position-to-content, and we keep only the first, which is the second summand of
Equation~\eqref{eq:attn}. In the ablation of \citet{he2021deberta}, removing either term
lowers MNLI accuracy by only 0.3--0.4 points, while the pair makes attention about 15\% more
expensive than the relative attention of XLNet~\citep{yang2019xlnet}.

The word embedding uses the DeBERTa-v3 vocabulary extended with our special tokens
(128{,}100 entries). It is factorised~\citep{lan2020albert} into a 256-dimensional table
of 32.8M parameters and a projection to 768 dimensions, whereas a full-width table would
hold 98M parameters, about as many as the whole active path. Dropout is set to zero in
all pre-training stages and in fine-tuning.

\subsection{Input stems}
\label{sec:model:stems}

Each modality enters the trunk through a thin, randomly initialised stem, and a learned
modality embedding is added to every token. The preprocessing follows the teacher, so
both models see the same signal.
\begin{itemize}[leftmargin=*,itemsep=1pt]
  \item \textbf{Images} are resized to $256\times256$ without preserving the aspect
  ratio, scaled to $[-1,1]$ and cut into 256 patches of $16\times16$ pixels. A linear
  layer projects each patch. Masked patches are replaced by a learned vector, and learned
  row and column embeddings are added after masking so that a hidden patch keeps its
  position. A fixed square input gives exactly 256 tokens per image, needs no padding or
  cropping, and changes the teacher's retrieval on 600 Flickr8k images by little against
  native resolution (text-to-image R@1 84.3 against 85.5, image-to-text 86.3 against 84.5).
  \item \textbf{Audio} is represented as a 128-bin log-mel spectrogram at 16\,kHz with a
  20\,ms window and a 10\,ms hop, identical to the teacher's features. Two $3\times3$
  convolutions with stride 2 and a linear layer produce one token per 40\,ms, which
  aligns one-to-one with the teacher's audio tokens. As in
  wav2vec~2.0~\citep{baevski2020wav2vec2}, masked frames are replaced after the
  convolutions.
  \item \textbf{Text} uses the factorised word embedding.
\end{itemize}
The image and audio stems have 1.4M parameters together. A sequence may hold any mix of
text, images and clips, with each medium wrapped in boundary tokens, as in
\[
\texttt{[CLS]}\ \langle\text{task}\rangle\ \texttt{[IMG]}\ p_1\ldots p_{256}\
\texttt{[/IMG]}\ \texttt{[AUD]}\ f_1\ldots f_T\ \texttt{[/AUD]}\ w_1\ldots w_n\
\texttt{[SEP]}.
\]

\subsection{2-D relative positions}
\label{sec:model:2d}

Image patches need two-dimensional positions. A dense 2-D relative bias, as in
Swin~\citep{liu2021swin} and iRPE~\citep{wu2021irpe}, costs
$B\times H\times L^2$ memory per layer for $B$ sequences of length $L$ and $H$ heads and rules out fused attention kernels. We therefore
keep Equation~\eqref{eq:attn} and change only the positions fed into it. Text and audio
tokens keep sequential positions, and patch $(y,x)$ of an image whose block starts at
position $s$ receives
\begin{equation}
  p = s + 32\,y + x .
  \label{eq:pos2d}
\end{equation}
Tokens after an image continue from its last patch at $s+495$, so positions stay unique
within a sequence. Horizontal offsets within an image lie between $-15$ and $15$, so any row stride of at least
31 maps every 2-D offset $(\Delta y,\Delta x)$ to a distinct integer distance. DeBERTa's
relative-position embeddings thereby become 2-D relative positions without new parameters,
and offsets of up to seven rows fall within the exact range of $\pm255$, while larger
vertical offsets share logarithmic buckets. We added per-token
positions to the forward and backward kernels of
FlashDeBERTa~\citep{shtopko2026modernelectra}, and with sequential positions the extended
kernels are bit-identical to the original ones. Layers 1, 4, 8 and 12 use 2-D
positions, which adds 1.8\% to the step time, and the other layers use sequential
positions.

\subsection{Modality experts}
\label{sec:model:experts}

Each layer has three feed-forward experts of the standard shape, one each for text,
images and audio. Tokens are routed by a fixed rule, as in VLMo~\citep{bao2022vlmo} and
BEiT-3~\citep{wang2023beit3}, without a learned router, load balancing or token dropping.
We call one training sequence a row and the image or clip it contains its medium. Image
patches go to the image expert and audio frames to the audio expert. Words, masked slots
and blank slots, the slots of a caption or transcript that hold no word
(\S\ref{sec:objectives:generation}), go to the text expert, including when
they form a caption or a transcript, and special tokens go to the expert of the row's
medium (the image expert if the row holds an image, otherwise the audio expert if it holds
a clip, otherwise the text expert).
Attention, relative positions and the pooler are shared.

Because the routing is fixed and special tokens follow the medium of their row, an input
of one modality never touches the experts of the other two. A deployment that needs only
one modality can load the shared layers together with the expert and the stem
of that modality and leave the remaining weights on disk. A text-only encoder then holds
148M parameters including the word-embedding table, and an image-only or audio-only
encoder, which needs only the embeddings of its special tokens, about 115M, against 300M for the full model. Each of
them computes exactly the same embeddings as the full model.

The experts are introduced after the first training stage by sparse
upcycling~\citep{komatsuzaki2023upcycling} (\S\ref{sec:training:phase2}). Each expert
starts as an exact copy of the dense FFN, including its optimiser moments, so the
upcycled model initially computes the same function as the dense one. Three experts
triple the FFN capacity at an unchanged cost per token (Table~\ref{tab:params}).

\begin{table}[!htbp]
\centering
\small
\setlength{\tabcolsep}{6pt}
\caption{Parameters of the 16-layer model. Active parameters are those a single token passes through. The
8- and 4-layer students keep the stems and embeddings and half or a quarter of the layers
(168M total and 58M active, and 102M and 30M).}
\label{tab:params}
\begin{tabular}{l r l}
\toprule
Part & Parameters & Used by \\
\midrule
Word embeddings (32.8M table of 128{,}100 $\times$ 256, projection) & 33.0M & text tokens \\
Self-attention, 16 layers & 37.8M & all tokens \\
Relative positions, modality embeddings, pooler & 1.4M & all tokens \\
Text expert, 16 layers  & 75.6M & words; special tokens of text-only rows \\
Image expert, 16 layers & 75.6M & patches; special tokens of image rows \\
Audio expert, 16 layers & 75.6M & frames; special tokens of audio rows \\
Image stem (patch projection, row/column embeddings) & 0.6M & images \\
Audio stem (two convolutions, projection) & 0.8M & audio \\
\midrule
\textbf{Total (released encoder)} & \textbf{300.4M} & \\
\textbf{Active per token (without / with word embeddings)} & \textbf{115M / 148M} & \\
\midrule
Word and segmentation heads (shipped with Base) & 1.0M & generation, segmentation \\
Code heads & 9.1M & training only \\
\bottomrule
\end{tabular}
\end{table}

\subsection{Task tokens, prompts and pooling}
\label{sec:model:tasks}

The second token of a sequence selects the task. \texttt{[EMBED]} requests an
embedding, \texttt{[DESCRIBE]} a caption, \texttt{[TRANSCRIBE]} a transcript and
\texttt{[SEGMENT]} a phrase mask, and rows without a task token are
masked-language-modelling rows. The embedding is the final state at \texttt{[EMBED]}, passed
through a linear layer and L2-normalised, and one pooler serves all modalities.

A dedicated embedding token keeps \texttt{[CLS]} free for other uses. Reading the
embedding at \texttt{[CLS]} would give masked-language-modelling rows and text-embedding
rows the same layout, \texttt{[CLS] text [SEP]}, so the pooling loss would also shape the
\texttt{[CLS]} state of every masked-language-modelling row. With \texttt{[EMBED]}, which is initialised as a copy of \texttt{[CLS]} when Stage~2
begins (\S\ref{sec:training:phase2}), \texttt{[CLS]} carries no pooling loss and remains available to downstream
classifiers, similar to the separate distillation token of DeiT~\citep{touvron2021deit}.

Text to be embedded is preceded by the teacher's own task prompt, written as plain text,
for example \texttt{[CLS] [EMBED] task: search result | query:}
$\langle$text$\rangle$ \texttt{[SEP]}. The prompt matches the role of the text (query,
document, sentence similarity, classification or clustering). Student, teacher and
client libraries share one prompt dictionary, and a student can replace the
teacher as a query encoder without code changes. Images and audio are embedded without
a prompt.

\subsection{Heads}
\label{sec:model:heads}

\begin{itemize}[leftmargin=*,itemsep=1pt]
  \item The \textbf{word head} is a DeBERTa MLM head on the last layer, tied to the word
  embeddings. It serves masked language modelling, the reconstruction of captions and
  transcripts, and generation.
  \item Two \textbf{code heads} on layer 12 predict 8192 image codes and 2048 audio codes.
  The intent is that layers 1--12 encode the modalities, as the teacher's towers do, and
  that layers 13--16 map them into the shared space, as the teacher's text model does.
  \S\ref{sec:analysis:layers} confirms this division. The code heads are used only in
  training.
  \item The \textbf{segmentation heads} project the \texttt{[SEGMENT]} state
  $\mathbf{h}_q$ and each patch state $\mathbf{h}_j$ with two small MLPs to 256
  dimensions, and the logit of patch $j$ is
  $z_j=\mathrm{MLP}_q(\mathbf{h}_q)^{\top}\mathrm{MLP}_k(\mathbf{h}_j)/\sqrt{256}$, as in
  MaskFormer and SAM~\citep{cheng2021maskformer,kirillov2023sam}. A box head predicts the
  distances from each object patch to the sides of its instance, as in
  FCOS~\citep{tian2019fcos}, and non-maximum
  suppression over these boxes separates instances of the same class.
\end{itemize}

\subsection{Implementation}
\label{sec:model:impl}

Training runs on FlashDeBERTa~\citep{shtopko2026modernelectra}, a set of fused Triton
kernels for disentangled attention that store no $L\times L$ matrix. Padding is removed
before the first layer and restored after the last, so all layers process only the real
tokens of the batch. On our mixed batches this makes a training step 1.6$\times$ faster
and saves 12\,GB of memory per GPU. For release we wrote a standard implementation for
the \texttt{transformers} library with its own image processor, audio feature extractor,
processor and a mask-predict \texttt{generate()} method. It reproduces the training model
exactly in fp32 and to a cosine of 0.999 in bf16, and the fused kernels can be enabled after
loading for GPU inference (Appendix~\ref{app:usage}).

\section{Training Objectives}
\label{sec:objectives}

All objectives are trained jointly in mixed batches. In Stages~1 and~2, every optimiser step contains
masked-language-modelling rows, embedding rows for each modality, cross-modal rows for
images and audio, and segmentation rows. This section defines the objectives, and
\S\ref{sec:training} and Appendix~\ref{app:hparams} give their weights and quotas in
each stage.

\subsection{Teacher targets}
\label{sec:objectives:teacher}

The teacher, \teacher~\citep{embeddinggemma2}, is used only offline. Every target is
computed once and stored next to the training data. The teacher receives exactly the
input that the student receives, that is, the same $256\times256$ image, the same audio
and the same text with a task prompt. We take two kinds of targets from it.

\paragraph{Pooled embeddings.}
For every image, clip and text we store the teacher's normalised 768-dimensional
embedding $\mathbf{t}$. The teacher's audio encoder accepts at most 30\,s, and for longer
clips the target is the teacher's text embedding of the transcript.

\paragraph{Discrete patch and frame codes.}
For a $256\times256$ image, the teacher's vision encoder produces a $16\times16$ grid of
features aligned one-to-one with our patches, and its audio encoder produces one feature
per 40\,ms, aligned one-to-one with our audio tokens. As in HuBERT~\citep{hsu2021hubert}, we
quantise these 512-dimensional features with k-means into 8192 image codes and 2048 audio
codes and store the code of every patch and frame, and as in
BEiT~\citep{bao2022beit,peng2022beitv2} the student predicts the codes of masked positions. The codebooks are well used, with a perplexity of 7635 for images and 1843 for
audio. Storing codes instead of features also keeps the targets compact (\S\ref{sec:data}).

We use neither the teacher's text token states nor its weights or architecture. The token-level knowledge of text comes from
masked language modelling.

\subsection{Masked language modelling}
\label{sec:objectives:mlm}

Text rows are masked as in BERT~\citep{devlin2019bert} at a rate of
30\%~\citep{wettig2023mask}, with 80\% \texttt{[MASK]}, 10\% random and 10\% unchanged
tokens. The word head predicts the original tokens. The cross-entropy is averaged over
all word targets of the batch, which include masked text, masked caption and transcript
words, end positions and blank slots (\S\ref{sec:objectives:generation}).

\subsection{Embedding distillation}
\label{sec:objectives:embed}

An embedding row contains one unmasked input, and three losses train the student's
pooled vector $\mathbf{s}$ towards the teacher's vector $\mathbf{t}$ of the same input. Both
vectors are L2-normalised, and $N$ is the number of embedding rows in a micro-batch.

\paragraph{Cosine loss.}
The first loss is
\begin{equation}
  \mathcal{L}_{\cos} = \frac{1}{N}\sum_{i=1}^{N}\big(1 - \mathbf{s}_i^{\top}\mathbf{t}_i\big),
  \label{eq:cos}
\end{equation}
which equals half the squared distance between the normalised vectors.

\paragraph{Similarity loss.}
A per-example loss constrains each vector separately and says nothing about how two
inputs relate to each other. Following relational distillation~\citep{park2019rkd}, we
also match all pairwise cosines within the micro-batch, across modalities,
\begin{equation}
  \mathcal{L}_{\mathrm{sim}} = \frac{1}{N(N-1)}\sum_{i\neq j}
  \Big(\mathbf{s}_i^{\top}\mathbf{s}_j - \mathbf{t}_i^{\top}\mathbf{t}_j\Big)^2 .
  \label{eq:sim}
\end{equation}
With 63 embedding rows per micro-batch in Stage~2 and 128 in the embedding-only stages,
this loss covers 2k--8k pairs per micro-batch, including image--caption, clip--transcript
and image--clip pairs. It is invariant
to a global rotation of the student space and thus complements $\mathcal{L}_{\cos}$. Its
weight is 10 in pre-training and 30 for the students. For \semb it is set per modality, 10
for text and 60 for images and audio, and a pair takes the weight of the modality of row
$i$. These values make its gradient comparable to that of $\mathcal{L}_{\cos}$
(\S\ref{sec:training:embedder}).

\begin{figure}[!htbp]
\centering
\includegraphics[width=\linewidth]{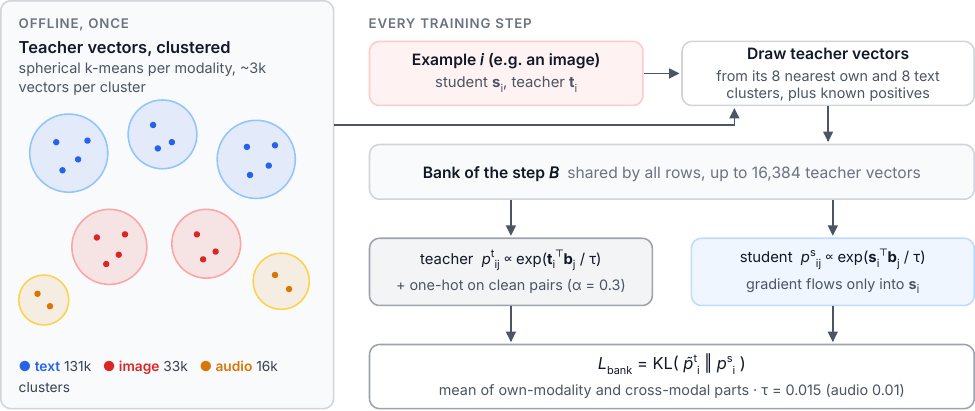}
\caption{The teacher bank (\S\ref{sec:objectives:bank}). Teacher vectors are
clustered offline per modality. Each embedding row of a step draws teacher vectors
from its nearest clusters and adds its known positives, and the union forms one bank.
The student's similarity distribution over the bank is matched to the teacher's,
with temperature $\tau=0.015$ ($0.01$ for audio).}
\label{fig:bank}
\end{figure}

\paragraph{Teacher-bank loss.}
\label{sec:objectives:bank}
Random batches contain mostly unrelated pairs, so $\mathcal{L}_{\mathrm{sim}}$ mainly
teaches the coarse structure of the space. Fine distinctions, for example between two
dog breeds or between two near-duplicate passages, require comparisons with close
neighbours. We therefore compare each student vector with a bank $\mathcal{B}$ of
teacher vectors drawn from the neighbourhoods of the examples in the teacher space and
match the teacher's similarity distribution over that bank (Figure~\ref{fig:bank}),
\begin{equation}
  p^{t}_{ij} \propto \exp(\mathbf{t}_i^{\top}\mathbf{b}_j/\tau),
  \qquad
  p^{s}_{ij} \propto \exp(\mathbf{s}_i^{\top}\mathbf{b}_j/\tau),
  \qquad
  \mathcal{L}_{\mathrm{bank}} = \frac{1}{N}\sum_i \mathrm{KL}\big(\tilde{p}^{t}_{i}\,\|\,p^{s}_{i}\big),
  \label{eq:bank}
\end{equation}
where $j\in\mathcal{B}$ and $\tilde{p}^t$ is the teacher distribution, optionally mixed
with a one-hot target. Bank entries that duplicate the example's own target are left out. Gradients flow only into $\mathbf{s}_i$. The bank is fixed, so it
needs no refresh, momentum encoder or gathering across devices. This is the SEED
form~\citep{fang2021seed} of contrastive distillation, in which the teacher determines
how similar each negative should be.

We cluster the roughly 530M stored teacher vectors with spherical k-means, separately per
modality, into neighbourhoods of about 3k vectors (131k text, 33k image and 16k audio
clusters). During training, bank vectors are drawn from a fixed random 20\% of each
cluster, about 110M vectors in total. Each example is linked to its 8 nearest clusters in
its own modality, and images and audio are also linked to their 8 nearest text clusters.
On each GPU, one bank $\mathcal{B}$ of up to 16{,}384 teacher vectors is built per optimiser
step and shared by all rows of the step. Each embedding row contributes an equal share of
vectors drawn from its clusters, about 30 per row in Stage~2, and the vectors drawn for
other rows act as easier negatives. The known positives of an example are
always added, because random sampling would rarely draw them. These are the caption of
an image, the transcript of a clip, the label of a labelled image and the other side of
a text pair.

Teacher cosines within a neighbourhood lie in a narrow band, and a common temperature
such as $0.05$ would make the teacher distribution almost flat. We set $\tau$ so that the
teacher's perplexity over a bank is in the tens, which gives $\tau=0.015$ for text and
images and $0.01$ for audio, and each pair of modalities uses the temperature of the row's
modality.

A single softmax over a mixed bank would also suffer from the modality gap. Other images
are typically closer to an image than any text, and the image's own caption would receive
almost no probability. We therefore split the bank into the entries of the row's own
modality and the entries of the modality it is paired with, apply
Equation~\eqref{eq:bank} to each part and average the two terms. For an image or a clip the
second part holds texts, and for a caption or transcript it holds images or clips. Other
texts have only the first part.

Finally, for sources whose pairs are reliably correct, such as question--answer and
query--passage pairs, duplicate questions, entailment pairs, curated labels, and speech
with its transcript, we mix a one-hot target into the teacher distribution,
$\tilde{p}^t = (1-\alpha)\,p^t + \alpha\,\mathbf{1}[\text{positive}]$ with $\alpha=0.3$, spread
evenly over the known positives in the part of the bank that holds them. A larger share would turn
the loss into a hard InfoNCE~\citep{oord2018cpc} and discard the teacher's knowledge of other correct
answers. Noisy sources use the pure teacher distribution.

\subsection{Cross-modal masked reconstruction}
\label{sec:objectives:cross}

A cross row holds an image with its caption or a clip with its transcript, and both
sides are partly masked, as in
\[
\texttt{[CLS] [DESCRIBE] [IMG]}\ p_1\ldots p_{256}\ \texttt{[/IMG]}\ w_1\ldots w_n\ \texttt{[SEP]},
\]
and audio cross rows start with \texttt{[TRANSCRIBE]} in the same position.
Masked words are predicted from the last layer, and the code heads predict masked
patches or frames from layer 12 with
\begin{equation}
  \mathcal{L}_{\mathrm{code}} = -\frac{1}{|M|}\sum_{j\in M}\log p_\theta\big(c_j \mid \mathbf{h}^{(12)}_j\big),
  \label{eq:code}
\end{equation}
where $M$ is the set of masked patches or frames and $c_j$ are their teacher codes.
$\mathcal{L}^{\mathrm{img}}_{\mathrm{code}}$ and $\mathcal{L}^{\mathrm{aud}}_{\mathrm{code}}$ denote
Equation~\eqref{eq:code} for image patches and audio frames.

\paragraph{Coupled masking.}
A lightly masked text can be reconstructed without looking at the medium, and a
lightly masked medium can be reconstructed without looking at the text. We therefore draw
one $u\sim\mathcal{U}(0,1)$ per row and move the two masking rates in opposite directions,
\begin{equation}
  r_{\mathrm{text}} = 0.25 + 0.75\,u, \qquad r_{\mathrm{media}} = 0.75\,(1-u).
  \label{eq:coupled}
\end{equation}
When the text is fully hidden, the medium is fully visible, which corresponds to
generation. When most of the medium is hidden, most of the text is visible, and the model
learns to reconstruct the medium from language. Image patches are masked in rectangular
blocks as in BEiT~\citep{bao2022beit}, and audio frames in spans of 400\,ms, a span
length common in speech pre-training~\citep{baevski2020wav2vec2,hsu2021hubert}.
Masked caption and transcript words are replaced by \texttt{[MASK]} (90\%) or by a random
token (10\%) and never kept unchanged, so a fully masked text reveals nothing.

\paragraph{Content-weighted caption masking.}
Uniform masking mostly hides frequent words, which the language prior predicts without
the image. For captions we mask each word with a probability proportional to
$f_w^{-0.5}$, where $f_w$ is the corpus frequency of the word, clipped to $[0.05,0.8]$ and
rescaled so that the expected rate equals $r_{\mathrm{text}}$, so that rare content words carry a
larger share of the image-conditioned signal. Transcripts are masked uniformly.

\paragraph{Long clips.}
A clip that does not fit next to its full transcript is left out of cross rows instead
of being truncated, since a truncated clip paired with a complete transcript would teach
the model to write words it never heard. A small share (5\%) of the audio cross rows
contains silence or noise with an empty transcript.

\subsection{Generation by mask filling}
\label{sec:objectives:generation}

\paragraph{Decoding.}
To caption an image or transcribe a clip, the model reads the medium followed by $S$
masked slots and fills them iteratively. Each forward pass fixes the most confident slot, or every slot above a threshold,
fixed slots are never re-masked, and only the leftmost $W$ open slots compete for the
next position (block decoding). In a comparison on held-out clips, fixing one confident slot
per pass gave a WER about a third lower than filling all slots at once and also lower than
re-masking schemes and strict left-to-right order, and blocks of 16 slots lowered it by a
further 8\% relative. Appendix~\ref{app:layouts} gives the full procedure, including the
number of slots $S$. Three additions to training let the model decide the length and the
end of the text itself.

\paragraph{End positions.}
A random number of \texttt{[SEP]} targets is appended after the text and masked like
words, so the model learns where the text ends. For speech, whose length is determined
by the audio, half of the rows draw the number of end positions from zero up to the whole
remaining row and the other half from 0 to 64. Caption generation rows draw it from 0 to 64. With a full-length tail, confidence-ordered decoding would fix the last end
position first and close the caption too early, the early end-of-sequence failure of masked
diffusion models such as LLaDA~\citep{nie2025llada}. Block decoding also prevents this
failure, because only the leftmost $W$ slots compete.

\paragraph{Blank slots.}
When there are more slots than words, the extra slots tend to be filled with repeated
words. We insert up to 10\% extra masked slots at random positions of a transcript with
the target \texttt{[BLANK]}, which decoding removes. The model thereby learns to detect
slots that hold no word. Together with the 10\% of random tokens, this teaches the model to
handle both substituted and inserted words.

\paragraph{Generation rows.}
Coupled masking almost never combines a fully visible medium with a partly visible text,
although this is the state of every decoding step after the first. We turn
30\% of the cross rows into generation rows, in which the medium is fully visible and the
text is masked at a rate drawn from $\mathcal{U}(0.15,1)$. Half of these rows imitate
block decoding, with a visible prefix, a partly masked window of 8--32 tokens after it,
and a fully masked remainder. At equal training budget, generation rows raise the gap in
word accuracy between reconstructing a caption with and without its image, at 80\% caption
masking, from 6.5 to 11.0 points.

\subsection{Phrase segmentation}
\label{sec:objectives:segment}

A segmentation row has the form
\texttt{[CLS] [SEGMENT] [IMG]}\ $p_1\ldots p_{256}$\ \texttt{[/IMG]} \emph{phrase}
\texttt{[SEP]} and comes with a $16\times16$ target mask. A patch is positive if at least
30\% of it belongs to the object, ignored if it is covered by less than 30\%, and negative if it is not covered at
all. As in MaskFormer~\citep{cheng2021maskformer}, the loss is a per-patch binary
cross-entropy plus a soft Dice loss~\citep{milletari2016vnet} on rows that contain the object, and the box head is
trained with an L1 loss on log-distances and a GIoU loss~\citep{rezatofighi2019giou}. About 38\% of the rows are
negatives whose phrase names an absent object, and half of them are mined with our own
model from phrases on which it fires falsely, so that the model learns that a described
object may not be present. Although it takes a small share of the batch, segmentation is
the only task that ties words to image regions with explicit supervision.

\subsection{Total loss}
\label{sec:objectives:total}

The training loss is the weighted sum
\begin{equation}
  \mathcal{L} = \mathcal{L}_{\mathrm{word}}
  + \mathcal{L}^{\mathrm{img}}_{\mathrm{code}} + \mathcal{L}^{\mathrm{aud}}_{\mathrm{code}}
  + \mathcal{L}_{\cos} + \lambda_{\mathrm{sim}}\mathcal{L}_{\mathrm{sim}}
  + \lambda_{\mathrm{bank}}\mathcal{L}_{\mathrm{bank}}
  + \lambda_{\mathrm{seg}}\mathcal{L}_{\mathrm{seg}} + \lambda_{\mathrm{box}}\mathcal{L}_{\mathrm{box}},
  \label{eq:total}
\end{equation}
where $\mathcal{L}_{\mathrm{word}}$ is the cross-entropy over all word targets. Each term
is averaged over its targets in the whole optimiser step, and $\mathcal{L}_{\mathrm{sim}}$ and
$\mathcal{L}_{\mathrm{bank}}$, which compare rows with each other, are computed per
micro-batch and averaged over the micro-batches of the step. The weight of a task therefore
does not depend on how its rows are distributed across micro-batches. The students add a
cosine loss on token states (\S\ref{sec:training:students}), and the \sdisc replaces
$\mathcal{L}_{\mathrm{word}}$ by a replaced-token-detection loss (\S\ref{sec:training:disc}).
Table~\ref{tab:stages} lists the weights for each stage.

\section{Data}
\label{sec:data}

This section describes the training data by modality, content type, scale and
processing. All data is in English. Table~\ref{tab:data1} summarises the pre-training pool, and
Table~\ref{tab:data2} the data added in the second stage.

\begin{table}[!htbp]
\centering
\small
\setlength{\tabcolsep}{5pt}
\caption{Pre-training pool of the first stage. Teacher targets are pooled embeddings and k-means
codes of the teacher's vision or audio features, one per patch or 40\,ms frame. Sizes count
examples unless stated otherwise.}
\label{tab:data1}
\begin{tabular}{l r l l}
\toprule
Data & Size & Content & Teacher targets \\
\midrule
Text (MLM) & $\approx$900B tokens & English web, documents, code, science, law, news, books & -- \\
Image--text pairs & 87.9M & mostly long synthetic captions; product titles; artworks & vector, 256 codes \\
Speech--transcript pairs & 62.6M ($\approx$180k h) & web-video and audiobook speech, $\le$30\,s & vector, 25 codes/s \\
Texts with teacher vectors & 289.7M & captions, transcripts, corpus passages & vector \\
Segmentation & 2.02M & class names and referring phrases; 37.6\% negatives & -- \\
\bottomrule
\end{tabular}
\end{table}

\paragraph{Pre-training pool.}
The text corpus contains about 900B tokens from fourteen kinds of sources. Most of it is
educational web text, and the rest consists of documents, code, scientific and
biomedical literature, mathematics, legal text, news, encyclopaedic text and books. The
corpus is split by document length into rows of at most 512, 2048 and 8192 tokens, and
the first stage reads only the short rows. The 87.9M images are paired with English
text, mostly long and dense synthetic captions together with product titles and artwork
descriptions. The 62.6M speech clips, about 180k hours of at most 30\,s each, are paired
with transcripts and include speech from web videos and read audiobooks. Sources were
selected by how well the teacher matches their pairs. On samples of 100 pairs per
source, the teacher retrieves the correct caption or transcript with an R@1 of 95--100
among the 100 pairs for every selected source. We excluded non-speech audio because the teacher's audio
vectors do not align sounds with their descriptions. In addition, 289.7M texts carry
teacher text vectors, comprising all captions and transcripts and 139M passages held out
from the MLM corpus, and 2.0M segmentation rows pair images with class names or
referring phrases and $16\times16$ masks.

\begin{table}[!htbp]
\centering
\small
\caption{Data added in the second stage and the capability each addition targets. Sizes count
examples unless stated otherwise.}
\label{tab:data2}
\begin{tabularx}{\linewidth}{@{}l r Y l@{}}
\toprule
Data & Size & Content & Target \\
\midrule
Text pairs & 33.8M & query--passage, title--body, paraphrase and inference, classification & short queries \\
Long texts & 1.3M & 512--8192 tokens, document prompt & long documents \\
Long MLM rows & 110B tok. & documents of 2k and 8k tokens & long context \\
Labelled images & 11.8M & natural and man-made categories at fine granularity & fine-grained classes \\
Short captions & 13.1M & one-sentence captions of images in the pool & short queries \\
Speech clips & 1.47M & accented, conversational and question speech (2.3k h) & spoken queries \\
Long speech windows & 1.5M & 30--60\,s windows of consecutive segments (19k h) & long audio \\
Noise and rooms & 105 h & noise, sound events, music; 5{,}000 room responses & noisy speech \\
\bottomrule
\end{tabularx}
\end{table}

\paragraph{Second-stage additions.}
The second stage adds data for short queries, fine-grained classes, spoken queries and long
inputs (Table~\ref{tab:data2}). Text pairs are encoded by the teacher with the prompt of the
role of each side, and image labels also enter the bank as positives of their images. Every
source was reviewed on samples before use.

\paragraph{Noise augmentation.}
Half of all audio examples are mixed on the fly with up to two background noises
(household and environmental noise, sound events, music and babble) at 5--25\,dB SNR.
Of these, 30\% also receive simulated room reverberation and 20\% telephone or codec
degradation. As in WavLM~\citep{chen2022wavlm}, all targets are computed from the clean
clip. We calibrated the noise levels with an off-the-shelf speech recogniser so that the
speech remains intelligible.

\paragraph{Teacher passes.}
All teacher targets are computed once in bf16, with compiled vision and language
components and without padding. The 87.9M images take 17.5 hours and the 62.6M clips
about five hours on eight GPUs, and the pooled vectors agree with the reference pipeline
to a cosine of 0.9999.

\paragraph{Storage and streaming.}
Source files were streamed into memory, processed and deleted, so the raw collections were
never stored in full. Images are kept as $256\times256$ JPEG (about 20\,KB each on average), speech
clips in their original compressed codec (about 45\,KB per clip on average), and text pre-tokenised and
unpadded. Teacher targets are stored as 16-bit k-means codes and fp16 pooled vectors. The
features of all patches and frames would take about 23\,TB for the images and 16\,TB for
the clips, whereas their stored codes and pooled vectors take 0.3\,TB. In this form the data of both stages occupies about
12\,TB on the local disk of the training node, of which the pre-training pool accounts for
6.6\,TB (2.8\,TB of audio, 1.8\,TB of images, 1.7\,TB of text including its teacher vectors, and 0.3\,TB of
image and audio targets). Each task streams from its own shards, and loader processes decode images and
audio, resample speech to 16\,kHz, and mask and augment rows ahead of the GPU, where the
log-mel features are computed.

\section{Training}
\label{sec:training}

\begin{figure}[!htbp]
\centering
\includegraphics[width=\linewidth]{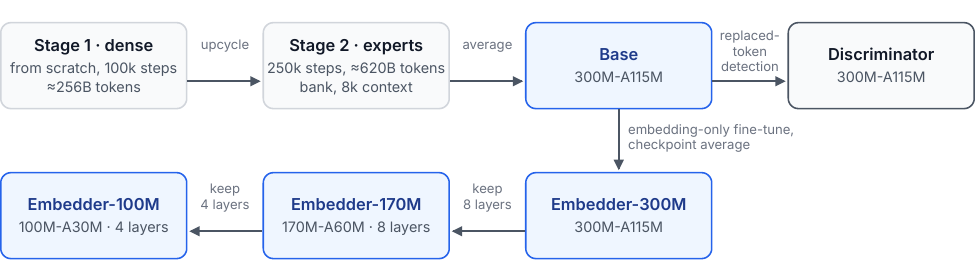}
\caption{Lineage of the released models (highlighted boxes). Both students are
distilled from \semb.}
\label{fig:lineage}
\end{figure}

Training follows a two-stage curriculum. A dense model is first pre-trained from
scratch (Stage~1) and then upcycled into modality experts and trained on an extended
mixture with longer context (Stage~2). Averaged Stage-2 checkpoints form the Base
model, from which \semb, the two students and the \sdisc are derived
(Figure~\ref{fig:lineage} and Table~\ref{tab:stages}).

\begin{table}[!htbp]
\centering
\small
\caption{Training stages. Every stage uses 8{,}192 rows per optimiser step on one node with
eight GPUs; tokens count text, patch and frame tokens and are approximate. Loss weights
refer to the word loss, image and audio codes, cosine, similarity, bank, segmentation and
box losses.}
\label{tab:stages}
\begin{tabularx}{\linewidth}{@{}l l r r c Y@{}}
\toprule
Stage & Starts from & Steps & Tokens & Peak LR & Objectives (weights) \\
\midrule
Stage 1, dense      & random init.        & 100k & 256B & $6\!\times\!10^{-4}$ & word 1, image codes 1, audio codes 1, cos 1, sim 10, seg 0.25, box 0.1 \\
Stage 2, experts    & Stage 1, upcycled   & 250k & 620B & $3\!\times\!10^{-4}$ & as Stage 1, + bank 0.075; seg 0.12, box 0.033 \\
Embedder-300M       & Base                & 40k  & 73B  & $4\!\times\!10^{-5}$ & cos 1, sim 10 (text) / 60 (media), bank 0.075 \\
Embedder-170M       & Embedder-300M, 8 layers & 55k  & 82B  & $4\!\times\!10^{-4}$ & pooled cos 1, token cos 1, sim 30, bank 0.075 \\
Embedder-100M       & Embedder-170M, 4 layers & 60k  & 89B  & $4\!\times\!10^{-4}$ & as Embedder-170M \\
Discriminator       & Base                & 30k  & 92B  & $1\!\times\!10^{-4}$ & RTD 1, seg 0.12, box 0.033 \\
\bottomrule
\end{tabularx}
\end{table}

\subsection{Setup}
\label{sec:training:common}

\begin{figure}[!htbp]
\centering
\includegraphics[width=\linewidth]{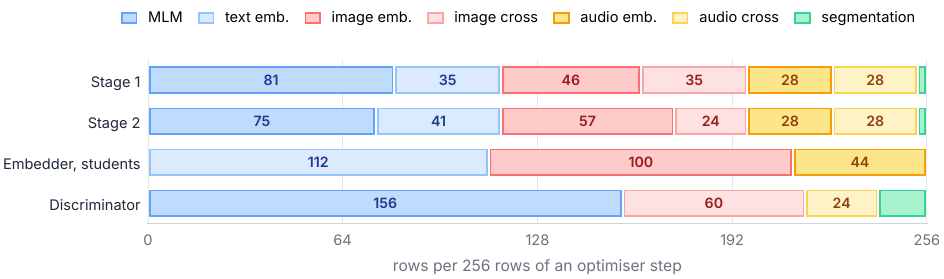}
\caption{Composition of an optimiser step. Each step of 8{,}192 rows is assembled from
fixed quotas per task (numbers are rows per 256). Cross rows combine masked reconstruction
and generation (\S\ref{sec:objectives:cross}, \S\ref{sec:objectives:generation}), and the
narrow segmentation share is 3 rows per 256 in Stages 1 and 2.
Masking settings are listed in Table~\ref{tab:app-masking}.}
\label{fig:mixture}
\end{figure}

All training runs on a single node with eight NVIDIA RTX PRO 6000 Blackwell GPUs
(96\,GB each), using PyTorch FSDP2~\citep{zhao2023fsdp}, bf16 autocast and fp32 master
weights. Training the full family took about 18 days on this node (about 140 GPU-days),
and computing the teacher targets, codebooks and neighbour banks about 31 more hours. We use
StableAdamW~\citep{wortsman2023stable} with $\beta=(0.9,0.98)$, $\epsilon=10^{-6}$ and a
weight decay of 0.01. Because StableAdamW bounds the update of each parameter by
$1/\max\big(1,\mathrm{RMS}(g/\sqrt{v})\big)$, no separate gradient clipping is used. The learning rate
follows a warmup--stable--decay (WSD) schedule~\citep{hu2024minicpm,hagele2024scaling}
with a $1-\sqrt{\cdot}$ decay to a fraction $r$ of the peak,
\begin{equation}
  \eta(t)=\eta_{\max}\cdot
  \begin{cases}
    t/T_{\mathrm w}, & t<T_{\mathrm w},\\
    1, & T_{\mathrm w}\le t<T_{\mathrm w}+T_{\mathrm s},\\
    r+(1-r)\Big(1-\sqrt{(t-T_{\mathrm w}-T_{\mathrm s})/T_{\mathrm d}}\Big),
       & \text{otherwise,}
  \end{cases}
  \label{eq:wsd}
\end{equation}
with the per-stage values in Table~\ref{tab:app-optim}.
With a WSD schedule, every checkpoint of the stable phase can serve as a starting point
for upcycling, for an early decay or for checkpoint averaging. Each optimiser step holds
8{,}192 rows assembled from fixed per-task quotas (Figure~\ref{fig:mixture}), so every
task and every parameter receives gradient in every step.

\subsection{Stage 1: dense pre-training}
\label{sec:training:phase1}

The Stage-1 model is the trunk of \S\ref{sec:model} with one dense FFN per layer. It is
trained on rows of up to 512 tokens with all objectives of \S\ref{sec:objectives} except
the bank loss. Measured in tokens, the mixture consists of 40\% masked language
modelling, 30\% embedding distillation, 29\% cross-modal reconstruction and generation,
and 1\% segmentation, and 56\% of the tokens are text, 27\% image patches and 17\% audio
frames. The peak learning rate of $6\times10^{-4}$ is the DeBERTa-v3 value for this batch
size~\citep{he2023debertav3} and is reached after a warmup of 6{,}250 steps that keeps the
post-LayerNorm trunk stable. The segmentation losses are ramped up between steps 1k and 8k and reach full
weight after the learning-rate peak, since they depend on visual features that form only
during training.

Since the model can generate text from cross-modal reconstruction alone
(\S\ref{sec:analysis:emergence}), generation becomes an explicit objective early in Stage~1, with end
positions, blank slots and generation rows (\S\ref{sec:objectives:generation}).

\paragraph{Transition to Stage 2.}
Benchmark evaluations of the dense model showed two limits. On tasks that matched its data,
such as speech retrieval, STS and speech recognition, it was already strong, while it was
weak on short labels and queries, fine-grained classes and noisy speech. At the same time
the shared FFN showed signs of saturation. Image retrieval improved only slightly between
checkpoints although the model had not completed one pass over the images, and the losses
of different tasks began to move in opposite directions, which indicates that the tasks
competed for the same capacity. Stage~2 therefore adds one expert per modality and data
aimed at these weaknesses.

\subsection{Stage 2: modality experts}
\label{sec:training:phase2}

Stage~2 continues from the final Stage-1 checkpoint (100k steps, $\approx$256B tokens) for
250k steps ($\approx$620B tokens), and Stage-2 steps are counted from its start. It differs
from Stage~1 in four respects.
\begin{itemize}[leftmargin=*,itemsep=1pt]
  \item Each FFN is upcycled into text, image and audio experts with copied optimiser
  moments (\S\ref{sec:model:experts}).
  \item Pooling moves to the \texttt{[EMBED]} token, and text targets use the teacher
  prompt of their role (\S\ref{sec:model:tasks}). Image cross rows are marked with
  \texttt{[DESCRIBE]} and audio cross rows with \texttt{[TRANSCRIBE]}, so that generation
  is requested by a task token, and the share of generation rows among image cross rows
  rises from 30\% to 45\%.
  \item The bank loss is added (\S\ref{sec:objectives:bank}).
  \item Rows may hold up to 8192 tokens, the second-stage data of \S\ref{sec:data} is
  added, and half of the audio rows are augmented with noise.
\end{itemize}
The quotas move rows from MLM and image reconstruction to text and image embeddings
(Figure~\ref{fig:mixture}). No dataset is repeated more than 15 times over the schedule,
and rows longer than 512 tokens are sampled at a quarter of their share in the corpus,
which keeps the step time below three seconds and still teaches the model to use long
contexts. On held-out documents of about 2.7k tokens, the cosine to the teacher's document
vector rises from 0.77 after Stage~1 to 0.91 after Stage~2.

\paragraph{Loss weighting.}
We set the loss weights from the measured contribution of every loss to the gradient norm
on the shared trunk. This matters most for the bank loss, which is new in Stage~2. Because the bank loss is a KL loss at a temperature of 0.015, its
gradient scales roughly as $1/\tau$. At a weight of 1.0 it provides 54\% of the total gradient norm on the shared
trunk, against 14\% for the image codes and 4\% for MLM, and its gradient is heavy-tailed, with
per-micro-batch outliers about 20 times its median, so it dominates the shared trunk. The low
temperature is needed for an informative teacher distribution
(\S\ref{sec:objectives:bank}), so we set the weight to 0.075, at which the bank
gradient is comparable to that of MLM and still provides most of the embedding gradient
(\S\ref{sec:analysis:bank}). The upcycled model trains at a peak learning rate of
$3\times10^{-4}$, half of the Stage-1 value, which \citet{he2024upcycling} found to perform
on par with the full pre-training peak when a dense model is upcycled into experts.

\paragraph{Checkpoint averaging and decay.}
In the stable phase, equal-weight averages of checkpoints raised Flickr30k R@1 by 3.6--6.5 points over
single checkpoints, and a learning-rate decay started from such an average did not improve it
further (\S\ref{sec:analysis:averaging}). This decay branch started at step 240k from the average of the
checkpoints at 150k--230k, at a learning rate of $10^{-4}$ that falls to $10^{-5}$ over
10k steps. \sbase averages checkpoints separately for two groups of parameters. The
shared, text and audio parameters are the equal-weight average of 37 checkpoints, 27 from
the stable phase (100k--230k steps) and 10 from the decay branch, and the image expert,
image stem and segmentation heads average the decay checkpoints at 245k--250k steps,
which gave the best image-to-text retrieval.

\subsection{Embedder-300M}
\label{sec:training:embedder}

\semb is an embedding-only fine-tune of \sbase. Every row is an embedding row of
text, images or audio, and MLM, reconstruction and segmentation are removed. The losses
are $\mathcal{L}_{\cos}$, $\mathcal{L}_{\mathrm{sim}}$ and $\mathcal{L}_{\mathrm{bank}}$,
and the learning rate is $4\times10^{-5}$. The data adds about 3M text pairs for
question answering, classification and graded similarity and about 1M labelled images of
fine-grained categories, all with teacher vectors.

The balance between the losses was again set by measuring gradients. With a larger bank
weight, the gradient of the bank loss on the image and audio experts was 4--5 times that
of $\mathcal{L}_{\cos}$, and the student's vectors drifted away from the teacher's. We therefore keep the bank
weight at 0.075 and anchor the space with a stronger similarity loss, 10 for text and 60
for images and audio. \semb is the equal-weight average of the checkpoints at 35k, 37.5k and 40k steps
($\approx$73B tokens). Compared with \sbase, it gains most on classification,
summarisation and retrieval (Table~\ref{tab:mteb-types}).

The teacher's own recipe ends with a contrastive stage~\citep{embeddinggemma2}. In short
runs, contrastive fine-tuning lowered the scores of our distilled student
(\S\ref{sec:analysis:infonce}), so \semb is trained by distillation only.

\subsection{Students with 8 and 4 layers}
\label{sec:training:students}

Because all modalities share one trunk, smaller models can be obtained by removing
layers. \ssmall keeps layers 1, 3, 5, 7, 10, 12, 14 and 16 of \semb,
that is, the first and the last layer and an even spread in between, and \stiny
keeps layers 1, 3, 6 and 8 of \ssmall. Removing layers from the post-LayerNorm
trunk degrades it sharply without further training, so each student is trained against
the frozen \semb with four losses.
\begin{itemize}[leftmargin=*,itemsep=1pt]
  \item A cosine loss to the pooled vector of \semb.
  \item A cosine loss to the last hidden state of \semb at every non-padding position,
  including patches and frames.
  \item The similarity loss against the pairwise cosines of \semb.
  \item The bank loss with the targets and bank vectors of \teacher, which keeps the
  student tied to the original space and not only to \semb.
\end{itemize}
Without the similarity and bank losses, the student's embedding space is compressed in a
way that the training loss does not reveal (\S\ref{sec:analysis:geometry}). The student hears
augmented audio, while \semb hears the clean clip. \ssmall is the average of its checkpoints at 50k,
52.5k and 55k steps ($\approx$82B tokens). \stiny starts from \ssmall,
trains for 60k steps ($\approx$89B tokens) and is the average of its last two
checkpoints. Relative to \semb, \ssmall keeps 99.5\%, 99.8\% and 93.7\% of the text,
speech and image benchmark scores, and \stiny keeps 98.4\%, 98.6\% and 82.3\%
(\S\ref{sec:results:scaling}).

\subsection{Discriminator}
\label{sec:training:disc}

The \sdisc is trained with replaced-token detection~\citep{clark2020electra},
following the frozen-generator recipe of ModernELECTRA~\citep{shtopko2026modernelectra}.
The generator is the frozen \sbase, which reads only the text of a row. Without the
image or the clip, it proposes replacements that are fluent but may contradict the
medium, such as ``blond'' for ``grey'' or ``he'' for ``it''. Words are hidden at a rate of
30\% in text rows and 20--40\% in caption and transcript rows, and the generator fills them
by sampling. The \sdisc starts from
\sbase, sees the full row including its image or clip, and predicts for every text token
whether it was replaced, with a binary replaced-token-detection loss alongside the
segmentation losses (Table~\ref{tab:stages}). The sampling temperature decreases from 1.5 to 1.0 on a
logarithmic schedule, and segmentation rows remain in the mixture to preserve the image
representations. The \sdisc is trained for 30k steps at a learning rate of
$10^{-4}$ ($\approx$92B tokens).

\subsection{Training infrastructure}
\label{sec:training:infra}

All runs use our pre-training framework, extended for multimodal batches. Stage~2 changed
the cost profile of a training step. Mixing rows of up to 8192 tokens with short ones,
splitting the FFNs into three experts and adding a bank of up to 16{,}384 teacher vectors per
step on each GPU exposed overheads that had not been bottlenecks in the dense, short-context
Stage~1. We profiled each component and removed these overheads, which reduced the Stage-2 step
from 10.8\,s to about 2.9\,s, or 0.87M tokens per second on eight GPUs. At the same compute
per token, the Stage-2 stack processes 10\% more tokens per second than the Stage-1 stack,
although its rows are up to 16 times longer. All later stages use the same stack.
\begin{itemize}[leftmargin=*,itemsep=1pt]
  \item \textbf{Unpadded attention.} All layers process only the real tokens through
  FlashDeBERTa kernels that store no $L\times L$ matrix. Length buckets in the
  variable-length kernel made an attention layer on mixed long and short rows
  2.8$\times$ faster and reduced memory per GPU by 29\%.
  \item \textbf{Sharded communication.} FSDP2 parameter shards are padded to aligned
  sizes, which moves the parameter all-gathers onto the fast path of NCCL and makes them
  13$\times$ faster. Gradients are synchronised once per optimiser step instead of once
  per micro-batch.
  \item \textbf{Optimiser.} The update bound of StableAdamW needs the RMS of every full
  parameter. Each rank computes its partial sums on its shard, and the sums of all
  parameters are reduced in one collective per step instead of one synchronisation per
  parameter.
  \item \textbf{Host synchronisation.} Sequence boundaries are prepared on the host in
  advance, and metrics and checks stay on the device, which removes about three quarters
  of the CPU--GPU synchronisations per step.
  \item \textbf{Data pipeline.} Rows stream from compressed shards (\S\ref{sec:data}),
  and every stream position is a deterministic function of the step, so a run resumes at
  the exact row after a pre-emption.
  \item \textbf{Load balancing.} Rows are assigned to micro-batches by cost, longest
  first, so all ranks finish their micro-batches at about the same time.
\end{itemize}
FP8 matrix multiplication, compiled layers, fused query--key--value projections and a
custom routing kernel gave no measurable speed-up at this model width and were not used.

\section{Results}
\label{sec:results}

We evaluate the released models as embedding models on the full
MTEB(eng, v2)~\citep{muennighoff2023mteb,enevoldsen2025mmteb},
MIEB(lite)~\citep{xiao2025mieb} and MAEB(v1)~\citep{elassadi2026maeb} benchmarks, as a vector space shared with the
teacher, as a speech recogniser and a captioner, as a backbone for fine-tuning on GLUE,
and in terms of speed relative to the teacher.

\paragraph{General protocol.}
All results use the released checkpoints with the fused attention kernels in bf16,
loaded through Sentence Transformers and evaluated with the official \texttt{mteb}
library (version 2.27) at a pinned model revision. Text inputs always receive a teacher
prompt (\S\ref{sec:model:tasks}), and images and audio never do. Scores of other models,
including the teacher, are taken from the per-task results of the public MTEB results
repository unless stated otherwise, since the MIEB and MAEB subsets below require per-task
scores. The teacher's own report gives 68.46 on MTEB(eng, v2) under its evaluation setup,
against 67.53 in the public results. Following
the MTEB definition, ``active'' parameters are those that a single input passes through, without
the word-embedding table. For tower models we count the tower that encodes the input and
the part of the language model through which it passes. Benchmark means are the official
\texttt{Benchmark.get\_score} aggregates, and all results come from single runs. We tracked checkpoints on a fast development suite of held-out image--caption and
clip--transcript pairs, STS-B~\citep{cer2017stsb}, Flickr30k~\citep{young2014flickr30k} and
about 25 of the quicker tasks of MTEB, MIEB and MAEB, and chose the released checkpoints and
averages on it. Because this suite shares Flickr30k, STS-B and some benchmark tasks with the
reported evaluations, those results are not strictly held out. The candidate averages differ
by about one point on them (Table~\ref{tab:averaging}). Text prompts were chosen per MTEB
task as described below.
Figure~\ref{fig:tradeoff} summarises the scores on the three embedding benchmarks.

\subsection{Text: MTEB(eng, v2)}
\label{sec:results:mteb}

\paragraph{Prompts.}
For each of the 41 tasks we use the teacher's own prompt for the task type, except for
nine tasks on which another teacher prompt scored at least 0.3 points higher with
\stiny (Appendix~\ref{app:prompts}). All four models use the same prompt table,
since on a grid of 10 tasks the best prompt was the same for all models on 9 of them.
Prompt selection, measured on \stiny, adds 0.38 points on average, so with the teacher's
default prompt per task type the scores are about 0.4 points lower. The teacher's public
results likewise use one instruction per task. Without any prompt, scores drop sharply,
for example from 85.5 to 46.6 on STS13 for \sbase.

\begin{table}[!htbp]
\centering
\small
\setlength{\tabcolsep}{6pt}
\caption{MTEB(eng, v2), all 41 tasks, averaged over tasks and over task types. Active parameters
exclude the word-embedding table; for the teacher they are those of its text model, which
encodes text queries. Scores of other models are from the public MTEB results; text-only
models are compact embedders with complete results, sorted by score.}
\label{tab:mteb}
\begin{tabular}{l r r r r}
\toprule
Model & Total & Active & Mean (Task) & Mean (task type) \\
\midrule
EmbeddingGemma-300m~\citep{vera2025embeddinggemma} & 308M & 106M & 69.67 & 65.11 \\
\teacher~\citep{embeddinggemma2} (text model) & 271M & 137M & 67.53 & 63.16 \\
\midrule
\textbf{\emb} & 300M & 115M & 66.30 & 62.13 \\
\textbf{\smallmodel}  & 168M &  58M & 65.99 & 61.87 \\
\textbf{\tinymodel}  & 102M &  30M & 65.27 & 61.16 \\
\textbf{\base}               & 300M & 115M & 64.40 & 60.31 \\
\midrule
jina-embeddings-v5-text-nano   & 212M & 113M & 71.11 & 65.22 \\
Qwen3-Embedding-0.6B           & 596M & 441M & 70.47 & 64.71 \\
Tarka-Embedding-350M-V1        & 354M & 287M & 69.29 & 63.30 \\
harrier-oss-v1-270m            & 268M & 100M & 67.72 & 62.06 \\
UltraBERT-Embed-150M           & 151M & 113M & 67.24 & 62.77 \\
Tarka-Embedding-150M-V1        & 156M & 106M & 66.39 & 61.35 \\
mxbai-embed-large-v1           & 335M & 304M & 66.26 & 62.04 \\
bge-large-en-v1.5              & 335M & 304M & 65.89 & 61.87 \\
bge-base-en-v1.5               & 109M &  86M & 65.14 & 60.77 \\
mini-gte                       &  66M &  43M & 65.06 & 60.65 \\
\bottomrule
\end{tabular}
\end{table}

\paragraph{Results.}
Table~\ref{tab:mteb} compares our models with the teacher and with text-only embedding
models. \semb scores 66.3, 1.2 points below the teacher, and \ssmall and
\stiny score 0.3 and 1.0 points below \semb. \stiny, with 30M active parameters, thus
keeps 96.7\% of the teacher's score and ranks above mini-gte and bge-base-en-v1.5, which
run 43M and 86M active parameters. Text-only models of a similar size remain close or ahead.
Tarka-Embedding-150M-V1 scores 0.1 points above \semb with 106M active parameters, and
jina-embeddings-v5-text-nano and UltraBERT-Embed-150M score 0.9--4.8 points higher with 113M,
while our models encode images and speech with the same active parameters. Across task types
(Table~\ref{tab:mteb-types}), \semb matches the teacher on STS (83.1 vs.\
82.8) and comes within 0.5--0.7 points on pair classification, reranking and
summarisation. The largest gaps are in classification ($-2.4$), clustering ($-1.7$) and
retrieval ($-1.7$).

\begin{table}[!htbp]
\centering
\small
\setlength{\tabcolsep}{4pt}
\caption{MTEB(eng, v2) by task type.}
\label{tab:mteb-types}
\begin{tabular}{l r r r r r r r}
\toprule
Model & Class. & Clust. & Retr. & Rerank. & STS & Pair cls. & Summ. \\
\midrule
\teacher (teacher) & 88.82 & 51.70 & 51.33 & 46.03 & 82.75 & 86.39 & 35.09 \\
\midrule
\textbf{\emb} & 86.46 & 50.02 & 49.59 & 45.47 & 83.09 & 85.72 & 34.59 \\
\textbf{\smallmodel} & 86.25 & 49.93 & 49.03 & 45.21 & 82.74 & 85.28 & 34.66 \\
\textbf{\tinymodel} & 85.72 & 48.62 & 48.22 & 45.13 & 82.33 & 84.93 & 33.20 \\
\textbf{\base}     & 83.33 & 48.50 & 46.93 & 44.93 & 82.43 & 84.32 & 31.74 \\
\bottomrule
\end{tabular}
\end{table}

\sbase, which is trained on all tasks with 30\% of its batch spent on MLM, scores
1.9 points below \semb. The embedding-only fine-tune mostly improves
classification (+3.1), summarisation (+2.9) and retrieval (+2.7). The text-only models
that score above \semb, such as EmbeddingGemma-300m~\citep{vera2025embeddinggemma}, jina-embeddings-v5-text-nano and
Qwen3-Embedding-0.6B~\citep{zhang2025qwen3embedding}, are trained for text alone.

\subsection{Images: MIEB(lite)}
\label{sec:results:mieb}

\paragraph{Protocol.}
Reading text in images is outside the scope of our compact visual input, because at
256\,px the letters are smaller than a patch. The main text therefore reports the English
non-OCR part of MIEB(lite), which consists of 36 tasks in six task types (image
classification, image clustering, zero-shot classification, vision-centric QA,
compositionality and any-to-any retrieval). Document understanding, visual STS on
rendered text in English and other languages, and multilingual retrieval are left out.
The same filter is applied to every model, and the mean is taken over task types. The
full MIEB(lite) scores are given in Appendix~\ref{app:full}. For tasks whose inputs
combine an image and a text, the encoding (one joint sequence or the sum of the two
embeddings) is chosen per task, as MIEB allows. The joint sequence is used for the four
CVBench tasks and the sum for all others. Zero-shot labels and text
queries use the query prompt, and texts that serve as documents in image-to-text tasks
use the sentence-similarity prompt. On all 51 tasks of MIEB(lite), including those outside
this scope, \semb averages 37.1 against 63.5 for the teacher (Appendix~\ref{app:full}).

\begin{table}[!htbp]
\centering
\small
\setlength{\tabcolsep}{4pt}
\caption{MIEB(lite), English non-OCR subset of 36 tasks in six task types, averaged over types.
Active parameters are those that encode one image. All public models with complete scores on
this subset that score above our smallest model are listed.}
\label{tab:mieb}
\begin{tabular}{l r r r r r r r r}
\toprule
Model & Active & Cls. & Clust. & Zero-shot & VC-QA & Comp. & Retr. & Mean \\
\midrule
\teacher (teacher)                 & $\approx$305M & 72.9 & 78.7 & 64.6 & 52.1 & 38.6 & 38.3 & 57.5 \\
CLIP ViT-L/14 DataComp             & 304M & 75.3 & 80.4 & 69.4 & 54.9 & 31.7 & 31.0 & 57.1 \\
SigLIP base-384                    & 93M  & 74.4 & 72.2 & 66.0 & 55.1 & 31.0 & 30.6 & 54.9 \\
CLIP ViT-B/16 DataComp             & 86M  & 73.2 & 73.6 & 61.9 & 56.9 & 31.4 & 28.3 & 54.2 \\
OpenAI CLIP ViT-L/14               & 304M & 74.5 & 71.3 & 63.8 & 44.8 & 39.4 & 26.7 & 53.4 \\
\textbf{\emb}       & 115M & 68.1 & 74.8 & 46.8 & 61.1 & 45.4 & 19.4 & 52.6 \\
CLIP ViT-B/32 DataComp             & 88M  & 71.0 & 70.3 & 58.2 & 47.3 & 33.1 & 26.3 & 51.0 \\
OpenAI CLIP ViT-B/16               & 86M  & 68.8 & 63.1 & 56.6 & 48.0 & 39.9 & 23.6 & 50.0 \\
nomic-embed-vision-v1.5            & 93M  & 59.8 & 76.9 & 59.5 & 48.3 & 31.0 & 24.2 & 50.0 \\
\textbf{\smallmodel}       & 58M  & 66.4 & 71.0 & 43.1 & 53.7 & 42.6 & 18.9 & 49.3 \\
\textbf{\base}                    & 115M & 65.7 & 74.5 & 39.2 & 55.8 & 41.1 & 17.4 & 49.0 \\
jina-clip-v1                       & 86M  & 64.4 & 57.1 & 52.6 & 47.4 & 39.0 & 27.3 & 48.0 \\
OpenAI CLIP ViT-B/32               & 88M  & 65.3 & 57.2 & 52.7 & 43.3 & 39.7 & 21.5 & 46.6 \\
\textbf{\tinymodel}       & 30M  & 59.7 & 62.6 & 30.4 & 53.6 & 38.1 & 15.4 & 43.3 \\
\bottomrule
\end{tabular}
\end{table}

\paragraph{Results.}
Table~\ref{tab:mieb} lists all public models with complete scores on this subset that
score above \stiny. With 115M active parameters per image, \semb reaches
52.6, which is 91.5\% of the teacher's 57.5 with 2.7$\times$ fewer active parameters. It
lies between the DataComp-trained~\citep{gadre2023datacomp} CLIP ViT-B/32 and ViT-B/16 (51.0 and 54.2) and below
SigLIP base-384 (54.9), all of which use dedicated vision encoders of 86--93M parameters
trained on billions of image--text pairs. \ssmall, with 58M active parameters, scores 49.3,
within 0.7 points of OpenAI's CLIP ViT-B/16 and nomic-embed-vision and above jina-clip and
OpenAI's CLIP ViT-B/32. \stiny scores 43.3 on images, which is the modality that loses most under
layer removal (\S\ref{sec:results:scaling}).

Across task types, \semb scores highest among all compared models on
\textbf{compositionality} (45.4, against 38.6 for the teacher and 39.9 for the best CLIP
model) and on \textbf{vision-centric QA} (61.1, against 52.1 for the teacher and 56.9 for
CLIP ViT-B/16 DataComp). Most of the gain on compositionality comes from the word-order
tasks of ARO~\citep{yuksekgonul2023aro}, where \semb scores 57--62, compared with 30--42 for
the teacher and 27--55 for CLIP and SigLIP models. The order tasks of ARO can be partly
solved from the text alone~\citep{hsieh2023sugarcrepe}, so this gain mainly reflects a text
side that is sensitive to word order, which the teacher's pooled targets do not provide.
On depth, distance and counting in CVBench~\citep{tong2024cambrian}, where the image and
the question are encoded as one sequence, \semb matches or exceeds the teacher. The weakest task types are zero-shot classification (46.8, teacher 64.6) and
retrieval (19.4, teacher 38.3). The zero-shot gap has two sources. On Oxford Pets~\citep{parkhi2012pets}, a linear probe on the features of
\semb reaches 89.8 (teacher 92.8), whereas zero-shot classification from class names
reaches only 68.7 (teacher 87.7), so the features separate the breeds while the long-tail
names are not yet linked to them. On Stanford Cars~\citep{krause2013cars}, swapping in the teacher's encoders for
those of \sbase shows that both sides contribute but the image side dominates. Encoding the class
names with the teacher raises zero-shot accuracy by 13 points, and encoding the images with
the teacher by 51 points, so for fine-grained vehicles the visual features at 256 pixels are
the main limitation.

\subsection{Speech: MAEB(v1)}
\label{sec:results:maeb}

\paragraph{Protocol.}
Since our models are trained on English speech only, the main text reports the
English speech part of MAEB(v1), which consists of 17 tasks in five types (retrieval,
classification, clustering, pair classification and zero-shot classification). We leave out the
12 tasks on music, environmental sound and animal sounds and the language identification
task, and keep only the English subsets of multilingual tasks. The full
MAEB(v1) scores are given in Appendix~\ref{app:full}.

\begin{table}[!htbp]
\centering
\small
\setlength{\tabcolsep}{4pt}
\caption{MAEB(v1), English speech subset of 17 tasks in five task types, averaged over types.
Active parameters are those that encode one clip, approximate for models built on language
models; for the CLAP models it is the audio encoder counted
from the released weights.}
\label{tab:maeb}
\begin{tabular}{l r r r r r r r}
\toprule
Model & Active & Retrieval & Classification & Clustering & Pair cls. & Zero-shot & Mean \\
\midrule
BidirLM-Omni-2.5B            & $\approx$1.7B & 88.4 & 59.5 & 6.7 & 66.7 & 65.8 & 57.4 \\
LCO-Embedding-Omni-7B        & $\approx$7.2B & 88.9 & 55.8 & 0.7 & 67.3 & 64.5 & 55.5 \\
jina-embeddings-v5-omni-nano & $\approx$0.75B & 81.5 & 50.7 & 8.1 & 65.6 & 60.3 & 53.2 \\
\teacher (teacher)           & $\approx$442M & 87.6 & 53.5 & 0.3 & 67.5 & 55.4 & 52.9 \\
\midrule
\textbf{\base}              & 115M & 85.6 & 50.1 & 0.3 & 66.8 & 56.4 & 51.9 \\
\textbf{\emb} & 115M & 86.1 & 49.6 & 0.3 & 66.9 & 55.4 & 51.7 \\
\textbf{\smallmodel} & 58M  & 86.0 & 49.4 & 0.3 & 66.7 & 55.6 & 51.6 \\
\textbf{\tinymodel} & 30M  & 85.0 & 48.0 & 0.3 & 66.4 & 55.3 & 51.0 \\
\midrule
CLAP htsat-fused             & 28M  & 1.2 & 33.3 & 31.7 & 52.0 & 13.2 & 26.3 \\
MS-CLAP 2023                 & 32M  & 0.9 & 31.0 & 21.4 & 53.6 & 12.6 & 23.9 \\
\bottomrule
\end{tabular}
\end{table}

\paragraph{Results.}
On English speech (Table~\ref{tab:maeb}), all three Embedders are within 2 points of the
teacher (52.9), whose audio path runs about 442M parameters per clip. Quality depends
little on size, with scores of 51.7, 51.6 and 51.0 at 115M, 58M and 30M active
parameters, and \stiny reaches 96.4\% of the teacher with about 15$\times$
fewer active parameters. \sbase, which keeps the masked-language-modelling and generation
objectives, scores 51.9, slightly above the Embedders. Only omni embedders built on multimodal language models, with
0.75--7.2B active parameters per clip, score higher. CLAP-style audio embedders score 25--28
points below our Embedders because they do not encode spoken content, and their speech-to-text
retrieval is close to zero. Clustering by speaker emotion or gender is also close to zero
for both our models and the teacher, since both embed the content of speech and not the
speaker.

\subsection{Scaling across modalities}
\label{sec:results:scaling}

The three modalities respond differently to depth (Figure~\ref{fig:tradeoff}). From \semb to \stiny, the MTEB score falls by 1.0 point and
the English speech score by 0.7 points, while the English non-OCR MIEB score falls by 9.3
points. Text and speech lose little under layer removal, because the word embeddings carry much
of the information before the first layer, and speech embeddings mostly encode the words
that were spoken. An image has to be assembled from 256 patches of $16\times16$ pixels, which
requires depth. Combined with the shared vector space below, this gives a practical
deployment pattern in which a 4-layer encoder serves text queries against an index built
by a larger model (Table~\ref{tab:flickr}).

\subsection{One vector space with the teacher}
\label{sec:results:space}

Since \sbase and the three Embedders are distilled into the teacher's space, their vectors are directly
comparable with those of the teacher and with each other. We test this on Flickr30k
(Karpathy 1k test, 5 captions per image, R@1) with every combination of an image encoder
and a caption encoder (Table~\ref{tab:flickr}).

\begin{table}[!htbp]
\centering
\small
\setlength{\tabcolsep}{3.6pt}
\caption{Flickr30k (Karpathy 1k test), R@1, for every pair of an image encoder (rows) and a
caption encoder (columns). In the column headers, 300M, 170M, 100M and Base stand for
\emb, \smallmodel, \tinymodel and \base. Shaded entries show each model on its own. On the same split, SigLIP-B/16 reaches
88.9/73.9 and MobileCLIP2-B 90.8/76.0 (image to text / text to image, measured by us).}
\label{tab:flickr}
\begin{tabular}{l ccccc c ccccc}
\toprule
& \multicolumn{5}{c}{Image $\to$ text} && \multicolumn{5}{c}{Text $\to$ image} \\
\cmidrule{2-6}\cmidrule{8-12}
Image encoder & Teacher & 300M & 170M & 100M & Base && Teacher & 300M & 170M & 100M & Base \\
\midrule
\teacher (teacher) & \cellcolor{diag}96.4 & 95.3 & 94.8 & 94.0 & 95.1 && \cellcolor{diag}86.9 & 84.8 & 84.6 & 84.2 & 83.9 \\
\emb       & 89.8 & \cellcolor{diag}89.6 & 88.6 & 87.5 & 88.6 && 79.3 & \cellcolor{diag}76.8 & 75.6 & 75.6 & 75.0 \\
\smallmodel & 85.9 & 83.5 & \cellcolor{diag}84.2 & 82.9 & 82.9 && 74.5 & 71.2 & \cellcolor{diag}70.4 & 69.6 & 69.9 \\
\tinymodel & 68.2 & 67.0 & 65.5 & \cellcolor{diag}63.6 & 64.2 && 57.6 & 54.5 & 53.4 & \cellcolor{diag}52.3 & 52.2 \\
\base      & 88.2 & 87.7 & 86.2 & 85.3 & \cellcolor{diag}85.0 && 76.9 & 73.9 & 73.0 & 72.4 & \cellcolor{diag}71.9 \\
\bottomrule
\end{tabular}
\end{table}

Every combination of encoders reaches at least 52 R@1, so the spaces are compatible. With
the teacher's image vectors, captions encoded by \stiny lose only 2.4 points (image
to text) and 2.7 points (text to image) against the teacher's own captions, so our
models can serve as compact query encoders for an existing teacher index without
re-embedding it. The score is determined mainly by the image encoder. Swapping the
caption encoder changes R@1 by at most 5.4 points, whereas swapping the image encoder changes
it by up to 32 points. Used on its own, \semb reaches 89.6/76.8, which on
text-to-image retrieval is above SigLIP-B/16 and MobileCLIP2-B~\citep{faghri2025mobileclip2}
measured on the same split (Table~\ref{tab:flickr}).

\subsection{Generation with an encoder}
\label{sec:results:generation}

\paragraph{Speech recognition.}
\sbase transcribes with the \texttt{[TRANSCRIBE]} token and mask-predict decoding, using
five masks per second of audio plus 12, one token fixed per pass, blocks of 16, removal
of \texttt{[BLANK]} and repeated slots, and a repetition penalty
(Appendix~\ref{app:layouts}). We evaluate on the test sets of the Open ASR
Leaderboard~\citep{srivastav2025openasr} that are available in its test-only repository
(\texttt{hf-audio/esb-datasets-test-only-sorted}), seven of the eight leaderboard sets. We apply Whisper's English
text normaliser to both sides and report corpus-level WER per test set and their unweighted mean (Table~\ref{tab:asr}). None of
these test sets is part of our training data.

\begin{table}[!htbp]
\centering
\small
\setlength{\tabcolsep}{4pt}
\caption{English speech recognition, WER (\%), on seven test sets of the Open ASR
Leaderboard: LibriSpeech clean and other, VoxPopuli, AMI, Earnings-22, GigaSpeech and
SPGISpeech. \sbase generates by mask filling without a decoder; the other models are
dedicated recognisers with autoregressive or transducer decoders. For \sbase, Params gives
the parameters loaded for transcription (shared layers, word embeddings, text and audio
experts), with those a token passes through in brackets. Numbers for other models
are from the leaderboard, their model cards and \citet{jeffries2024moonshine}.}
\label{tab:asr}
\begin{tabular}{l r r r r r r r r r}
\toprule
Model & Params & LS-c & LS-o & VoxP. & AMI & Earn. & Giga. & SPGI & Mean \\
\midrule
Parakeet-TDT-0.6B-v2 & 600M  & 1.69 & 3.19 & 5.95 & 11.16 & 11.15 & 9.74 & 2.17 & 6.44 \\
Canary-1B-flash      & 883M  & 1.48 & 2.87 & 5.63 & 13.11 & 12.79 & 9.85 & 1.95 & 6.81 \\
Whisper large-v3     & 1550M & 2.01 & 3.91 & 9.54 & 15.95 & 11.29 & 10.02 & 2.94 & 7.95 \\
Whisper small.en     & 244M  & 3.05 & 7.25 & 8.50 & 17.93 & 12.97 & 11.35 & 3.60 & 9.24 \\
\midrule
\textbf{\base} & 225M (115M) & 3.59 & 7.29 & 9.38 & 20.04 & 13.53 & 11.67 & 5.04 & 10.08 \\
\midrule
Moonshine Base       & 61.5M & 3.23 & 8.18 & 10.81 & 17.79 & 17.65 & 12.19 & 5.46 & 10.76 \\
Whisper base.en      & 72.6M & 4.25 & 10.35 & 9.76 & 21.13 & 15.09 & 12.83 & 4.26 & 11.10 \\
Moonshine Tiny       & 27.1M & 4.52 & 11.71 & 13.27 & 22.77 & 21.25 & 14.41 & 7.70 & 13.66 \\
Whisper tiny.en      & 37.8M & 5.66 & 15.45 & 12.00 & 24.24 & 19.12 & 14.08 & 5.93 & 13.78 \\
\bottomrule
\end{tabular}
\end{table}

Averaged over the seven test sets (82{,}057 clips, 165 hours), \sbase reaches a WER of
10.08\%, with 3.59\% and 7.29\% on LibriSpeech~\citep{panayotov2015librispeech} test-clean
and test-other. This is close to Whisper small.en~\citep{radford2023whisper} on LibriSpeech
(3.05\% and 7.25\%), and its seven-set mean lies between those of Whisper base.en (11.10\%)
and small.en (9.24\%). Whisper small.en and base.en are autoregressive encoder--decoders of
comparable or smaller size, trained for recognition only, on several hundred thousand hours of speech, whereas \sbase generates
without a decoder and was trained on about 180k unique hours of speech. Its mean WER is also
lower than that of Moonshine Base~\citep{jeffries2024moonshine} and higher than those of
Parakeet-TDT-0.6B-v2~\citep{xu2023tdt} and Canary-1B-flash~\citep{puvvada2024canary}, which have 0.6--0.9B parameters.

Transcribing a 30\,s clip with one token per pass takes 162 forward passes, each somewhat
more costly than embedding the clip (6.1\,ms on GPU at batch size 1,
Table~\ref{tab:latency}) because the slots lengthen the sequence, and a caption takes 11--13
passes per candidate. Mask-predict decoding can instead fix every slot whose confidence
exceeds a threshold, so that easy, clearly spoken segments need few passes and difficult
ones more. All results above use one token per pass. With a threshold of 0.8 and blocks of 64
slots, the WER on LibriSpeech stays within 0.1 points of these results and a clip needs about
three times fewer passes (\S\ref{sec:analysis:schedules}).

\paragraph{Image captioning.}
\sbase writes captions with the \texttt{[DESCRIBE]} token. We decode six candidates with
11--13 masks and blocks of 4 and 8, and select one by minimum Bayes risk~\citep{kumar2004mbr}, scoring each
candidate by its mean cosine to the other candidates and to the image embedding, all
computed by the model itself. The decoding length and the number of candidates were set on 500 COCO val2017 images, and
each test split was scored once. The greedy setting
decodes a single candidate with blocks of 8. We report zero-shot CIDEr~\citep{vedantam2015cider}, meaning that
no captioning benchmark was used in training, with the standard tokenisation, and evaluate
SmolVLM, CoCa, Florence-2 and BLIP with the same images and scorer (Table~\ref{tab:captions}).

\begin{table}[!htbp]
\centering
\small
\setlength{\tabcolsep}{5pt}
\caption{Zero-shot image captioning, CIDEr. SmolVLM, CoCa, Florence-2 and BLIP were run by us
with the same images and scorer. SmolVLM is prompted with the COCO caption prompt of lmms-eval
and decoded greedily, Florence-2 uses its caption task and BLIP beam search with three beams, as
their authors recommend, and CoCa decodes greedily. SmolVLM tends to write longer captions than
the COCO references, which CIDEr penalises. The other numbers are published results, where
Flamingo is prompted with two text-only examples. BLIP-base is fine-tuned on COCO captions, so
its scores are not zero-shot. For \sbase, Params gives the parameters loaded for captioning,
with those a token passes through in brackets.}
\label{tab:captions}
\begin{tabular}{l r r r r}
\toprule
Model & Params & COCO & NoCaps & Flickr30k \\
\midrule
Kosmos-1~\citep{huang2023kosmos1} & 1.6B & 84.7 & -- & 67.1 \\
Flamingo-9B~\citep{alayrac2022flamingo} & 9B & 79.4 & -- & 61.5 \\
Flamingo-3B~\citep{alayrac2022flamingo} & 3B & 73.0 & -- & 60.6 \\
SmolVLM-500M~\citep{marafioti2025smolvlm} & 0.5B & 71.6 & 72.5 & 57.3 \\
SmolVLM-256M~\citep{marafioti2025smolvlm} & 0.26B & 11.7 & 18.5 & 6.7 \\
Florence-2-base~\citep{xiao2024florence2} & 0.23B & 133.0 & 118.8 & 80.0 \\
CoCa ViT-B/32~\citep{yu2022coca,cherti2023openclip} & 0.25B & 14.8 & 17.3 & 14.9 \\
\midrule
\textit{BLIP-base, fine-tuned on COCO}~\citep{li2022blip} & 0.22B & \textit{105.5} & \textit{98.2} & \textit{64.8} \\
\midrule
\textbf{\base}, greedy & 225M (115M) & 72.9 & 72.5 & 46.7 \\
\textbf{\base}, 6 candidates & 225M (115M) & 79.4 & 79.0 & 50.9 \\
\bottomrule
\end{tabular}
\end{table}

\begin{figure}[!htbp]
\centering
\includegraphics[width=\linewidth]{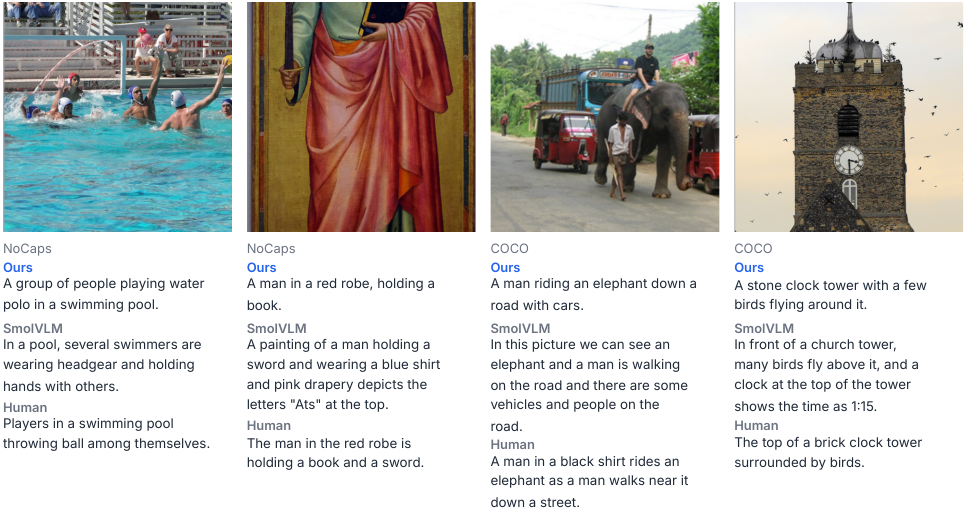}
\caption{Zero-shot captions of \sbase on NoCaps and COCO (minimum Bayes risk over six
candidates), with SmolVLM-500M and the first human reference.}
\label{fig:captions}
\end{figure}

With a single greedy candidate, \sbase is on par with SmolVLM-500M (72.9 and 72.5 CIDEr on
COCO and NoCaps, against 71.6 and 72.5). Selecting among six candidates adds about 6.5
points and gives 79.0 on the NoCaps~\citep{agrawal2019nocaps} validation set and 79.4 on the
COCO~\citep{lin2014coco} Karpathy test split~\citep{karpathy2015deep}, on par with Flamingo-9B~\citep{alayrac2022flamingo} in its zero-shot setting on COCO. Our caption training data consists of long
synthetic descriptions that differ from COCO-style captions. On Flickr30k, whose reference captions centre on people and actions, our captions score
50.9, below SmolVLM-500M (57.3) and the larger Kosmos-1 and Flamingo models.
Florence-2-base~\citep{xiao2024florence2}, a vision model pre-trained on 5.4B automatic
annotations of 126M images, short captions among them, is far ahead on all three sets, with
133.0 on COCO. SmolVLM-256M and CoCa ViT-B/32, the latter trained on LAION-2B only, score below
20 with the same prompt and scorer.
Figure~\ref{fig:captions} shows examples, and Appendix~\ref{app:examples} gives more.

\subsection{Phrase segmentation}
\label{sec:results:segment}

\begin{figure}[!htbp]
\centering
\includegraphics[width=\linewidth]{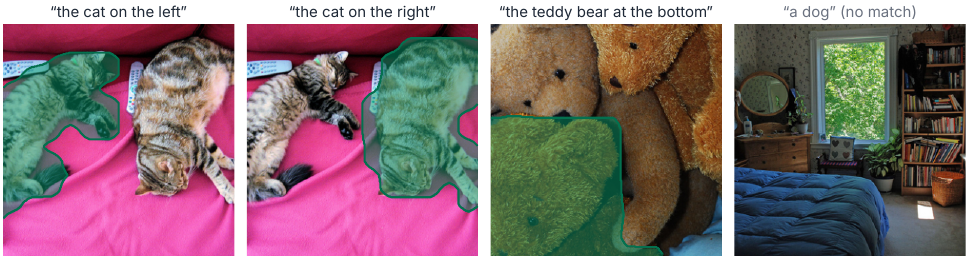}
\caption{Phrase segmentation with \sbase on COCO validation images. Patches with a predicted
probability above 0.5 are shaded. For a phrase that names an absent object, no patch is
selected.}
\label{fig:segmentation}
\end{figure}

With the \texttt{[SEGMENT]} token, \sbase marks the image patches that a phrase refers to.
Figure~\ref{fig:segmentation} shows masks for referring phrases on COCO validation images,
including a phrase that names an absent object, for which the model predicts no mask.
Phrases that differ only in a spatial relation, such as the left and the right cat, select
different instances. We report no segmentation benchmark. In this work, segmentation mainly
serves to tie words to image regions during pre-training, and Appendix~\ref{app:examples}
gives further examples.

\subsection{Fine-tuning: GLUE}
\label{sec:results:glue}

\paragraph{Protocol.}
We fine-tune the text encoder of the \sdisc on the GLUE dev
sets~\citep{wang2019glue} with mean pooling over non-special tokens and a linear head. We
sweep the learning rate over $\{1,3,5,8,10\}\times10^{-5}$, the batch size over
$\{16,32\}$ and the number of epochs over $\{2,3,4\}$ for large tasks and $\{2,5,10,12\}$
for small ones, with a weight decay of 0.01, bf16 and a single seed, and report the best
dev score of each sweep. As in ModernELECTRA~\citep{shtopko2026modernelectra}, RTE, MRPC
and STS-B start from an MNLI-adapted checkpoint interpolated back towards the pre-trained
weights (0.9 fine-tuned plus 0.1 original).

\begin{table}[!htbp]
\centering
\small
\setlength{\tabcolsep}{3.5pt}
\caption{GLUE dev results. Our row is the best of a hyperparameter sweep with a single seed
(\S\ref{sec:results:glue}); baselines are as reported by Ettin~\citep{weller2025ettin},
ModernBERT~\citep{warner2024modernbert} and ModernELECTRA~\citep{shtopko2026modernelectra}.
CoLA reports Matthews correlation and the other tasks accuracy, with STS-B Pearson
correlation for our row; baseline rows follow their sources, whose conventions for MRPC and
STS-B differ slightly;
parameters count the text path including word embeddings. A best-of-sweep score with one
seed is an upper estimate relative to the median over seeds that some baselines report.}
\label{tab:glue}
\begin{tabular}{l r rrrrrrrr r}
\toprule
Model & Params & CoLA & SST-2 & MRPC & STS-B & QQP & MNLI & QNLI & RTE & Avg \\
\midrule
\textbf{\disc} & 148M & 60.8 & 92.2 & 90.7 & 91.6 & 91.6 & 85.6 & 91.5 & 79.1 & 85.4 \\
\midrule
BERT-base~\citep{devlin2019bert}     & 110M & 59.0 & 93.1 & 89.5 & 89.4 & 91.4 & 85.4 & 91.6 & 78.2 & 84.7 \\
EdgeCoder-31M~\citep{shtopko2026modernelectra} & 31M & 64.9 & 92.2 & 91.8 & 90.2 & 91.1 & 84.5 & 90.3 & 82.7 & 86.0 \\
RoBERTa-base~\citep{liu2019roberta} & 125M & 63.6 & 94.8 & 90.2 & 91.2 & 91.9 & 87.6 & 92.8 & 78.7 & 86.4 \\
Ettin-Enc-68m~\citep{weller2025ettin} & 68M & 64.8 & 94.4 & 92.2 & 91.1 & 91.9 & 87.0 & 92.9 & 83.8 & 87.2 \\
DeBERTaV3-base~\citep{he2023debertav3} & 184M & -- & -- & -- & -- & -- & -- & -- & -- & 88.1 \\
ModernBERT-base~\citep{warner2024modernbert} & 149M & 65.1 & 96.0 & 92.2 & 91.8 & 92.1 & 89.1 & 93.9 & 87.4 & 88.4 \\
\bottomrule
\end{tabular}
\end{table}

\paragraph{Results.}
The \sdisc averages 85.4 (Table~\ref{tab:glue}), above BERT-base (84.7), 1.0 point below
RoBERTa-base and 0.6 points below EdgeCoder-31M, our text-only encoder trained with a full replaced-token-detection
stage of $\approx$1T tokens~\citep{shtopko2026modernelectra}. It is on par with BERT-base and
EdgeCoder-31M on SST-2, MRPC, STS-B, QQP, MNLI and QNLI and is behind EdgeCoder-31M on CoLA
and RTE, the tasks that gain most from a long replaced-token-detection stage. The \sdisc
received a 30k-step stage of this kind on top of about 880B tokens of multimodal
pre-training (\S\ref{sec:training:phase1}--\S\ref{sec:training:phase2}).

\subsection{Embedding speed and memory}
\label{sec:results:speed}

We measure the forward pass of our Embedders and of the teacher on one RTX PRO 6000 GPU in
bf16 and on 32 threads of an AMD EPYC 9B45 CPU in fp32, at the best batch size of each model
after three warm-up passes. Our models use the fused attention kernels on GPU and the
standard implementation on CPU. The teacher runs in bf16 on GPU and in fp32 on CPU, as its
model card recommends, with PyTorch SDPA attention, since FlashAttention does not support its
512-dimensional attention heads and fails on its audio encoder. All models receive the same $256\times256$ images and the same audio, and texts are cut to
the stated number of tokens for each model's own tokenizer. The teacher encodes images at its fastest setting, a budget of 70 tokens, and at its default
budget of 280 tokens it is 4--5$\times$ slower. Its quality scores are those of the default
budget, so this comparison favours the teacher. Our tokenizer needs 4.5--5\% fewer tokens
for the same English text, so tokens per second slightly understate our advantage per
document.

\begin{table}[!htbp]
\centering
\small
\caption{Throughput at the best batch size of each model, with the speed-up over the teacher
in brackets. Text in tokens per second, images per second, and speech as the inverse real-time
factor RTFx (seconds of audio per second). GPU results use one RTX PRO 6000 in bf16 and CPU results
32 threads in fp32. Columns 300M, 170M and 100M stand for \emb, \smallmodel and \tinymodel.}
\label{tab:speed}
\begin{tabular}{@{}l l r r r r@{}}
\toprule
& Input & Teacher & 300M & 170M & 100M \\
\midrule
\multirow{6}{*}{GPU}
 & Text, 128 tokens  & 290k & 410k (1.4$\times$) & 833k (2.9$\times$) & 1.64M (5.6$\times$) \\
 & Text, 512 tokens  & 245k & 500k (2.0$\times$) & 987k (4.0$\times$) & 1.93M (7.9$\times$) \\
 & Text, 2048 tokens & 164k & 425k (2.6$\times$) & 841k (5.1$\times$) & 1.66M (10.1$\times$) \\
 & Text, 8192 tokens & 70k  & 231k (3.3$\times$) & 460k (6.5$\times$) & 914k (13.0$\times$) \\
 & Images            & 376  & 1{,}767 (4.7$\times$) & 3{,}471 (9.2$\times$) & 6{,}663 (17.7$\times$) \\
 & Speech, 30\,s (RTFx) & 3.6k & 15.7k (4.3$\times$) & 26.5k (7.3$\times$) & 40.4k (11.2$\times$) \\
\midrule
\multirow{5}{*}{CPU}
 & Text, 128 tokens  & 4.8k & 6.7k (1.4$\times$) & 13.4k (2.8$\times$) & 25.4k (5.3$\times$) \\
 & Text, 512 tokens  & 4.9k & 7.0k (1.4$\times$) & 14.0k (2.8$\times$) & 27.2k (5.5$\times$) \\
 & Text, 2048 tokens & 3.9k & 4.7k (1.2$\times$) & 8.4k (2.2$\times$) & 19.3k (4.9$\times$) \\
 & Images            & 9    & 27 (3.0$\times$) & 53 (5.9$\times$) & 100 (11.1$\times$) \\
 & Speech, 30\,s (RTFx) & 76   & 242 (3.2$\times$) & 453 (6.0$\times$) & 802 (10.6$\times$) \\
\bottomrule
\end{tabular}
\end{table}

The gains are largest on images and speech, where our models replace a separate tower
(Table~\ref{tab:speed}). On GPU, \semb encodes images 4.7$\times$ and 30\,s clips 4.3$\times$
faster than the teacher, and \stiny 17.7$\times$ and 11.2$\times$ faster. On text,
\semb has a path of about the teacher's size (115M against 137M non-embedding parameters),
and its advantage comes from the fused kernels, growing from 1.4$\times$ at 128 tokens to
3.3$\times$ at 8192 tokens. Because all modalities share one trunk with 64-dimensional heads,
one set of fused kernels serves text, images and speech. On CPU, with standard fp32 implementations for both models, the
speed-ups are 1.2--1.4$\times$ on text and about 3$\times$ on images and speech for \semb,
and 5--11$\times$ for \stiny.

\begin{table}[!htbp]
\centering
\small
\caption{Latency of a single input and peak GPU memory at batch size 64. Columns as in
Table~\ref{tab:speed}.}
\label{tab:latency}
\begin{tabular}{@{}l l r r r r@{}}
\toprule
& Input & Teacher & 300M & 170M & 100M \\
\midrule
\multirow{4}{*}{\shortstack[l]{GPU latency,\\batch 1 (ms)}}
 & Text, 512 tokens  & 13.2  & 5.6  & 3.3  & 2.0 \\
 & Text, 8192 tokens & 118.6 & 38.7 & 19.7 & 10.1 \\
 & Image             & 21.0  & 6.1  & 3.6  & 2.3 \\
 & Speech, 30\,s     & 26.9  & 6.1  & 3.8  & 2.5 \\
\midrule
\multirow{3}{*}{\shortstack[l]{CPU latency,\\batch 1 (ms)}}
 & Text, 512 tokens  & 130.1 & 108.4 & 57.0 & 28.6 \\
 & Image             & 170.4 & 70.2  & 37.3 & 19.3 \\
 & Speech, 30\,s     & 481.8 & 184.0 & 95.9 & 53.3 \\
\midrule
\multirow{5}{*}{\shortstack[l]{Peak GPU memory,\\batch 64 (GB)}}
 & Text, 512 tokens  & 5.2  & 1.7  & 1.4  & 1.3 \\
 & Text, 2048 tokens & 16.8 & 4.7  & 4.5  & 4.3 \\
 & Text, 8192 tokens & 62.8 & 17.1 & 16.9 & 16.8 \\
 & Images            & 2.4  & 1.2  & 1.0  & 0.8 \\
 & Speech, 30\,s     & 7.3  & 5.2  & 4.9  & 4.8 \\
\bottomrule
\end{tabular}
\end{table}

The same holds for single inputs and memory (Table~\ref{tab:latency}). A 30\,s clip takes
6.1\,ms on GPU with \semb against 26.9\,ms with the teacher, and an image 6.1\,ms against
21.0\,ms. The teacher's 512-dimensional heads leave SDPA on its unfused path, which stores the
$L\times L$ attention matrix, while our kernels never do, so peak memory on long texts is
3.6--3.7$\times$ lower than the teacher's, 17.1\,GB against 62.8\,GB for a
batch of 64 texts of 8192 tokens.

\subsection{Generation speed and memory}
\label{sec:results:genspeed}

We compare the cost of writing a caption or a transcript with that of generative models of
similar size on one NVIDIA L4 GPU in bf16. Every baseline runs in the fastest configuration we
found in its own library, with PyTorch SDPA attention where the model supports it and the KV
cache of its library, and decodes greedily, except for the beam search that Florence-2 and BLIP
use for captions. FlashAttention-2 and fp32 were slower for every baseline we tried them on. \sbase uses the fused attention kernels and the decoding settings of
\S\ref{sec:analysis:schedules}, and the word head and the choice of tokens run once per pass for
all sequences of a batch (Appendix~\ref{app:decoding}). Throughput is measured at batch size 32, on the whole LibriSpeech
test-clean set for speech, and memory is the peak allocated during that batch.

\begin{table}[!htbp]
\centering
\small
\setlength{\tabcolsep}{4.5pt}
\caption{Generation speed and memory on one NVIDIA L4 GPU in bf16. Images/s and seconds of
audio per second are measured at batch size 32, latency is the median for one image at batch size 1 over the first 128 images of the COCO test split, and
memory is the peak GPU memory during a batch of 32, for \sbase measured in runs with one slot per pass, whose sequences have the same lengths. The quality columns come from the same runs,
so they can differ from Tables~\ref{tab:captions} and~\ref{tab:asr} by a few tenths. Settings
of \sbase as in \S\ref{sec:analysis:schedules}, with blocks of 4 for captions, so its CIDEr is above the greedy row of
Table~\ref{tab:captions}, which uses blocks of 8. BLIP-base is fine-tuned on COCO captions, so its CIDEr is in-domain and not zero-shot.}
\label{tab:gen_speed}
\begin{tabular}{l r r r r r}
\toprule
\multicolumn{6}{l}{\textit{Captions}} \\
Model & Params & COCO CIDEr & Images/s & Latency & Memory \\
\midrule
SmolVLM-256M & 0.26B & 11.7 & 3.4 & 1182\,ms & 11.6\,GB \\
SmolVLM-500M & 0.5B & 71.7 & 3.7 & 752\,ms & 12.1\,GB \\
CoCa ViT-B/32 & 0.25B & 14.8 & 31.4 & 667\,ms & 1.1\,GB \\
Florence-2-base & 0.23B & 133.0 & 19.7 & 165\,ms & 6.5\,GB \\
\textit{BLIP-base, fine-tuned on COCO} & 0.22B & \textit{105.5} & 37.4 & 206\,ms & 2.7\,GB \\
\textbf{\base}, 1 slot per pass & 225M (115M) & 76.0 & 18.8 & 329\,ms & 1.0\,GB \\
\textbf{\base}, 2 slots per pass & 225M (115M) & 74.8 & 32.3 & 169\,ms & 1.0\,GB \\
\textbf{\base}, 6 candidates & 225M (115M) & 78.9 & 2.9 & 538\,ms & 2.8\,GB \\
\midrule
\multicolumn{6}{l}{\textit{Transcripts}} \\
Model & Params & WER clean / other & Audio s/s & & Memory \\
\midrule
Moonshine Tiny & 27M & 4.53 / 11.74 & 539 & -- & 0.7\,GB \\
Moonshine Base & 62M & 3.29 / 8.12 & 408 & -- & 1.0\,GB \\
Whisper base.en & 73M & 4.11 / 10.10 & 361 & -- & 0.9\,GB \\
Whisper small.en & 244M & 3.00 / 7.10 & 201 & -- & 2.4\,GB \\
Whisper large-v3-turbo & 809M & 2.01 / 3.94 & 82 & -- & 3.0\,GB \\
Canary-180M-flash & 182M & 1.93 / 3.86 & 392 & -- & 3.9\,GB \\
Parakeet-TDT-0.6B-v2 & 600M & 1.69 / 3.18 & 1097 & -- & 4.7\,GB \\
\textbf{\base}, 1 slot per pass & 225M (115M) & 3.60 / 7.35 & 27 & -- & 3.4\,GB \\
\textbf{\base}, threshold 0.8 & 225M (115M) & 3.64 / 7.36 & 84 & -- & 3.4\,GB \\
\textbf{\base}, threshold 0.7 & 225M (115M) & 3.91 / 7.63 & 127 & -- & 3.4\,GB \\
\bottomrule
\end{tabular}
\end{table}

A caption of \sbase takes at most 12 passes with one slot per pass and 6 with two, and each pass
encodes the image together with all slots. This gives 18.8 and 32.3 images per second
(Table~\ref{tab:gen_speed}), against 3.7 for SmolVLM-500M and 19.7 for Florence-2-base. A
batch of 32 captions needs 1.0\,GB of GPU memory,
against 6.5\,GB for Florence-2-base with beam search and 12.1\,GB for SmolVLM-500M, which no
longer fits into the 24\,GB of the L4 at batch size 64. A single caption takes 169\,ms with two
slots per pass, close to the 165\,ms of Florence-2-base. The sequence of a caption keeps its
length from pass to pass unless a slot is removed, so the pass can be captured once per length
as a CUDA graph, which removes the cost of launching its kernels and lowers the latency of a
single caption with two slots per pass to 46\,ms. The baselines were run without graph capture.

Transcripts are longer, and here dedicated recognisers keep the lead in speed. With one slot per
pass, as in Table~\ref{tab:asr}, \sbase transcribes 27 seconds of audio per second at batch
size 32, and the threshold schedule raises this to 84 at nearly the same WER, close to Whisper
large-v3-turbo (82). Whisper small.en, Canary-180M-flash and the Moonshine models read each clip
once with their encoders and decode with small cached decoders, and they are 2.4--6.4$\times$
faster. Canary-180M-flash, of similar size, is also more accurate, with 1.93 and 3.86, and the
transducer Parakeet-TDT-0.6B-v2 is both the most accurate and the fastest model here, with 1.69
and 3.18 at about 1{,}100 seconds of audio per second. Each pass
of \sbase encodes the whole clip, about 25 tokens per second of audio, so its memory at batch
size 32 (3.4\,GB) is also above that of Whisper small.en (2.4\,GB). For a single clip, measured
on the same 64 clips of test-clean for all models, the threshold schedule of \sbase transcribes
17.6 seconds of audio per second (28.1 with a CUDA graph), against 25.7 for Whisper small.en
and 51.1 for Whisper large-v3-turbo.

\subsection{Quantised and per-modality deployment}
\label{sec:results:quant}

For CPU deployment we export each Embedder as three ONNX graphs, one per modality
(\S\ref{sec:model:experts}). The text graph holds the shared layers, the word embeddings
and the text expert. Each image and audio graph also contains the text path, so that a
medium can be encoded alone or jointly with a text in one sequence, and a query that
combines an image or a clip with a text runs through the same graph. Every graph is released in fp32, fp16, int8 with weight-only
quantisation, and int8 for both weights and activations. Plain per-tensor quantisation of
the activations costs up to 16 points on STS-B, because the inputs of the FFN
down-projections carry per-token outliers up to about 1000 times their mean. We
apply SmoothQuant~\citep{xiao2023smoothquant} with $\alpha=0.7$, which moves the outliers into
the weights, and give the down-projections per-token activation scales. The scaling is not
folded into the LayerNorms, since the trunk is post-LayerNorm. Calibration uses a small set
of training examples.

\begin{table}[!htbp]
\centering
\small
\setlength{\tabcolsep}{3.5pt}
\caption{ONNX Runtime on CPU: Flickr30k R@1 (image to text, text to image) and STS-B
(Spearman) for the fp32 graphs, int8 weights only and int8 weights and activations with
SmoothQuant, and the speed-up of the latter over fp32 at 8 threads (text, images, 10\,s
clips). The values differ slightly from the bf16 GPU results of Table~\ref{tab:flickr}
because of the different runtime.}
\label{tab:quant}
\begin{tabular}{@{}l ccc ccc ccc ccc@{}}
\toprule
& \multicolumn{3}{c}{fp32} & \multicolumn{3}{c}{int8, weights} & \multicolumn{3}{c}{int8, SmoothQuant} & \multicolumn{3}{c}{Speed-up} \\
\cmidrule(lr){2-4}\cmidrule(lr){5-7}\cmidrule(lr){8-10}\cmidrule(l){11-13}
Model & I$\to$T & T$\to$I & STS & I$\to$T & T$\to$I & STS & I$\to$T & T$\to$I & STS & Text & Img. & Aud. \\
\midrule
\semb   & 88.3 & 76.5 & 87.0 & 88.2 & 76.4 & 87.0 & 88.5 & 75.5 & 86.9 & 1.8 & 1.8 & 1.6 \\
\ssmall & 83.5 & 71.0 & 86.5 & 83.2 & 71.0 & 86.5 & 82.5 & 71.0 & 86.4 & 1.3 & 1.4 & 1.1 \\
\stiny  & 62.0 & 52.4 & 86.0 & 62.6 & 52.2 & 86.0 & 62.2 & 52.5 & 85.9 & 2.0 & 1.5 & $<$1 \\
\bottomrule
\end{tabular}
\end{table}

\begin{table}[!htbp]
\centering
\small
\caption{Size of the released ONNX graphs in MB (fp32 / fp16 / int8 with SmoothQuant). Each
image and audio graph also contains the text path.}
\label{tab:footprint}
\begin{tabular}{@{}l ccc@{}}
\toprule
Model & Text & Image & Audio \\
\midrule
\semb   & 592 / 296 / 190 & 897 / 449 / 269 & 897 / 449 / 268 \\
\ssmall & 365 / 183 / 114 & 519 / 260 / 153 & 519 / 260 / 153 \\
\stiny  & 251 / 126 / 75  & 330 / 165 / 96  & 330 / 165 / 95  \\
\bottomrule
\end{tabular}
\end{table}

The int8 models take about a third of the fp32 size, and quality changes by at most 1.0
point of R@1 in either retrieval direction and 0.1 points on STS-B (Table~\ref{tab:quant}).
With 8 CPU threads, int8 inference is 1.3--2.0$\times$ faster than fp32 on text and
1.4--1.8$\times$ on images. On 10\,s clips, it is 1.6$\times$ faster for \semb and
1.1$\times$ for \ssmall, while for \stiny it is slower than fp32, so we recommend the fp32 or
weight-only graph for its audio path. Table~\ref{tab:footprint} gives the size of every
graph. The int8 graphs of \stiny take 75\,MB for text and under 100\,MB for images and
audio, and on CPU this model encodes an image in 19\,ms and a 30\,s clip in 53\,ms in fp32
(Table~\ref{tab:latency}).

\section{Analysis}
\label{sec:analysis}

This section examines why a single trunk can replace the teacher's towers and which parts
of the recipe make it work. We look at how the trunk organises its work, how generation
arises from reconstruction, what the distillation losses contribute, and how the
optimisation behaves on long runs. Measurements in this section are taken on checkpoints
throughout training with the development suite of \S\ref{sec:results}, which runs in
reduced precision and gives somewhat lower numbers than the final benchmarks.

\subsection{How the trunk divides its work}
\label{sec:analysis:layers}

\begin{figure}[!htbp]
\centering
\includegraphics[width=\linewidth]{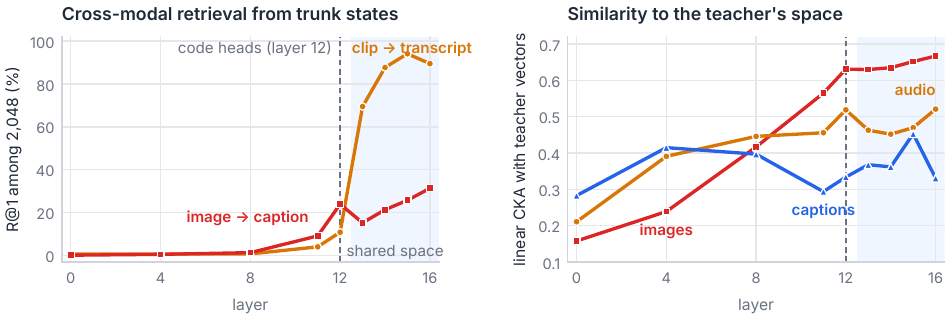}
\caption{Layer-wise probe of a Stage-1 checkpoint. The left panel shows image--caption and
clip--transcript retrieval (R@1 among 2{,}048 pairs) from mean-pooled states of each layer (layer 0 is the embedding output),
and the right panel the linear CKA~\citep{kornblith2019cka} between these states and the teacher's vectors. Speech
aligns with text abruptly at layer 13, just above the layer that predicts the teacher's
codes.}
\label{fig:layers}
\end{figure}

The objectives assign different depths to different roles. The code heads read layer 12,
so layers 1--12 are pushed to encode each modality as the teacher's towers do, while the
embedding is read at the top, where layers 13--16 must bring the modalities into one
space. Figure~\ref{fig:layers} shows that the trunk adopts this division. Image--caption
and clip--transcript pairs become retrievable from the trunk states only in the upper
layers. For speech the transition is abrupt, with R@1 rising from 11 at layer 12 to 70
at layer 13, and images and captions align more gradually from layer 11 on. The similarity
of the image states to the teacher's image space grows steadily up to layer 12, where the
image codes are predicted.

The feed-forward layers follow the same pattern. In the dense Stage-1 model, each of the
first four layers contains hundreds of neurons that respond only to images or only to
audio and act as built-in media encoders, the middle layers are mostly shared, and the last
layer is dominated by text neurons. The modality experts of Stage~2 make this structure
explicit, and they specialise quickly. After 25k Stage-2 steps,
the relative distance $\|W_{\mathrm{img}}-W_{\mathrm{text}}\|/\|W_{\mathrm{text}}\|$ between
the FFN weights of the image and text experts is 0.43 on average and up to 0.65 in the
upper layers. The audio expert moves away from the text expert by the same amount on
average, and the image and audio experts also diverge from each other. The MLM
perplexity of text fell from 8.7 at the end of Stage~1 to 7.0 in Stage~2, consistent with
the text expert no longer sharing its capacity with images and audio.

The specialisation is strong enough that the experts cannot be folded back by weight averaging into one dense
FFN. Averaging the three experts of each layer, which would give a cheaper single-expert
model, reduces Flickr30k R@1 from 72.4/60.3 to 7.9/4.9 and STS-B from 84.7 to 70.5,
because the average of three specialised FFNs suits none of the modalities. Smaller models
are instead obtained by removing layers (\S\ref{sec:training:students}).

\subsection{Generation emerges from cross-modal reconstruction}
\label{sec:analysis:emergence}

Cross-modal reconstruction asks the word head to predict hidden caption or transcript words
from the visible medium. At a high masking rate this is conditional generation, and masked
language modelling with a variable masking rate is a form of masked
diffusion~\citep{sahoo2024mdlm}. Consistent with this view, the model wrote captions and
verbatim transcripts from fully masked text before generation was a training objective.
The generation objectives of \S\ref{sec:objectives:generation}, added on an early Stage-1
checkpoint, turned this ability into a reliable one within 10k steps. They cut the WER of
free-length speech recognition, where the model also decides where the transcript ends,
roughly threefold, and the model came to rely on the audio rather than on the language prior. With 80\% of a transcript hidden, it
recovered 65\% of the words from the correct clip, up from 43\%, and only 3\% from a
mismatched clip, down from 10\%.

\subsection{Decoding schedules}
\label{sec:analysis:schedules}

\begin{figure}[!t]
\centering
\includegraphics[width=\linewidth]{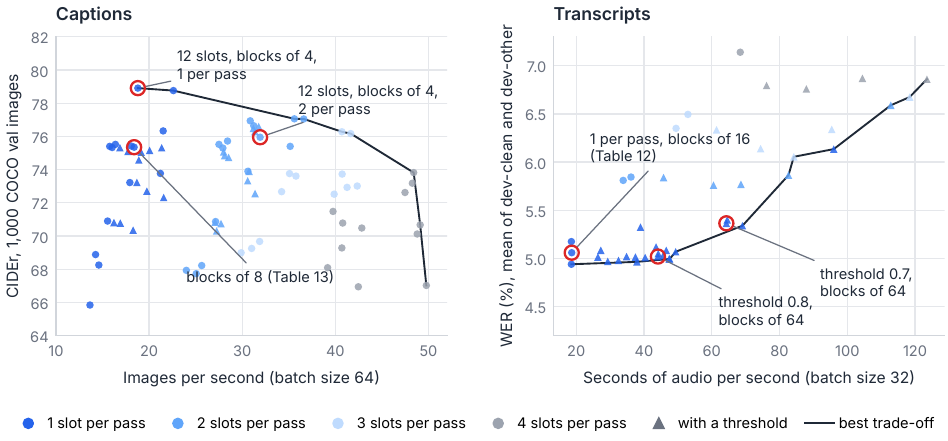}
\caption{Decoding schedules of \sbase on the tuning sets, quality against throughput at batch size 64 on one L4
GPU in bf16. Each point is one setting (number of slots, block size, slots per pass, threshold,
repetition penalty), and the black line joins the settings that no other setting beats on both
axes. Circles mark the settings of \S\ref{sec:results:generation} and those we recommend.}
\label{fig:schedules}
\end{figure}

Mask-predict decoding leaves several choices open. Each pass fixes the most probable token among
the leftmost open slots, a block of fixed width. Settings differ in the width of the block, in the
number of slots of a caption, in how many slots a pass fixes, and in an optional threshold above
which every slot of the block is fixed in the same pass.
We searched 78 settings for captions and 43 for transcripts on tuning sets disjoint from all
test splits, 1{,}000 images of the COCO Karpathy validation split and 300 clips each of
LibriSpeech dev-clean and dev-other, and scored the chosen settings on the test splits
(Figure~\ref{fig:schedules}).

For captions, blocks of 4 slots are better than the blocks of 8 of the greedy setting in
\S\ref{sec:results:generation}. In the runs of Table~\ref{tab:gen_speed}, with one slot per pass, they give 76.0 instead of 73.3 CIDEr on
COCO, 74.7 instead of 72.7 on NoCaps and 48.1 instead of 47.0 on Flickr30k, at the same speed.
Two slots per pass halve the number of passes and cost 1.1 points on COCO, three slots per pass
with blocks of 8 cost 0.3 against one, and from four slots on the quality falls faster, to 67.7 with six.
Captions of 10 to 12 slots score best, and shorter ones lose most on NoCaps and Flickr30k. A
threshold of 0.8 changes the CIDEr of captions by at most 0.2 points and makes them about 15\%
faster.

Transcripts lose more from fixing several slots per pass. Two or three slots per pass raise the WER on test-clean from
3.60 to 4.35 and 5.01. A threshold of 0.8 adds only slots the model is sure of, leaves the
WER at 3.64 and 7.36 on test-clean and test-other, and with blocks of 64 slots transcribes 3.1
times faster than one slot per pass. A threshold of 0.7 is 4.7 times faster at 3.91 and 7.63,
and lower thresholds degrade quickly, to 4.61 on test-clean at 0.6 and 7.06 on test-clean at 0.5. The
released generation config of \sbase uses a threshold of 0.8 with blocks of 64 for
transcripts, and we recommend 12 slots with blocks of 4 for COCO-style captions.

\subsection{What the distillation losses contribute}
\label{sec:analysis:bank}

Measured by gradient norms on the shared trunk, the bank loss provides 56\% of the gradient
of the three embedding losses at its released weight of 0.075 (the 54\% in \S\ref{sec:training:phase2} is the share of the total
gradient at weight 1.0), against about 25\% for the cosine loss and
12\% for the similarity loss, and its gradient is almost orthogonal to theirs. The shares
are of norms and need not sum to 100\%. The bank thus supplies information that the per-example losses
lack, the order of an example's neighbours in the teacher space, while the cosine
loss anchors each vector to the teacher's (\S\ref{sec:training:embedder}).

\paragraph{Per-vector losses compress the student's space.}
\label{sec:analysis:geometry}
In this ablation an 8-layer student is distilled from \semb. Trained only with cosine losses
on its pooled vector and token states, it reaches a cosine of about 0.9 to \semb and still
retrieves poorly (Table~\ref{tab:distill}). Adding random noise of the same cosine to the
vectors of \semb lowers audio-to-transcript R@1 only from 99.5 to 98.8, so the student's
error is systematic. Its space is compressed,
as different images and different clips are more similar to each other than in the
teacher's space, and the gap between matched and random clip--transcript pairs shrinks
from 0.26 to 0.11. Embedding spaces have a few shared directions of high
variance~\citep{ethayarajh2019anisotropy,gao2019degeneration}, while most of the
discriminative information lies in many directions of low variance. A
per-vector loss is dominated by the shared directions and can be minimised while the others
shrink, whereas losses on relations between examples are sensitive to exactly this
compression. With the similarity and bank losses, the student is better on every task at the
same step, by 34 points on audio-to-transcript R@1 and up to 14 points on Flickr30k.

\paragraph{Short contrastive fine-tuning lowers the quality of a distilled student.}
\label{sec:analysis:infonce}
During distillation, the student's image vector is compared only with the teacher's
vectors and never with the student's own caption vector, so a final contrastive stage, as in the teacher's recipe~\citep{embeddinggemma2}, is a natural
candidate. We tested InfoNCE on true pairs as an auxiliary loss and as the main loss, with
negatives gathered across devices, from a queue and from the bank, and with the
regularisers of the teacher's recipe. Every variant lowered STS, Flickr30k and zero-shot
classification within a few hundred steps, even at a small learning rate, and image-to-image
retrieval fell as well, which shows that the image space itself moved
(Table~\ref{tab:infonce}). Once the student is close to its teacher, the distillation
losses yield small gradients and the contrastive term dominates, pulling the student away
from a geometry it already reproduces through one-hot targets on noisy pairs. The bank loss
already acts as a contrastive loss with targets set by the teacher, so it covers the role
intended for InfoNCE. Our runs were short, and the teacher's recipe applies
contrastive training over a much longer stage, which we did not reproduce.

\begin{table}[!htbp]
\centering
\small
\caption{Per-vector against relational distillation. An 8-layer student after 2.5k steps,
trained with per-vector losses only and with the similarity and bank losses added, compared
with \semb, from which it is distilled, and with \semb plus random noise matched to the student's cosine.
Measured with the development suite (\S\ref{sec:analysis}).}
\label{tab:distill}
\begin{tabular}{@{}l r r r r@{}}
\toprule
& \semb & + noise & Per-vector & + relational \\
\midrule
Audio $\to$ transcript R@1      & 99.5 & 98.8 & 59.1 & 93.3 \\
Flickr30k R@1, image $\to$ text & 84.5 & --   & 35.8 & 49.6 \\
Flickr30k R@1, text $\to$ image & 73.1 & --   & 34.2 & 41.7 \\
Mean cosine, different images   & 0.60 & --   & 0.72 & -- \\
Mean cosine, different clips    & 0.67 & --   & 0.84 & -- \\
Matched minus random, clips     & 0.26 & --   & 0.11 & -- \\
\bottomrule
\end{tabular}
\end{table}

\begin{table}[!htbp]
\centering
\small
\caption{\semb after 250 steps of contrastive fine-tuning, with InfoNCE as the main loss and
with the regularisers of \teacher's recipe. Measured with the development suite
(\S\ref{sec:analysis}).}
\label{tab:infonce}
\begin{tabular}{@{}l r r r@{}}
\toprule
& Distilled & + InfoNCE & + InfoNCE, teacher recipe \\
\midrule
STS-B (Spearman)                & 82.9 & 48.2 & 79.0 \\
Flickr30k R@1, image $\to$ text & 84.5 & 65.9 & 75.5 \\
Flickr30k R@1, text $\to$ image & 73.1 & 59.2 & 66.4 \\
Oxford Pets, zero-shot          & 64.5 & 18.5 & 36.2 \\
CUB-200~\citep{wah2011cub}, image $\to$ image & 66.8 & 46.1 & 62.4 \\
\bottomrule
\end{tabular}
\end{table}

\subsection{Optimisation on long runs}
\label{sec:analysis:averaging}

In the stable phase of Stage~2, single checkpoints stopped improving while the training
losses still fell, which follows from the state of the optimiser. For independent zero-mean
gradients, the ratio $m^2/v$ of Adam's squared first moment to its second moment equals
$(1-\beta_1)/(1+\beta_1)\approx0.053$, and the measured ratio per parameter group was
0.011--0.054, at or below this pure-noise value, so noise dominates the gradient of each step. The squared displacement of the
weights over 10k steps was also only 1.6--1.8 times that over 5k steps, where steady drift
would give a factor of 4 and a random walk a factor of 2. The weights therefore fluctuate
around a centre, and an average of checkpoints estimates that centre.

Equal-weight averages over windows of 40--80k steps improve Flickr30k R@1 by 3--5 points
over single stable-phase checkpoints at no training cost
(Table~\ref{tab:averaging}), and in a separate measurement they lowered the WER on
LibriSpeech test-clean by about 15\% relative. A short decay started from the best average, over 4\% of the stage, does not improve on the
average itself, but its checkpoints add diversity, and \sbase, which averages stable-phase
and decay checkpoints (\S\ref{sec:training:phase2}), gives the best image-to-text retrieval
in Table~\ref{tab:averaging}. Weighted averages do not improve on equal weights, so all released
models use equal weights. In this setting, averaging takes the place of the decay phase of a
warmup--stable--decay schedule.

\begin{table}[!htbp]
\centering
\small
\caption{Equal-weight checkpoint averages in the Stage-2 stable phase, compared with single
checkpoints and with a learning-rate decay started from the best average.}
\label{tab:averaging}
\begin{tabular}{l c c c}
\toprule
& \multicolumn{2}{c}{Flickr30k R@1} & \\
\cmidrule(lr){2-3}
Model & Image $\to$ text & Text $\to$ image & STS-B \\
\midrule
Single checkpoints, 170k--225k steps & 76.3--79.2 & 65.9--67.0 & 83.7--84.8 \\
Average, 150k--190k & 81.6 & 69.9 & 85.6 \\
Average, 150k--210k & 82.8 & 70.4 & 84.8 \\
Average, 150k--230k & 82.8 & 70.9 & 85.4 \\
Decay from the 150k--230k average & 81.2 & 69.7 & 83.7 \\
\midrule
\textbf{\base} (released) & 83.6 & 70.3 & 84.9 \\
\bottomrule
\end{tabular}
\end{table}

\section{Discussion and Limitations}
\label{sec:discussion}

\paragraph{Contributions of teacher and student.}
The teacher provides two kinds of information. Its discrete codes indicate what each
patch and frame contains, and its pooled vectors and their neighbourhoods indicate where
each input belongs in the shared space. The student inherits no weights and receives no
token-level targets for text from the teacher. Word order, token-level semantics, the binding of
words to image regions and sounds, and the ability to write are trained by the student's
own objectives in the shared trunk. We attribute to them the task types on which the
student surpasses the teacher (compositionality and vision-centric QA) as well as the
capabilities the teacher lacks. Without matched ablations this attribution remains a
hypothesis. In particular, the order tasks of ARO can be partly solved from the text
alone~\citep{hsieh2023sugarcrepe}, so the gain there need not reflect grounding.

\paragraph{Implications for compact multimodal models.}
The results suggest a different way to build multimodal encoders for devices and
high-throughput services. Instead of compressing a tower per modality, one trunk can learn
all modalities from the targets of a strong tower-based teacher, with modality experts
providing capacity at no extra cost per token. One pre-trained trunk then serves embedding,
fine-tuned decisions and generation, and one \sbase checkpoint can replace several deployed
models.
Because quality depends on depth differently per modality (\S\ref{sec:results:scaling}),
depth can be chosen per use case, and because the vector space is shared, small encoders
can query an index built by a large model without re-embedding it.

\paragraph{Controlled ablations.}
Each released model comes from one training trajectory. We did not train a tower-based
model of the same size and budget, nor variants without the cross-modal, segmentation or
teacher-code objectives. Our explanations for the student's advantages over the teacher
and for the value of a shared trunk rest on layer-wise retrieval, cross-model retrieval
and the per-task profile rather than on matched ablations. A tower baseline with the same
budget and ablations of the auxiliary objectives at a smaller scale are the natural next
experiments.

\paragraph{Cost of generation.}
The attention is bidirectional, so every pass of mask-predict decoding encodes the whole
sequence again and no states can be cached. This keeps the memory of short outputs such as
captions low, while on long transcripts most dedicated recognisers remain 2.4--13$\times$ faster at batch
size 32 even when confident slots are fixed early (\S\ref{sec:results:genspeed}), and only
Whisper large-v3-turbo is as slow. Without the threshold the gap is several times larger
(\S\ref{sec:analysis:schedules}).

\paragraph{Dependence on the teacher.}
The embedding space is the teacher's, so distillation cannot help where the teacher's
vectors are weak, and the bank loss also transfers the teacher's ranking errors. The
student also stays below the teacher where world knowledge matters, such as rare names of
species, products and aircraft.

\needspace{6\baselineskip}
\paragraph{Scope.}
\begin{itemize}[leftmargin=*,itemsep=1pt]
  \item Images are fixed at $256\times256$ pixels and 256 tokens to keep the encoder
  fast. Text in images cannot be read at this resolution, and the document and
  rendered-text tasks of MIEB are outside the scope of the model.
  \item Text, captions and speech are in English, and non-speech audio such as music and
  environmental sound is not covered.
  \item Text is limited to the trained length of 8192 tokens, and audio clips to 60\,s, so
  longer recordings should be split into segments.
  \item The model transcribes speech and writes short descriptions. It does not follow
  instructions or answer open questions.
\end{itemize}

\paragraph{The Discriminator.}
The \sdisc received a short replaced-token-detection stage on top of a model
trained mostly for embeddings. A longer replaced-token-detection stage is the natural next step to close its gap on CoLA
and RTE (\S\ref{sec:results:glue}).

\section{Conclusion}
\label{sec:conclusion}

We presented \omni, a family of compact encoders in which text, images and English speech
share one DeBERTa trunk. The trunk is trained from scratch, without pre-trained vision or
audio weights, under a multi-tower teacher that supervises two depths, with discrete codes of the
teacher's features at a middle layer and its embeddings and their neighbourhoods at the top.
Word order, grounding and the ability to write are trained by the student's own objectives.
\semb stays within 1.2 points of the teacher on text and English speech and reaches 91.5\%
of it on images with 2.7$\times$ fewer active parameters per image, and \stiny keeps over
96\% of the teacher's text and speech scores with up to 15$\times$ fewer active parameters.
All Embedders share the teacher's vector space and encode images and speech 4--18$\times$
faster on GPU, \semb surpasses the teacher on compositionality and vision-centric QA, and
the int8 encoders of \stiny take under 100\,MB per modality.

The same pre-training makes the encoder a backbone for multimodal decisions and a
generator that transcribes LibriSpeech close to Whisper small.en and captions images at
79 CIDEr zero-shot on NoCaps, with selection among six candidates, in both cases without a decoder.
With a single candidate it captions images 5--9$\times$ faster than SmolVLM-500M at similar
CIDEr and in a twelfth of the memory per batch. The five models are available in the collection
\url{https://huggingface.co/collections/knowledgator/omnideberta-6b16979f305fbb0d598921eb} and load with
\texttt{trust\_remote\_code=True} (Appendix~\ref{app:usage}).

\section*{Acknowledgements}
The computing resources for training the models in this work were provided
through a grant from Google for Startups.

\bibliographystyle{plainnat}
\bibliography{references}

@inproceedings{clark2020electra,
  title     = {{ELECTRA}: Pre-training Text Encoders as Discriminators Rather Than Generators},
  author    = {Clark, Kevin and Luong, Minh-Thang and Le, Quoc V. and Manning, Christopher D.},
  booktitle = {International Conference on Learning Representations},
  year      = {2020}
}

@inproceedings{devlin2019bert,
  title     = {{BERT}: Pre-training of Deep Bidirectional Transformers for Language Understanding},
  author    = {Devlin, Jacob and Chang, Ming-Wei and Lee, Kenton and Toutanova, Kristina},
  booktitle = {Conference of the North American Chapter of the Association for Computational Linguistics},
  year      = {2019}
}

@article{liu2019roberta,
  title   = {{RoBERTa}: A Robustly Optimized {BERT} Pretraining Approach},
  author  = {Liu, Yinhan and Ott, Myle and Goyal, Naman and Du, Jingfei and Joshi, Mandar and Chen, Danqi and Levy, Omer and Lewis, Mike and Zettlemoyer, Luke and Stoyanov, Veselin},
  journal = {arXiv preprint arXiv:1907.11692},
  year    = {2019}
}

@inproceedings{he2021deberta,
  title     = {{DeBERTa}: Decoding-enhanced {BERT} with Disentangled Attention},
  author    = {He, Pengcheng and Liu, Xiaodong and Gao, Jianfeng and Chen, Weizhu},
  booktitle = {International Conference on Learning Representations},
  year      = {2021}
}

@inproceedings{he2023debertav3,
  title     = {{DeBERTaV3}: Improving {DeBERTa} using {ELECTRA}-Style Pre-Training with Gradient-Disentangled Embedding Sharing},
  author    = {He, Pengcheng and Gao, Jianfeng and Chen, Weizhu},
  booktitle = {International Conference on Learning Representations},
  year      = {2023}
}

@inproceedings{warner2024modernbert,
  title   = {Smarter, Better, Faster, Longer: A Modern Bidirectional Encoder for Fast, Memory Efficient, and Long Context Finetuning and Inference},
  author  = {Warner, Benjamin and Chaffin, Antoine and Clavi{\'e}, Benjamin and Weller, Orion and Hallstr{\"o}m, Oskar and Taghadouini, Said and Gallagher, Alexis and Biswas, Raja and Ladhak, Faisal and Aarsen, Tom and Cooper, Nathan and Adams, Griffin and Howard, Jeremy and Poli, Iacopo},
  booktitle = {Annual Meeting of the Association for Computational Linguistics},
  year    = {2025}
}

@misc{stepanov2026gliformer,
  title        = {{GLiFormer}: A Generalist Multitask Transformer Encoder},
  author       = {Stepanov, Ihor and
                  Shtopko, Mykhailo and
                  Vodianytskyi, Dmytro and
                  Lukashov, Oleksandr and
                  Yaroshenko, Mykyta},
  year         = {2026},
  howpublished = {Knowledgator Engineering},
  url          = {https://www.knowledgator.com/research/gliformer.pdf}
}

@inproceedings{weller2025ettin,
  title   = {Seq vs Seq: An Open Suite of Paired Encoders and Decoders},
  author  = {Weller, Orion and Ricci, Kathryn and Marone, Marc and Chaffin, Antoine and Lawrie, Dawn and Van Durme, Benjamin},
  booktitle = {International Conference on Learning Representations},
  year    = {2026}
}

@article{marone2025mmbert,
  title   = {{mmBERT}: A Modern Multilingual Encoder with Annealed Language Learning},
  author  = {Marone, Marc and Weller, Orion and Fleshman, William and Yang, Eugene and Lawrie, Dawn and Van Durme, Benjamin},
  journal = {arXiv preprint arXiv:2509.06888},
  year    = {2025}
}

@inproceedings{wortsman2023stable,
  title     = {Stable and Low-Precision Training for Large-Scale Vision-Language Models},
  author    = {Wortsman, Mitchell and Dettmers, Tim and Zettlemoyer, Luke and Morcos, Ari and Farhadi, Ali and Schmidt, Ludwig},
  booktitle = {Advances in Neural Information Processing Systems},
  year      = {2023}
}

@article{hu2024minicpm,
  title   = {{MiniCPM}: Unveiling the Potential of Small Language Models with Scalable Training Strategies},
  author  = {Hu, Shengding and others},
  journal = {arXiv preprint arXiv:2404.06395},
  year    = {2024}
}

@inproceedings{hagele2024scaling,
  title     = {Scaling Laws and Compute-Optimal Training Beyond Fixed Training Durations},
  author    = {H{\"a}gele, Alexander and Bakouch, Elie and Kosson, Atli and Ben Allal, Loubna and {von Werra}, Leandro and Jaggi, Martin},
  booktitle = {Advances in Neural Information Processing Systems},
  year      = {2024}
}

@inproceedings{muennighoff2023mteb,
  title     = {{MTEB}: Massive Text Embedding Benchmark},
  author    = {Muennighoff, Niklas and Tazi, Nouamane and Magne, Lo{\"i}c and Reimers, Nils},
  booktitle = {Conference of the European Chapter of the Association for Computational Linguistics},
  year      = {2023}
}

@inproceedings{enevoldsen2025mmteb,
  title     = {{MMTEB}: Massive Multilingual Text Embedding Benchmark},
  author    = {Enevoldsen, Kenneth and others},
  booktitle = {International Conference on Learning Representations},
  year      = {2025}
}

@inproceedings{zaratiana2024gliner,
  title     = {{GLiNER}: Generalist Model for Named Entity Recognition using Bidirectional Transformer},
  author    = {Zaratiana, Urchade and Tomeh, Nadi and Holat, Pierre and Charnois, Thierry},
  booktitle = {Conference of the North American Chapter of the Association for Computational Linguistics},
  year      = {2024}
}

@article{stepanov2024gliner,
  title   = {{GLiNER} multi-task: Generalist Lightweight Model for Various Information Extraction Tasks},
  author  = {Stepanov, Ihor and Shtopko, Mykhailo},
  journal = {arXiv preprint arXiv:2406.12925},
  year    = {2024}
}

@article{stepanov2025gliclass,
  title   = {{GLiClass}: Generalist Lightweight Model for Sequence Classification Tasks},
  author  = {Stepanov, Ihor and Shtopko, Mykhailo and Vodianytskyi, Dmytro and Lukashov, Oleksandr and Yavorskyi, Alexander and Yaroshenko, Mykyta},
  journal = {arXiv preprint arXiv:2508.07662},
  year    = {2025}
}

@inproceedings{lewis2020rag,
  title     = {Retrieval-Augmented Generation for Knowledge-Intensive {NLP} Tasks},
  author    = {Lewis, Patrick and Perez, Ethan and Piktus, Aleksandra and Petroni, Fabio and Karpukhin, Vladimir and Goyal, Naman and K{\"u}ttler, Heinrich and Lewis, Mike and Yih, Wen-tau and Rockt{\"a}schel, Tim and Riedel, Sebastian and Kiela, Douwe},
  booktitle = {Advances in Neural Information Processing Systems},
  year      = {2020}
}

@inproceedings{wettig2023mask,
  title     = {Should You Mask 15\% in Masked Language Modeling?},
  author    = {Wettig, Alexander and Gao, Tianyu and Zhong, Zexuan and Chen, Danqi},
  booktitle = {Conference of the European Chapter of the Association for Computational Linguistics},
  year      = {2023}
}

@article{vera2025embeddinggemma,
  title   = {{EmbeddingGemma}: Powerful and Lightweight Text Representations},
  author  = {Schechter Vera, Henrique and Dua, Sahil and Zhang, Biao and Salz, Daniel and Mullins, Ryan and others},
  journal = {arXiv preprint arXiv:2509.20354},
  year    = {2025}
}

@inproceedings{lan2020albert,
  title     = {{ALBERT}: A Lite {BERT} for Self-supervised Learning of Language Representations},
  author    = {Lan, Zhenzhong and Chen, Mingda and Goodman, Sebastian and Gimpel, Kevin and Sharma, Piyush and Soricut, Radu},
  booktitle = {International Conference on Learning Representations},
  year      = {2020}
}

@inproceedings{wang2019glue,
  title     = {{GLUE}: A Multi-Task Benchmark and Analysis Platform for Natural Language Understanding},
  author    = {Wang, Alex and Singh, Amanpreet and Michael, Julian and Hill, Felix and Levy, Omer and Bowman, Samuel R.},
  booktitle = {International Conference on Learning Representations},
  year      = {2019}
}

@article{oord2018cpc,
  title   = {Representation Learning with Contrastive Predictive Coding},
  author  = {van den Oord, Aaron and Li, Yazhe and Vinyals, Oriol},
  journal = {arXiv preprint arXiv:1807.03748},
  year    = {2018}
}

@article{shtopko2026modernelectra,
  title   = {{ModernELECTRA}: Replaced-Token Detection with Boundary-Window Reconstruction for Compact Encoders that Classify and Embed},
  author  = {Shtopko, Mykhailo and Stepanov, Ihor and Vodianytskyi, Dmytro and Lukashov, Oleksandr},
  journal = {arXiv preprint arXiv:2611.31495},
  year    = {2026}
}

@article{embeddinggemma2,
  title   = {{EmbeddingGemma 2}: Unified and Efficient Multimodal Representations},
  author  = {Schechter Vera, Henrique and Dua, Sahil and Andonov, Jovan and others},
  journal = {arXiv preprint arXiv:2610.37364},
  year    = {2026}
}

@article{omnic2026,
  title   = {{Omni-C}: Compressing Heterogeneous Modalities into a Single Dense Encoder},
  author  = {Lau, Kin Wai and Rehman, Yasar Abbas Ur and Po, Lai-Man and de Gusm{\~a}o, Pedro Porto Buarque},
  journal = {arXiv preprint arXiv:2603.05528},
  year    = {2026}
}

@inproceedings{leaf2025,
  title     = {{LEAF}: Knowledge Distillation of Text Embedding Models with Teacher-Aligned Representations},
  author    = {Vujanic, Robin and R{\"u}ckstie{\ss}, Thomas},
  booktitle = {Annual Meeting of the Association for Computational Linguistics},
  year      = {2026}
}

@article{srivastav2025openasr,
  title   = {Open {ASR} Leaderboard: Towards Reproducible and Transparent Multilingual and Long-Form Speech Recognition Evaluation},
  author  = {Srivastav, Vaibhav and others},
  journal = {arXiv preprint arXiv:2510.06961},
  year    = {2025}
}

@article{xiao2025mieb,
  title   = {{MIEB}: Massive Image Embedding Benchmark},
  author  = {Xiao, Chenghao and others},
  journal = {arXiv preprint arXiv:2504.10471},
  year    = {2025}
}

@article{lee2025geminiembedding,
  title   = {Gemini Embedding: Generalizable Embeddings from {Gemini}},
  author  = {Lee, Jinhyuk and others},
  journal = {arXiv preprint arXiv:2503.07891},
  year    = {2025}
}

@inproceedings{radford2021clip,
  title     = {Learning Transferable Visual Models From Natural Language Supervision},
  author    = {Radford, Alec and Kim, Jong Wook and Hallacy, Chris and Ramesh, Aditya and Goh, Gabriel and Agarwal, Sandhini and Sastry, Girish and Askell, Amanda and Mishkin, Pamela and Clark, Jack and Krueger, Gretchen and Sutskever, Ilya},
  booktitle = {International Conference on Machine Learning},
  year      = {2021}
}

@inproceedings{jia2021align,
  title     = {Scaling Up Visual and Vision-Language Representation Learning With Noisy Text Supervision},
  author    = {Jia, Chao and Yang, Yinfei and Xia, Ye and Chen, Yi-Ting and Parekh, Zarana and Pham, Hieu and Le, Quoc V. and Sung, Yunhsuan and Li, Zhen and Duerig, Tom},
  booktitle = {International Conference on Machine Learning},
  year      = {2021}
}

@inproceedings{zhai2023siglip,
  title     = {Sigmoid Loss for Language Image Pre-Training},
  author    = {Zhai, Xiaohua and Mustafa, Basil and Kolesnikov, Alexander and Beyer, Lucas},
  booktitle = {IEEE/CVF International Conference on Computer Vision},
  year      = {2023}
}

@inproceedings{cherti2023openclip,
  title     = {Reproducible Scaling Laws for Contrastive Language-Image Learning},
  author    = {Cherti, Mehdi and Beaumont, Romain and Wightman, Ross and Wortsman, Mitchell and Ilharco, Gabriel and Gordon, Cade and Schuhmann, Christoph and Schmidt, Ludwig and Jitsev, Jenia},
  booktitle = {IEEE/CVF Conference on Computer Vision and Pattern Recognition},
  year      = {2023}
}

@inproceedings{gadre2023datacomp,
  title     = {{DataComp}: In Search of the Next Generation of Multimodal Datasets},
  author    = {Gadre, Samir Yitzhak and others},
  booktitle = {Advances in Neural Information Processing Systems, Datasets and Benchmarks Track},
  year      = {2023}
}

@inproceedings{elizalde2023clap,
  title     = {{CLAP}: Learning Audio Concepts from Natural Language Supervision},
  author    = {Elizalde, Benjamin and Deshmukh, Soham and Al Ismail, Mahmoud and Wang, Huaming},
  booktitle = {IEEE International Conference on Acoustics, Speech and Signal Processing},
  year      = {2023}
}

@inproceedings{wu2023laionclap,
  title     = {Large-Scale Contrastive Language-Audio Pretraining with Feature Fusion and Keyword-to-Caption Augmentation},
  author    = {Wu, Yusong and Chen, Ke and Zhang, Tianyu and Hui, Yuchen and Berg-Kirkpatrick, Taylor and Dubnov, Shlomo},
  booktitle = {IEEE International Conference on Acoustics, Speech and Signal Processing},
  year      = {2023}
}

@inproceedings{girdhar2023imagebind,
  title     = {{ImageBind}: One Embedding Space To Bind Them All},
  author    = {Girdhar, Rohit and El-Nouby, Alaaeldin and Liu, Zhuang and Singh, Mannat and Alwala, Kalyan Vasudev and Joulin, Armand and Misra, Ishan},
  booktitle = {IEEE/CVF Conference on Computer Vision and Pattern Recognition},
  year      = {2023}
}

@inproceedings{zhu2024languagebind,
  title     = {{LanguageBind}: Extending Video-Language Pretraining to N-modality by Language-based Semantic Alignment},
  author    = {Zhu, Bin and others},
  booktitle = {International Conference on Learning Representations},
  year      = {2024}
}

@article{jiang2024e5v,
  title   = {{E5-V}: Universal Embeddings with Multimodal Large Language Models},
  author  = {Jiang, Ting and others},
  journal = {arXiv preprint arXiv:2407.12580},
  year    = {2024}
}

@inproceedings{jiang2025vlm2vec,
  title     = {{VLM2Vec}: Training Vision-Language Models for Massive Multimodal Embedding Tasks},
  author    = {Jiang, Ziyan and Meng, Rui and Yang, Xinyi and Yavuz, Semih and Zhou, Yingbo and Chen, Wenhu},
  booktitle = {International Conference on Learning Representations},
  year      = {2025}
}

@inproceedings{zhang2025gme,
  title     = {{GME}: Improving Universal Multimodal Retrieval by Multimodal {LLMs}},
  author    = {Zhang, Xin and others},
  booktitle = {IEEE/CVF Conference on Computer Vision and Pattern Recognition},
  year      = {2025}
}

@inproceedings{vasu2024mobileclip,
  title     = {{MobileCLIP}: Fast Image-Text Models through Multi-Modal Reinforced Training},
  author    = {Vasu, Pavan Kumar Anasosalu and Pouransari, Hadi and Faghri, Fartash and Vemulapalli, Raviteja and Tuzel, Oncel},
  booktitle = {IEEE/CVF Conference on Computer Vision and Pattern Recognition},
  year      = {2024}
}

@inproceedings{akbari2021vatt,
  title     = {{VATT}: Transformers for Multimodal Self-Supervised Learning from Raw Video, Audio and Text},
  author    = {Akbari, Hassan and Yuan, Liangzhe and Qian, Rui and Chuang, Wei-Hong and Chang, Shih-Fu and Cui, Yin and Gong, Boqing},
  booktitle = {Advances in Neural Information Processing Systems},
  year      = {2021}
}

@inproceedings{bao2022vlmo,
  title     = {{VLMo}: Unified Vision-Language Pre-Training with Mixture-of-Modality-Experts},
  author    = {Bao, Hangbo and Wang, Wenhui and Dong, Li and Liu, Qiang and Mohammed, Owais Khan and Aggarwal, Kriti and Som, Subhojit and Piao, Songhao and Wei, Furu},
  booktitle = {Advances in Neural Information Processing Systems},
  year      = {2022}
}

@inproceedings{wang2023beit3,
  title     = {Image as a Foreign Language: {BEiT} Pretraining for Vision and Vision-Language Tasks},
  author    = {Wang, Wenhui and others},
  booktitle = {IEEE/CVF Conference on Computer Vision and Pattern Recognition},
  year      = {2023}
}

@article{wang2023onepeace,
  title   = {{ONE-PEACE}: Exploring One General Representation Model Toward Unlimited Modalities},
  author  = {Wang, Peng and others},
  journal = {arXiv preprint arXiv:2305.11172},
  year    = {2023}
}

@inproceedings{mustafa2022limoe,
  title     = {Multimodal Contrastive Learning with {LIMoE}: the Language-Image Mixture of Experts},
  author    = {Mustafa, Basil and Riquelme, Carlos and Puigcerver, Joan and Jenatton, Rodolphe and Houlsby, Neil},
  booktitle = {Advances in Neural Information Processing Systems},
  year      = {2022}
}

@inproceedings{komatsuzaki2023upcycling,
  title     = {Sparse Upcycling: Training Mixture-of-Experts from Dense Checkpoints},
  author    = {Komatsuzaki, Aran and Puigcerver, Joan and Lee-Thorp, James and Riquelme Ruiz, Carlos and Mustafa, Basil and Ainslie, Joshua and Tay, Yi and Dehghani, Mostafa and Houlsby, Neil},
  booktitle = {International Conference on Learning Representations},
  year      = {2023}
}

@inproceedings{liu2021swin,
  title     = {Swin Transformer: Hierarchical Vision Transformer using Shifted Windows},
  author    = {Liu, Ze and Lin, Yutong and Cao, Yue and Hu, Han and Wei, Yixuan and Zhang, Zheng and Lin, Stephen and Guo, Baining},
  booktitle = {IEEE/CVF International Conference on Computer Vision},
  year      = {2021}
}

@inproceedings{bao2022beit,
  title     = {{BEiT}: {BERT} Pre-Training of Image Transformers},
  author    = {Bao, Hangbo and Dong, Li and Piao, Songhao and Wei, Furu},
  booktitle = {International Conference on Learning Representations},
  year      = {2022}
}

@article{peng2022beitv2,
  title   = {{BEiT v2}: Masked Image Modeling with Vector-Quantized Visual Tokenizers},
  author  = {Peng, Zhiliang and Dong, Li and Bao, Hangbo and Ye, Qixiang and Wei, Furu},
  journal = {arXiv preprint arXiv:2208.06366},
  year    = {2022}
}

@inproceedings{he2022mae,
  title     = {Masked Autoencoders Are Scalable Vision Learners},
  author    = {He, Kaiming and Chen, Xinlei and Xie, Saining and Li, Yanghao and Doll{\'a}r, Piotr and Girshick, Ross},
  booktitle = {IEEE/CVF Conference on Computer Vision and Pattern Recognition},
  year      = {2022}
}

@inproceedings{baevski2020wav2vec2,
  title     = {wav2vec 2.0: A Framework for Self-Supervised Learning of Speech Representations},
  author    = {Baevski, Alexei and Zhou, Yuhao and Mohamed, Abdelrahman and Auli, Michael},
  booktitle = {Advances in Neural Information Processing Systems},
  year      = {2020}
}

@article{hsu2021hubert,
  title   = {{HuBERT}: Self-Supervised Speech Representation Learning by Masked Prediction of Hidden Units},
  author  = {Hsu, Wei-Ning and Bolte, Benjamin and Tsai, Yao-Hung Hubert and Lakhotia, Kushal and Salakhutdinov, Ruslan and Mohamed, Abdelrahman},
  journal = {IEEE/ACM Transactions on Audio, Speech, and Language Processing},
  volume  = {29},
  year    = {2021}
}

@article{chen2022wavlm,
  title   = {{WavLM}: Large-Scale Self-Supervised Pre-Training for Full Stack Speech Processing},
  author  = {Chen, Sanyuan and others},
  journal = {IEEE Journal of Selected Topics in Signal Processing},
  volume  = {16},
  year    = {2022}
}

@article{geng2022m3ae,
  title   = {Multimodal Masked Autoencoders Learn Transferable Representations},
  author  = {Geng, Xinyang and Liu, Hao and Lee, Lisa and Schuurmans, Dale and Levine, Sergey and Abbeel, Pieter},
  journal = {arXiv preprint arXiv:2205.14204},
  year    = {2022}
}

@inproceedings{kwon2023maskvlm,
  title     = {Masked Vision and Language Modeling for Multi-modal Representation Learning},
  author    = {Kwon, Gukyeong and Cai, Zhaowei and Ravichandran, Avinash and Bas, Erhan and Bhotika, Rahul and Soatto, Stefano},
  booktitle = {International Conference on Learning Representations},
  year      = {2023}
}

@inproceedings{singh2022flava,
  title     = {{FLAVA}: A Foundational Language And Vision Alignment Model},
  author    = {Singh, Amanpreet and Hu, Ronghang and Goswami, Vedanuj and Couairon, Guillaume and Galuba, Wojciech and Rohrbach, Marcus and Kiela, Douwe},
  booktitle = {IEEE/CVF Conference on Computer Vision and Pattern Recognition},
  year      = {2022}
}

@inproceedings{wang2022ofa,
  title     = {{OFA}: Unifying Architectures, Tasks, and Modalities Through a Simple Sequence-to-Sequence Learning Framework},
  author    = {Wang, Peng and others},
  booktitle = {International Conference on Machine Learning},
  year      = {2022}
}

@inproceedings{xiao2024florence2,
  title     = {{Florence-2}: Advancing a Unified Representation for a Variety of Vision Tasks},
  author    = {Xiao, Bin and others},
  booktitle = {IEEE/CVF Conference on Computer Vision and Pattern Recognition},
  year      = {2024}
}

@inproceedings{park2019rkd,
  title     = {Relational Knowledge Distillation},
  author    = {Park, Wonpyo and Kim, Dongju and Lu, Yan and Cho, Minsu},
  booktitle = {IEEE/CVF Conference on Computer Vision and Pattern Recognition},
  year      = {2019}
}

@inproceedings{tian2020crd,
  title     = {Contrastive Representation Distillation},
  author    = {Tian, Yonglong and Krishnan, Dilip and Isola, Phillip},
  booktitle = {International Conference on Learning Representations},
  year      = {2020}
}

@inproceedings{fang2021seed,
  title     = {{SEED}: Self-supervised Distillation For Visual Representation},
  author    = {Fang, Zhiyuan and Wang, Jianfeng and Wang, Lijuan and Zhang, Lei and Yang, Yezhou and Liu, Zicheng},
  booktitle = {International Conference on Learning Representations},
  year      = {2021}
}

@inproceedings{ranzinger2024radio,
  title     = {{AM-RADIO}: Agglomerative Vision Foundation Model -- Reduce All Domains Into One},
  author    = {Ranzinger, Mike and Heinrich, Greg and Kautz, Jan and Molchanov, Pavlo},
  booktitle = {IEEE/CVF Conference on Computer Vision and Pattern Recognition},
  year      = {2024}
}

@article{duquenne2023sonar,
  title   = {{SONAR}: Sentence-Level Multimodal and Language-Agnostic Representations},
  author  = {Duquenne, Paul-Ambroise and Schwenk, Holger and Sagot, Beno{\^\i}t},
  journal = {arXiv preprint arXiv:2308.11466},
  year    = {2023}
}

@inproceedings{reimers2020multilingual,
  title     = {Making Monolingual Sentence Embeddings Multilingual using Knowledge Distillation},
  author    = {Reimers, Nils and Gurevych, Iryna},
  booktitle = {Conference on Empirical Methods in Natural Language Processing},
  year      = {2020}
}

@inproceedings{izmailov2018swa,
  title     = {Averaging Weights Leads to Wider Optima and Better Generalization},
  author    = {Izmailov, Pavel and Podoprikhin, Dmitrii and Garipov, Timur and Vetrov, Dmitry and Wilson, Andrew Gordon},
  booktitle = {Conference on Uncertainty in Artificial Intelligence},
  year      = {2018}
}

@inproceedings{wortsman2022soups,
  title     = {Model Soups: Averaging Weights of Multiple Fine-Tuned Models Improves Accuracy without Increasing Inference Time},
  author    = {Wortsman, Mitchell and others},
  booktitle = {International Conference on Machine Learning},
  year      = {2022}
}

@inproceedings{ghazvininejad2019maskpredict,
  title     = {Mask-Predict: Parallel Decoding of Conditional Masked Language Models},
  author    = {Ghazvininejad, Marjan and Levy, Omer and Liu, Yinhan and Zettlemoyer, Luke},
  booktitle = {Conference on Empirical Methods in Natural Language Processing},
  year      = {2019}
}

@inproceedings{sahoo2024mdlm,
  title     = {Simple and Effective Masked Diffusion Language Models},
  author    = {Sahoo, Subham Sekhar and others},
  booktitle = {Advances in Neural Information Processing Systems},
  year      = {2024}
}

@article{nie2025llada,
  title   = {Large Language Diffusion Models},
  author  = {Nie, Shen and others},
  journal = {arXiv preprint arXiv:2502.09992},
  year    = {2025}
}

@inproceedings{luddecke2022clipseg,
  title     = {Image Segmentation Using Text and Image Prompts},
  author    = {L{\"u}ddecke, Timo and Ecker, Alexander},
  booktitle = {IEEE/CVF Conference on Computer Vision and Pattern Recognition},
  year      = {2022}
}

@inproceedings{cheng2021maskformer,
  title     = {Per-Pixel Classification is Not All You Need for Semantic Segmentation},
  author    = {Cheng, Bowen and Schwing, Alexander G. and Kirillov, Alexander},
  booktitle = {Advances in Neural Information Processing Systems},
  year      = {2021}
}

@inproceedings{kirillov2023sam,
  title     = {Segment Anything},
  author    = {Kirillov, Alexander and others},
  booktitle = {IEEE/CVF International Conference on Computer Vision},
  year      = {2023}
}

@inproceedings{touvron2021deit,
  title     = {Training Data-Efficient Image Transformers \& Distillation through Attention},
  author    = {Touvron, Hugo and Cord, Matthieu and Douze, Matthijs and Massa, Francisco and Sablayrolles, Alexandre and J{\'e}gou, Herv{\'e}},
  booktitle = {International Conference on Machine Learning},
  year      = {2021}
}

@inproceedings{radford2023whisper,
  title     = {Robust Speech Recognition via Large-Scale Weak Supervision},
  author    = {Radford, Alec and Kim, Jong Wook and Xu, Tao and Brockman, Greg and McLeavey, Christine and Sutskever, Ilya},
  booktitle = {International Conference on Machine Learning},
  year      = {2023}
}

@inproceedings{vedantam2015cider,
  title     = {{CIDEr}: Consensus-based Image Description Evaluation},
  author    = {Vedantam, Ramakrishna and Zitnick, C. Lawrence and Parikh, Devi},
  booktitle = {IEEE Conference on Computer Vision and Pattern Recognition},
  year      = {2015}
}

@inproceedings{agrawal2019nocaps,
  title     = {nocaps: novel object captioning at scale},
  author    = {Agrawal, Harsh and others},
  booktitle = {IEEE/CVF International Conference on Computer Vision},
  year      = {2019}
}

@inproceedings{karpathy2015deep,
  title     = {Deep Visual-Semantic Alignments for Generating Image Descriptions},
  author    = {Karpathy, Andrej and Fei-Fei, Li},
  booktitle = {IEEE Conference on Computer Vision and Pattern Recognition},
  year      = {2015}
}

@inproceedings{alayrac2022flamingo,
  title     = {Flamingo: a Visual Language Model for Few-Shot Learning},
  author    = {Alayrac, Jean-Baptiste and others},
  booktitle = {Advances in Neural Information Processing Systems},
  year      = {2022}
}

@inproceedings{huang2023kosmos1,
  title     = {Language Is Not All You Need: Aligning Perception with Language Models},
  author    = {Huang, Shaohan and others},
  booktitle = {Advances in Neural Information Processing Systems},
  year      = {2023}
}

@article{marafioti2025smolvlm,
  title   = {{SmolVLM}: Redefining Small and Efficient Multimodal Models},
  author  = {Marafioti, Andr{\'e}s and others},
  journal = {arXiv preprint arXiv:2504.05299},
  year    = {2025}
}

@article{he2024upcycling,
  title   = {Upcycling Large Language Models into Mixture of Experts},
  author  = {He, Ethan and Khattar, Abhinav and Prenger, Ryan and Korthikanti, Vijay and Yan, Zijie and Liu, Tong and Fan, Shiqing and Aithal, Ashwath and Shoeybi, Mohammad and Catanzaro, Bryan},
  journal = {arXiv preprint arXiv:2410.07524},
  year    = {2024}
}

@article{jeffries2024moonshine,
  title   = {Moonshine: Speech Recognition for Live Transcription and Voice Commands},
  author  = {Jeffries, Nat and King, Evan and Kudlur, Manjunath and Nicholson, Guy and Wang, James and Warden, Pete},
  journal = {arXiv preprint arXiv:2410.15608},
  year    = {2024}
}

@article{elassadi2026maeb,
  title   = {{MAEB}: Massive Audio Embedding Benchmark},
  author  = {El Assadi, Adnan and Chung, Isaac and others},
  journal = {arXiv preprint arXiv:2602.16008},
  year    = {2026}
}

@article{shanbhogue2026geminiembedding2,
  title   = {{Gemini Embedding 2}: A Native Multimodal Embedding Model from {Gemini}},
  author  = {Shanbhogue, Madhuri and others},
  journal = {arXiv preprint arXiv:2605.27295},
  year    = {2026}
}

@inproceedings{yuksekgonul2023aro,
  title     = {When and Why Vision-Language Models Behave like Bags-of-Words, and What to Do About It?},
  author    = {Yuksekgonul, Mert and Bianchi, Federico and Kalluri, Pratyusha and Jurafsky, Dan and Zou, James},
  booktitle = {International Conference on Learning Representations},
  year      = {2023}
}

@inproceedings{tong2024cambrian,
  title     = {Cambrian-1: A Fully Open, Vision-Centric Exploration of Multimodal {LLMs}},
  author    = {Tong, Shengbang and Brown, Ellis and Wu, Penghao and others},
  booktitle = {Advances in Neural Information Processing Systems},
  year      = {2024}
}

@inproceedings{kornblith2019cka,
  title     = {Similarity of Neural Network Representations Revisited},
  author    = {Kornblith, Simon and Norouzi, Mohammad and Lee, Honglak and Hinton, Geoffrey},
  booktitle = {International Conference on Machine Learning},
  year      = {2019}
}

@inproceedings{tian2019fcos,
  title     = {{FCOS}: Fully Convolutional One-Stage Object Detection},
  author    = {Tian, Zhi and Shen, Chunhua and Chen, Hao and He, Tong},
  booktitle = {IEEE/CVF International Conference on Computer Vision},
  year      = {2019}
}

@inproceedings{rezatofighi2019giou,
  title     = {Generalized Intersection over Union: A Metric and a Loss for Bounding Box Regression},
  author    = {Rezatofighi, Hamid and Tsoi, Nathan and Gwak, JunYoung and Sadeghian, Amir and Reid, Ian and Savarese, Silvio},
  booktitle = {IEEE/CVF Conference on Computer Vision and Pattern Recognition},
  year      = {2019}
}

@inproceedings{milletari2016vnet,
  title     = {{V-Net}: Fully Convolutional Neural Networks for Volumetric Medical Image Segmentation},
  author    = {Milletari, Fausto and Navab, Nassir and Ahmadi, Seyed-Ahmad},
  booktitle = {International Conference on 3D Vision},
  year      = {2016}
}

@inproceedings{yang2019xlnet,
  title     = {{XLNet}: Generalized Autoregressive Pretraining for Language Understanding},
  author    = {Yang, Zhilin and Dai, Zihang and Yang, Yiming and Carbonell, Jaime and Salakhutdinov, Ruslan and Le, Quoc V.},
  booktitle = {Advances in Neural Information Processing Systems},
  year      = {2019}
}

@inproceedings{kumar2004mbr,
  title     = {Minimum {Bayes}-Risk Decoding for Statistical Machine Translation},
  author    = {Kumar, Shankar and Byrne, William},
  booktitle = {Proceedings of HLT-NAACL},
  year      = {2004}
}

@article{zhao2023fsdp,
  title   = {{PyTorch FSDP}: Experiences on Scaling Fully Sharded Data Parallel},
  author  = {Zhao, Yanli and Gu, Andrew and Varma, Rohan and others},
  journal = {Proceedings of the VLDB Endowment},
  volume  = {16},
  number  = {12},
  year    = {2023}
}

@inproceedings{panayotov2015librispeech,
  title     = {Librispeech: An {ASR} Corpus Based on Public Domain Audio Books},
  author    = {Panayotov, Vassil and Chen, Guoguo and Povey, Daniel and Khudanpur, Sanjeev},
  booktitle = {IEEE International Conference on Acoustics, Speech and Signal Processing},
  year      = {2015}
}

@article{young2014flickr30k,
  title   = {From Image Descriptions to Visual Denotations: New Similarity Metrics for Semantic Inference over Event Descriptions},
  author  = {Young, Peter and Lai, Alice and Hodosh, Micah and Hockenmaier, Julia},
  journal = {Transactions of the Association for Computational Linguistics},
  volume  = {2},
  year    = {2014}
}

@inproceedings{lin2014coco,
  title     = {Microsoft {COCO}: Common Objects in Context},
  author    = {Lin, Tsung-Yi and Maire, Michael and Belongie, Serge and others},
  booktitle = {European Conference on Computer Vision},
  year      = {2014}
}

@inproceedings{parkhi2012pets,
  title     = {Cats and Dogs},
  author    = {Parkhi, Omkar M. and Vedaldi, Andrea and Zisserman, Andrew and Jawahar, C. V.},
  booktitle = {IEEE Conference on Computer Vision and Pattern Recognition},
  year      = {2012}
}

@inproceedings{krause2013cars,
  title     = {{3D} Object Representations for Fine-Grained Categorization},
  author    = {Krause, Jonathan and Stark, Michael and Deng, Jia and Fei-Fei, Li},
  booktitle = {IEEE International Conference on Computer Vision Workshops},
  year      = {2013}
}

@techreport{wah2011cub,
  title       = {The {Caltech-UCSD} Birds-200-2011 Dataset},
  author      = {Wah, Catherine and Branson, Steve and Welinder, Peter and Perona, Pietro and Belongie, Serge},
  institution = {California Institute of Technology},
  number      = {CNS-TR-2011-001},
  year        = {2011}
}

@inproceedings{cer2017stsb,
  title     = {{SemEval-2017} Task 1: Semantic Textual Similarity Multilingual and Crosslingual Focused Evaluation},
  author    = {Cer, Daniel and Diab, Mona and Agirre, Eneko and Lopez-Gazpio, I{\~n}igo and Specia, Lucia},
  booktitle = {Proceedings of the 11th International Workshop on Semantic Evaluation},
  year      = {2017}
}

@article{faghri2025mobileclip2,
  title   = {{MobileCLIP2}: Improving Multi-Modal Reinforced Training},
  author  = {Faghri, Fartash and Vasu, Pavan Kumar Anasosalu and Koc, Cem and others},
  journal = {arXiv preprint arXiv:2508.20691},
  year    = {2025}
}

@article{zhang2025qwen3embedding,
  title   = {{Qwen3 Embedding}: Advancing Text Embedding and Reranking Through Foundation Models},
  author  = {Zhang, Yanzhao and Li, Mingxin and Long, Dingkun and others},
  journal = {arXiv preprint arXiv:2506.05176},
  year    = {2025}
}

@article{kaddour2022lawa,
  title   = {Stop Wasting My Time! {Saving} Days of {ImageNet} and {BERT} Training with Latest Weight Averaging},
  author  = {Kaddour, Jean},
  journal = {arXiv preprint arXiv:2209.14981},
  year    = {2022}
}

@inproceedings{tung2019spkd,
  title     = {Similarity-Preserving Knowledge Distillation},
  author    = {Tung, Frederick and Mori, Greg},
  booktitle = {IEEE/CVF International Conference on Computer Vision},
  year      = {2019}
}

@inproceedings{abbasi2020compress,
  title     = {{CompRess}: Self-Supervised Learning by Compressing Representations},
  author    = {Abbasi Koohpayegani, Soroush and Tejankar, Ajinkya and Pirsiavash, Hamed},
  booktitle = {Advances in Neural Information Processing Systems},
  year      = {2020}
}

@inproceedings{ethayarajh2019anisotropy,
  title     = {How Contextual are Contextualized Word Representations? {Comparing} the Geometry of {BERT}, {ELMo}, and {GPT-2} Embeddings},
  author    = {Ethayarajh, Kawin},
  booktitle = {Proceedings of EMNLP-IJCNLP},
  year      = {2019}
}

@inproceedings{gao2019degeneration,
  title     = {Representation Degeneration Problem in Training Natural Language Generation Models},
  author    = {Gao, Jun and He, Di and Tan, Xu and Qin, Tao and Wang, Liwei and Liu, Tieyan},
  booktitle = {International Conference on Learning Representations},
  year      = {2019}
}

@inproceedings{wu2021irpe,
  title     = {Rethinking and Improving Relative Position Encoding for Vision Transformer},
  author    = {Wu, Kan and Peng, Houwen and Chen, Minghao and Fu, Jianlong and Chao, Hongyang},
  booktitle = {IEEE/CVF International Conference on Computer Vision},
  year      = {2021}
}

@inproceedings{graves2006ctc,
  title     = {Connectionist Temporal Classification: Labelling Unsegmented Sequence Data with Recurrent Neural Networks},
  author    = {Graves, Alex and Fern{\'a}ndez, Santiago and Gomez, Faustino and Schmidhuber, J{\"u}rgen},
  booktitle = {International Conference on Machine Learning},
  year      = {2006}
}

@inproceedings{xiao2023smoothquant,
  title     = {{SmoothQuant}: Accurate and Efficient Post-Training Quantization for Large Language Models},
  author    = {Xiao, Guangxuan and Lin, Ji and Seznec, Mickael and Wu, Hao and Demouth, Julien and Han, Song},
  booktitle = {International Conference on Machine Learning},
  year      = {2023}
}

@inproceedings{zhou2020unifiedvlp,
  title     = {Unified Vision-Language Pre-Training for Image Captioning and {VQA}},
  author    = {Zhou, Luowei and Palangi, Hamid and Zhang, Lei and Hu, Houdong and Corso, Jason and Gao, Jianfeng},
  booktitle = {Proceedings of the AAAI Conference on Artificial Intelligence},
  year      = {2020}
}

@article{bapna2021slam,
  title   = {{SLAM}: A Unified Encoder for Speech and Language Modeling via Speech-Text Joint Pre-Training},
  author  = {Bapna, Ankur and Chung, Yu-An and Wu, Nan and others},
  journal = {arXiv preprint arXiv:2110.10329},
  year    = {2021}
}

@article{bapna2022mslam,
  title   = {{mSLAM}: Massively Multilingual Joint Pre-Training for Speech and Text},
  author  = {Bapna, Ankur and Cherry, Colin and Zhang, Yu and others},
  journal = {arXiv preprint arXiv:2202.01374},
  year    = {2022}
}

@article{lin2024moma,
  title   = {{MoMa}: Efficient Early-Fusion Pre-training with Mixture of Modality-Aware Experts},
  author  = {Lin, Xi Victoria and Shrivastava, Akshat and Luo, Liang and others},
  journal = {arXiv preprint arXiv:2407.21770},
  year    = {2024}
}

@article{liang2025mot,
  title   = {Mixture-of-Transformers: A Sparse and Scalable Architecture for Multi-Modal Foundation Models},
  author  = {Liang, Weixin and Yu, Lili and Luo, Liang and others},
  journal = {Transactions on Machine Learning Research},
  year    = {2025}
}

@inproceedings{shen2020bct,
  title     = {Towards Backward-Compatible Representation Learning},
  author    = {Shen, Yantao and Xiong, Yuanjun and Xia, Wei and Soatto, Stefano},
  booktitle = {IEEE/CVF Conference on Computer Vision and Pattern Recognition},
  year      = {2020}
}

@inproceedings{hsieh2023sugarcrepe,
  title     = {{SugarCrepe}: Fixing Hackable Benchmarks for Vision-Language Compositionality},
  author    = {Hsieh, Cheng-Yu and Zhang, Jieyu and Ma, Zixian and Kembhavi, Aniruddha and Krishna, Ranjay},
  booktitle = {Advances in Neural Information Processing Systems, Datasets and Benchmarks Track},
  year      = {2023}
}

@inproceedings{li2022blip,
  title     = {{BLIP}: Bootstrapping Language-Image Pre-training for Unified Vision-Language Understanding and Generation},
  author    = {Li, Junnan and Li, Dongxu and Xiong, Caiming and Hoi, Steven},
  booktitle = {International Conference on Machine Learning},
  year      = {2022}
}

@article{yu2022coca,
  title   = {{CoCa}: Contrastive Captioners are Image-Text Foundation Models},
  author  = {Yu, Jiahui and Wang, Zirui and Vasudevan, Vijay and Yeung, Legg and Seyedhosseini, Mojtaba and Wu, Yonghui},
  journal = {Transactions on Machine Learning Research},
  year    = {2022}
}

@inproceedings{xu2023tdt,
  title     = {Efficient Sequence Transduction by Jointly Predicting Tokens and Durations},
  author    = {Xu, Hainan and Jia, Fei and Majumdar, Somshubra and Huang, He and Watanabe, Shinji and Ginsburg, Boris},
  booktitle = {Proceedings of the 40th International Conference on Machine Learning},
  year      = {2023}
}

@inproceedings{puvvada2024canary,
  title     = {Less is More: Accurate Speech Recognition \& Translation without Web-Scale Data},
  author    = {Puvvada, Krishna C. and {\.Z}elasko, Piotr and Huang, He and Hrinchuk, Oleksii and Koluguri, Nithin Rao and Dhawan, Kunal and Majumdar, Somshubra and Rastorgueva, Elena and Chen, Zhehuai and Lavrukhin, Vitaly and Balam, Jagadeesh and Ginsburg, Boris},
  booktitle = {Interspeech},
  year      = {2024}
}

\clearpage
\appendix
\section{Configuration and Hyperparameters}
\label{app:hparams}

Table~\ref{tab:app-config} lists the architecture, Table~\ref{tab:app-optim} the
optimisation of each stage and Table~\ref{tab:app-masking} the masking and sampling
settings. The per-task composition of each step is shown in Figure~\ref{fig:mixture}.

\begin{table}[H]
\centering
\small
\caption{Model configuration. The 8- and 4-layer students keep the same settings with
fewer layers.}
\label{tab:app-config}
\begin{tabularx}{\linewidth}{@{}l Y@{}}
\toprule
Setting & Value \\
\midrule
Layers, hidden size, heads, FFN width & 16, 768, 12, 3072 \\
Normalisation & post-LayerNorm, $\epsilon=10^{-7}$ \\
Attention & disentangled, content-to-position term only, shared key projection \\
Relative positions & 512 buckets per direction, exact up to $\pm255$, logarithmic up to 8192 \\
2-D positions & layers 1, 4, 8, 12 (8-layer: 1, 6; 4-layer: 1, 3), row stride 32 \\
Vocabulary and embedding & 128{,}100 tokens, factorised $256\to768$ \\
Experts & text, image and audio FFN in every layer, fixed routing \\
Image input & $256\times256$ pixels, $16\times16$ patches, row and column embeddings \\
Audio input & 128-bin log-mel at 16\,kHz, two $3\times3$ convolutions with stride 2, 25 tokens/s \\
Teacher-code heads & on layer 12, 8192 image and 2048 audio codes (pre-training only) \\
Segmentation heads & two MLPs to 256 dimensions, scaled dot product; FCOS-style box head \\
Pooler & \texttt{[EMBED]} state, linear $768\to768$, L2 normalisation \\
Dropout & 0 \\
\bottomrule
\end{tabularx}
\end{table}

\begin{table}[H]
\centering
\small
\caption{Optimisation. All stages use StableAdamW with $\beta=(0.9,0.98)$,
$\epsilon=10^{-6}$ and weight decay 0.01, bf16 autocast, 8{,}192 rows per step and a
warmup--stable--decay schedule with square-root decay.}
\label{tab:app-optim}
\begin{tabularx}{\linewidth}{@{}l c c c Y c@{}}
\toprule
Stage & Peak LR & Warmup & Steps & Final phase & Micro-batch \\
\midrule
Stage 1       & $6\!\times\!10^{-4}$ & 6{,}250 & 100k & stable phase, then upcycling & $256\times4$ \\
Stage 2       & $3\!\times\!10^{-4}$ & 1{,}500 & 250k & checkpoint averaging; decay branch from the average at 240k, $10^{-4}\to10^{-5}$ over 10k steps & $128\times8$ \\
Embedder-300M & $4\!\times\!10^{-5}$ & 500     & 40k  & average of the last three checkpoints & $128\times8$ \\
Students      & $4\!\times\!10^{-4}$ & 1{,}000 & 55k (8 layers) / 60k (4 layers) & checkpoint averaging & $128\times8$ \\
Discriminator & $1\!\times\!10^{-4}$ & 500     & 30k  & decay to $0.1\times$ over the last 20\% & $128\times8$ \\
\bottomrule
\end{tabularx}
\end{table}

\begin{table}[H]
\centering
\small
\caption{Masking and sampling settings.}
\label{tab:app-masking}
\begin{tabularx}{\linewidth}{@{}l Y@{}}
\toprule
Setting & Value \\
\midrule
MLM rows & 30\% of tokens; 80\% \texttt{[MASK]}, 10\% random, 10\% unchanged \\
Cross rows & coupled rates, text $0.25+0.75u$, media $0.75(1-u)$ \\
Cross-text corruption & 90\% \texttt{[MASK]}, 10\% random token \\
Image masks & rectangular blocks of 4--85 patches, aspect ratio 0.3--3.3 \\
Audio masks & spans of 400\,ms, applied after the convolutions \\
Generation rows & 30\% of cross rows (45\% of image cross rows in Stage~2); text masked at $\mathcal{U}(0.15,1)$; half are block rows with windows of 8--32 tokens \\
Caption word weights & $\propto\mathrm{count}^{-0.5}$, clipped to $[0.05,0.8]$ \\
End positions & caption generation rows $\mathcal{U}\{0,\dots,64\}$; transcripts $\mathcal{U}\{0,\dots,64\}$, or up to the end of the row (at most 512 tokens) in half of the rows \\
\texttt{[BLANK]} slots & transcripts only, up to 10\% of the words \\
Audio negatives & 5\% of audio cross rows (silence or noise, empty transcript) \\
Teacher bank & up to 16{,}384 vectors per step and GPU, drawn equally per embedding row from its 8 nearest clusters, and for images and audio also from their 8 nearest text clusters; $\tau=0.015$ (audio 0.01), $\alpha=0.3$ \\
\bottomrule
\end{tabularx}
\end{table}

\clearpage
\section{Input Formats and Decoding}
\label{app:layouts}

\paragraph{Special tokens and row formats.}
Table~\ref{tab:app-tokens} lists the special tokens added to the DeBERTa-v3 vocabulary, and
Table~\ref{tab:app-formats} the formats of the training rows. At inference, the same formats
are used without masking.

\begin{table}[H]
\centering
\small
\caption{Special tokens.}
\label{tab:app-tokens}
\begin{tabular}{@{}l l@{}}
\toprule
Token & Role \\
\midrule
\texttt{[CLS]}, \texttt{[SEP]}, \texttt{[PAD]} & start, end, padding; \texttt{[SEP]} also ends generated text \\
\texttt{[MASK]} & masked word or generation slot \\
\texttt{[IMG]}, \texttt{[/IMG]}, \texttt{[AUD]}, \texttt{[/AUD]} & boundaries of an image or a clip \\
\texttt{[EMBED]} & pooled embedding \\
\texttt{[DESCRIBE]} & image $\to$ caption \\
\texttt{[TRANSCRIBE]} & speech $\to$ transcript \\
\texttt{[SEGMENT]} & phrase $\to$ patch mask \\
\texttt{[BLANK]} & target of a slot that holds no word \\
\bottomrule
\end{tabular}
\end{table}

\begin{table}[H]
\centering
\small
\caption{Row formats. $p$: image patches, $f$: audio frames, $k$: number of end positions.}
\label{tab:app-formats}
\begin{tabularx}{\linewidth}{@{}l Y@{}}
\toprule
Row & Format \\
\midrule
Masked language modelling & \texttt{[CLS]} text \texttt{[SEP]}, up to 8192 tokens \\
Text embedding & \texttt{[CLS] [EMBED]} prompt text \texttt{[SEP]} \\
Image embedding & \texttt{[CLS] [EMBED] [IMG]} $p_1\ldots p_{256}$ \texttt{[/IMG] [SEP]} \\
Speech embedding & \texttt{[CLS] [EMBED] [AUD]} $f_1\ldots f_T$ \texttt{[/AUD] [SEP]} \\
Image cross & \texttt{[CLS] [DESCRIBE] [IMG]} $\ldots$ \texttt{[/IMG]} caption \texttt{[SEP]}$\times k$ \\
Speech cross & \texttt{[CLS] [TRANSCRIBE] [AUD]} $\ldots$ \texttt{[/AUD]} transcript with \texttt{[BLANK]} slots \texttt{[SEP]}$\times k$ \\
Segmentation & \texttt{[CLS] [SEGMENT] [IMG]} $\ldots$ \texttt{[/IMG]} phrase \texttt{[SEP]}, with a $16\times16$ target mask \\
\bottomrule
\end{tabularx}
\end{table}

\FloatBarrier
\paragraph{Decoding.}
Captions and transcripts are generated by confidence-ordered mask filling.
\begin{enumerate}[leftmargin=*,itemsep=2pt]
  \item Append $S$ \texttt{[MASK]} slots after the image or clip, with
  $S = 5\cdot\text{seconds}+12$ for a transcript and 11--13 for a caption.
  \item In each forward pass, fix the most confident prediction among the leftmost $W$ open
  slots, with $W=16$ for transcripts and $W\in\{4,8\}$ for captions. Fixed slots are never
  re-masked.
  \item A \texttt{[SEP]} may be placed only after the last fixed word, and every slot after a
  placed \texttt{[SEP]} is also \texttt{[SEP]}. Decoding ends once all slots before the first
  \texttt{[SEP]} are fixed.
  \item Remove \texttt{[BLANK]} slots and immediate repetitions, with a repetition penalty
  within $\pm6$ tokens.
  \item For captions, decode six candidates (three lengths, each with $W=4$ and $W=8$) and
  select one by minimum Bayes risk, keeping the candidate with the highest mean cosine to the
  other candidates and to the image embedding.
\end{enumerate}
Each forward pass fixes one token, or several above a threshold (\S\ref{sec:analysis:schedules}), and re-encodes the image or clip, so the cost of decoding
grows with the length of the output.

\clearpage
\section{Full Benchmark Results}
\label{app:full}

The main text reports the English non-OCR part of MIEB(lite) and the English speech part of
MAEB(v1), which match the scope of the models. Tables~\ref{tab:app-mieb}
and~\ref{tab:app-maeb} give the official aggregates on the full benchmarks, including OCR
and document images, multilingual text and non-speech audio. In the column headers, Base, 300M, 170M and 100M
stand for \base, \emb, \smallmodel and \tinymodel.

\begin{table}[H]
\centering
\small
\caption{MIEB(lite), all 51 tasks, by task type. $^\dagger$Rendered text, documents or
non-English text, outside the scope of the models (\S\ref{sec:discussion}).}
\label{tab:app-mieb}
\begin{tabular}{@{}l c c c c c@{}}
\toprule
Task type & Teacher & Base & 300M & 170M & 100M \\
\midrule
Image classification        & 72.91 & 65.68 & 68.08 & 66.42 & 59.65 \\
Image clustering            & 78.72 & 74.54 & 74.81 & 71.03 & 62.62 \\
Zero-shot classification    & 64.56 & 39.19 & 46.80 & 43.07 & 30.41 \\
Vision-centric QA           & 52.13 & 55.81 & 61.11 & 53.67 & 53.63 \\
Compositionality            & 38.61 & 41.13 & 45.39 & 42.65 & 38.07 \\
Any-to-any retrieval        & 38.32 & 17.39 & 19.39 & 18.91 & 15.37 \\
Visual STS, English$^\dagger$ & 81.49 & 14.96 & 20.74 & 21.31 & 10.26 \\
Visual STS, multilingual$^\dagger$ & 76.77 & 18.96 & 15.10 & 17.29 & 16.49 \\
Document understanding$^\dagger$ & 67.13 & 4.66  & 6.31  & 5.06  & 3.70 \\
Multilingual retrieval$^\dagger$ & 64.60 & 10.95 & 13.04 & 11.61 & 8.88 \\
\midrule
Mean over task types        & 63.52 & 34.33 & 37.08 & 35.10 & 29.91 \\
\bottomrule
\end{tabular}
\end{table}

\begin{table}[H]
\centering
\small
\caption{MAEB(v1), all 30 tasks, by task type, including music, environmental and animal
sound and non-English speech, which are outside the scope of the models.}
\label{tab:app-maeb}
\begin{tabular}{@{}l c c c c c@{}}
\toprule
Task type & Teacher & Base & 300M & 170M & 100M \\
\midrule
Classification            & 52.34 & 41.59 & 41.75 & 40.30 & 38.73 \\
Multilabel classification & 38.75 & 14.35 & 14.68 & 14.09 & 14.40 \\
Pair classification       & 67.46 & 66.79 & 66.87 & 66.72 & 66.45 \\
Clustering                & 2.68  & 0.66  & 1.25  & 2.33  & 1.35 \\
Retrieval                 & 53.01 & 38.37 & 41.76 & 39.74 & 34.16 \\
Reranking                 & 66.46 & 61.09 & 61.91 & 57.30 & 55.24 \\
Zero-shot classification  & 55.43 & 56.40 & 55.44 & 55.58 & 55.31 \\
\midrule
Mean over tasks           & 49.31 & 39.78 & 40.90 & 39.69 & 37.24 \\
Mean over task types      & 48.02 & 39.89 & 40.52 & 39.44 & 37.95 \\
\bottomrule
\end{tabular}
\end{table}

\clearpage
\section{Prompts}
\label{app:prompts}

\paragraph{Text embeddings.}
All prompts are the teacher's own. The default per MTEB task type is the teacher's
prompt for that type (Table~\ref{tab:app-default-prompts}). On nine tasks another
teacher prompt was better by at least 0.3 points with \stiny, and we use it
for all models (Table~\ref{tab:app-prompts}). On the remaining 32 tasks the default
was kept.

\begin{table}[H]
\centering
\small
\caption{Default prompts by MTEB task type. Each prompt is followed by the text.}
\label{tab:app-default-prompts}
\begin{tabular}{@{}l l@{}}
\toprule
Task type & Prompt \\
\midrule
Retrieval and reranking, queries & \verb+task: search result | query: + \\
Retrieval and reranking, documents & \verb+title: none | text: + \\
STS, pair classification & \verb+task: sentence similarity | query: + \\
Classification & \verb+task: classification | query: + \\
Clustering & \verb+task: clustering | query: + \\
Summarisation & \verb+task: sentence similarity | query: + \\
\bottomrule
\end{tabular}
\end{table}

\begin{table}[H]
\centering
\small
\caption{MTEB tasks with a non-default prompt (gain over the default with \stiny). Prompts are given by task name, for example
``question answering'' stands for \texttt{task:~question~answering~\textbar{}~query:}.}
\label{tab:app-prompts}
\begin{tabular}{l l r}
\toprule
Task & Prompt & Gain \\
\midrule
BIOSSES & search result & +3.4 \\
SprintDuplicateQuestions & search result & +3.3 \\
ClimateFEVERHardNegatives & question answering & +2.2 \\
ArguAna & sentence similarity & +2.0 \\
STS22.v2 & search result & +1.7 \\
STS12 & search result & +0.8 \\
FEVERHardNegatives & question answering & +0.8 \\
Banking77Classification & search result & +0.7 \\
MindSmallReranking & sentence similarity & +0.5 \\
\bottomrule
\end{tabular}
\end{table}

\paragraph{Image and audio benchmarks.}
The same rule applies to all models and tasks. Class names for zero-shot
classification and text queries use \verb+task: search result | query: +, texts that
serve as documents in image-to-text and audio-to-text tasks use \verb+task: sentence similarity | query: +, and images and audio have no prompt. On ten image and audio tasks,
selecting a prompt per task would add only 0.09--0.20 points, so we use this single rule.

\clearpage
\section{Qualitative Examples}
\label{app:examples}

\begin{figure}[H]
\centering
\includegraphics[width=\linewidth]{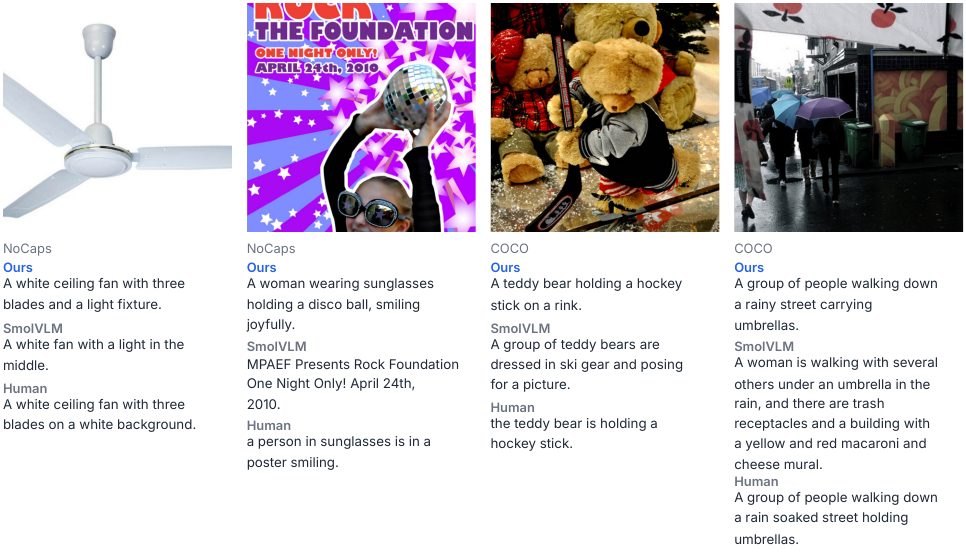}
\caption{Further zero-shot captions of \sbase on NoCaps and COCO, with SmolVLM-500M and the
first human reference. They include a poster with large text, which the model does not read
at 256 pixels, and an object on a blank background.}
\label{fig:app-captions}
\end{figure}

\begin{figure}[H]
\centering
\includegraphics[width=\linewidth]{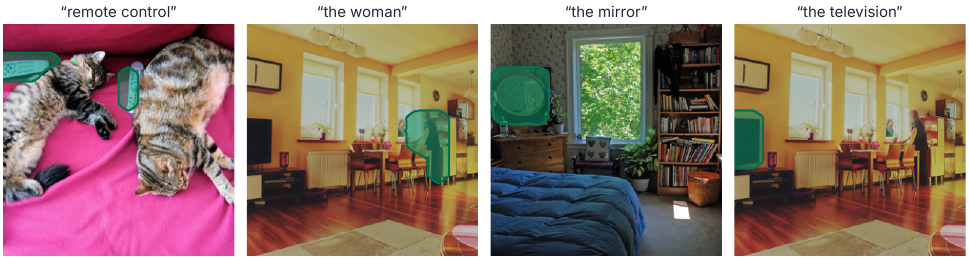}
\caption{Further phrase masks of \sbase on COCO validation images.}
\label{fig:app-segmentation}
\end{figure}

Figures~\ref{fig:app-captions} and~\ref{fig:app-segmentation} show further captions and
phrase masks of \sbase, disjoint from the examples in Figures~\ref{fig:captions}
and~\ref{fig:segmentation}. Captions use the decoding of Appendix~\ref{app:layouts}, and
masks are thresholded at 0.5.

\clearpage
\section{Released Models and Usage}
\label{app:usage}

All models are in the collection
\url{https://huggingface.co/collections/knowledgator/omnideberta-6b16979f305fbb0d598921eb}, under the following Hub IDs.
\begin{itemize}[leftmargin=*,itemsep=0pt]
  \item \texttt{knowledgator/OmniDeBERTa-300M-A115M-Base}
  \item \texttt{knowledgator/OmniDeBERTa-300M-A115M-Embedder}
  \item \texttt{knowledgator/OmniDeBERTa-170M-A60M-Embedder}
  \item \texttt{knowledgator/OmniDeBERTa-100M-A30M-Embedder}
  \item \texttt{knowledgator/OmniDeBERTa-300M-A115M-Discriminator}
\end{itemize}
Table~\ref{tab:app-usage} summarises their inputs and interfaces.

\begin{table}[H]
\centering
\small
\caption{Inputs and usage of the released models.}
\label{tab:app-usage}
\begin{tabularx}{\linewidth}{@{}l Y@{}}
\toprule
Item & Value \\
\midrule
Loading & Sentence Transformers or \texttt{transformers}, with \texttt{trust\_remote\_code=True} \\
Embedding (Base, Embedders) & 768 dimensions, L2-normalised, compared by cosine; read at \texttt{[EMBED]} \\
Text & up to 8192 tokens, longer inputs are truncated; teacher prompts of Appendix~\ref{app:prompts} \\
Images & any size, resized to $256\times256$ without preserving the aspect ratio, 256 tokens \\
Audio & 16\,kHz mono; clips of up to 60\,s as trained, longer recordings split into segments \\
Mixed inputs & an image or a clip together with a text in one sequence \\
Generation (Base) & \texttt{[TRANSCRIBE]} and \texttt{[DESCRIBE]} through \texttt{generate()} (Appendix~\ref{app:layouts}) \\
Segmentation (Base) & \texttt{[SEGMENT]} with a phrase, $16\times16$ patch mask and boxes \\
Fine-tuning (Discriminator) & sequence and token classification heads on the text encoder (\S\ref{sec:results:glue}) \\
Fused GPU kernels & optional, \texttt{flashify(model)} from the FlashDeBERTa package after loading, bf16 \\
ONNX (Embedders) & one graph per modality, fp32, fp16, int8 and SmoothQuant int8 (\S\ref{sec:results:quant}) \\
Evaluation stack & PyTorch 2.9, \texttt{transformers} 5.23, Sentence Transformers 6.2, \texttt{mteb} 2.27.1 \\
\bottomrule
\end{tabularx}
\end{table}

\clearpage
\section{Decoding Implementation}
\label{app:decoding}

The generation loop of \sbase runs the encoder over the prompt and the slots of every
unfinished sequence, applies the word head to the open slots of the current block of each
sequence, and fixes the chosen slots on the host. The released implementation does the second
step once per pass for the whole batch, so a pass costs one encoder forward, one word-head
product and one copy to the host, and it gives the same tokens as handling the sequences one
at a time. Table~\ref{tab:decoding_impl} shows how the precision, the attention kernels and this
batched step affect the speed of captioning, and how much a single request gains when the
encoder pass is compiled or captured as a CUDA graph, which removes the cost of launching its
kernels. A graph is captured per sequence length, so it applies to one request at a time.

\begin{table}[!htbp]
\centering
\small
\setlength{\tabcolsep}{5pt}
\caption{Captioning speed of \sbase by implementation on one NVIDIA L4 GPU (12 slots, blocks of 8,
one slot per pass). Latency is the median for one image at batch size 1, throughput is measured
at batch size 32.}
\label{tab:decoding_impl}
\begin{tabular}{l l l r r}
\toprule
Choice of tokens & Attention & Precision & Latency & Images/s \\
\midrule
per sequence & PyTorch & fp32 & 305\,ms & 5.4 \\
per sequence & fused kernels & fp32 & 342\,ms & 5.8 \\
per sequence & PyTorch & bf16 & 299\,ms & 15.3 \\
per sequence & fused kernels & bf16 & 337\,ms & 16.8 \\
batched & fused kernels & bf16 & 336\,ms & 18.1 \\
batched, \texttt{torch.compile} & fused kernels & bf16 & 226\,ms & 19.4 \\
batched, CUDA graph & fused kernels & bf16 & 81\,ms & -- \\
\bottomrule
\end{tabular}
\end{table}

At batch size 1 the pass is bound by kernel launches, about 650 per pass, and the fused kernels,
precision and batching change little. At batch size 32 the pass is bound by computation, bf16
is about three times faster than fp32, and the fused kernels and the batched step add 10\% and
8\%. For transcripts the fused kernels matter more, because clips give longer sequences. With one
slot per pass on the first 128 clips of LibriSpeech test-clean, the per-sequence loop transcribes
8.6 seconds of audio per second at batch size 32 with PyTorch attention and 12.2 with the fused
kernels in bf16, and 3.3 and 4.4 in fp32. The batched step with \texttt{torch.compile} reaches
16.2 at batch size 32, and 8.6 at batch size 1 against 6.0 for the per-sequence loop.

\end{document}